\documentclass[11pt]{article}
\usepackage[round,authoryear]{natbib}
\PassOptionsToPackage{no-math}{fontspec}
\usepackage[UTF8,scheme=plain,fontset=fandol]{ctex}
\usepackage{metacircle}
\usepackage{float}
\usepackage{wrapfig}
\usepackage[most]{tcolorbox}
\usepackage{amsthm}
\usepackage[capitalize,noabbrev]{cleveref}

\usepackage[textsize=tiny]{todonotes}

\theoremstyle{plain}

\theoremstyle{definition}

\theoremstyle{remark}

\usepackage{amsmath,amssymb,amsthm}
\usepackage{xcolor}
\definecolor{StructanceBlue}{HTML}{234FAD}
\definecolor{StructanceRed}{HTML}{BA3043}
\newtheoremstyle{stblue}{3pt}{3pt}{\normalfont}{}%
  {\color{StructanceBlue}\bfseries}{.}{.5em}{}
\newtheoremstyle{stred}{3pt}{3pt}{\normalfont}{}%
  {\color{StructanceRed}\bfseries}{.}{.5em}{}
\theoremstyle{stblue}
\newtheorem{stdefinition}{Definition}
\theoremstyle{stred}
\newtheorem{sttheorem}{Theorem}

\newtheorem{stcorollary}{Corollary}
\theoremstyle{plain}
\tcbset{stbase/.style={enhanced,breakable,sharp corners,frame hidden,
  boxrule=0pt,left=5pt,right=4pt,top=3pt,bottom=3pt,
  before skip=8pt,after skip=8pt}}
\tcolorboxenvironment{stdefinition}{stbase,colback=StructanceBlue!3!white,
  borderline west={1.2pt}{0pt}{StructanceBlue}}
\tcolorboxenvironment{sttheorem}{stbase,colback=StructanceRed!3!white,
  borderline west={1.2pt}{0pt}{StructanceRed}}
\tcolorboxenvironment{stproposition}{stbase,colback=StructanceRed!2!white,
  borderline west={.7pt}{0pt}{StructanceRed}}
\tcolorboxenvironment{stcorollary}{stbase,colback=StructanceRed!2!white,
  borderline west={.7pt}{0pt}{StructanceRed}}
\newcommand{\stE}{\mathbb{E}}
\newcommand{\stA}{\mathcal{A}}
\newcommand{\stQ}{\mathcal{Q}}
\newcommand{\stD}{\mathcal{D}}
\newcommand{\stC}{\overline C}
\newcommand{\stL}{\overline L}
\title{Shannon's Ruler:\\Measuring Learnable Structure in Data}
\author{Qingyu Qu$^{1,2}$, Shaoyang Guo$^{1,3}$, Leqian Yang$^{1,4}$, Ziming Liu$^{1,2}$}
\affiliations{\footnotesize \mbox{$^1$MetaCircle\hspace{1.2em}$^2$Tsinghua University\hspace{1.2em}$^3$Peking University\hspace{1.2em}$^4$University of Science and Technology of China}}
\correspondence{Correspondence: qqy26@mails.tsinghua.edu.cn; zmliu@tsinghua.edu.cn}
\paperdate{December 20, 2026}
\papertype{MetaCircle Research}
\projecturl{}

\begin{document}
\maketitle

\begin{metaabstract}
How structured is a dataset? More than 75 years ago, Claude Shannon asked a similar question about written English. His ruler was redundancy, and his predictors were humans. Today, with neural networks as predictors, we recalibrate Shannon's ruler and introduce \textbf{Structance}, a measure of learnable structure in finite data. Across diverse datasets and model architectures, we discover that information gain of neural networks grows with dataset size in two approximately linear regimes with distinct slopes. We call this phenomenon the \textbf{Memory--Structure Transition}. We define Structance as the ratio of the second-regime slope of information gain to the ideal first-regime slope. This recalibration allows us to measure learnable structure in finite data and reveals how well a model's inductive biases match the structure of the data. Finally, using Transformers as a fixed model family, we place different types of language on a common Structance ruler, revealing an intuitive hierarchy: \textbf{programming languages are more structured than natural languages}. Python, for example, scores $0.807$, compared with $0.613$ for English and $0.564$ for Chinese. 
\end{metaabstract}

\begin{figure}[H]
\centering
\includegraphics[width=\textwidth]{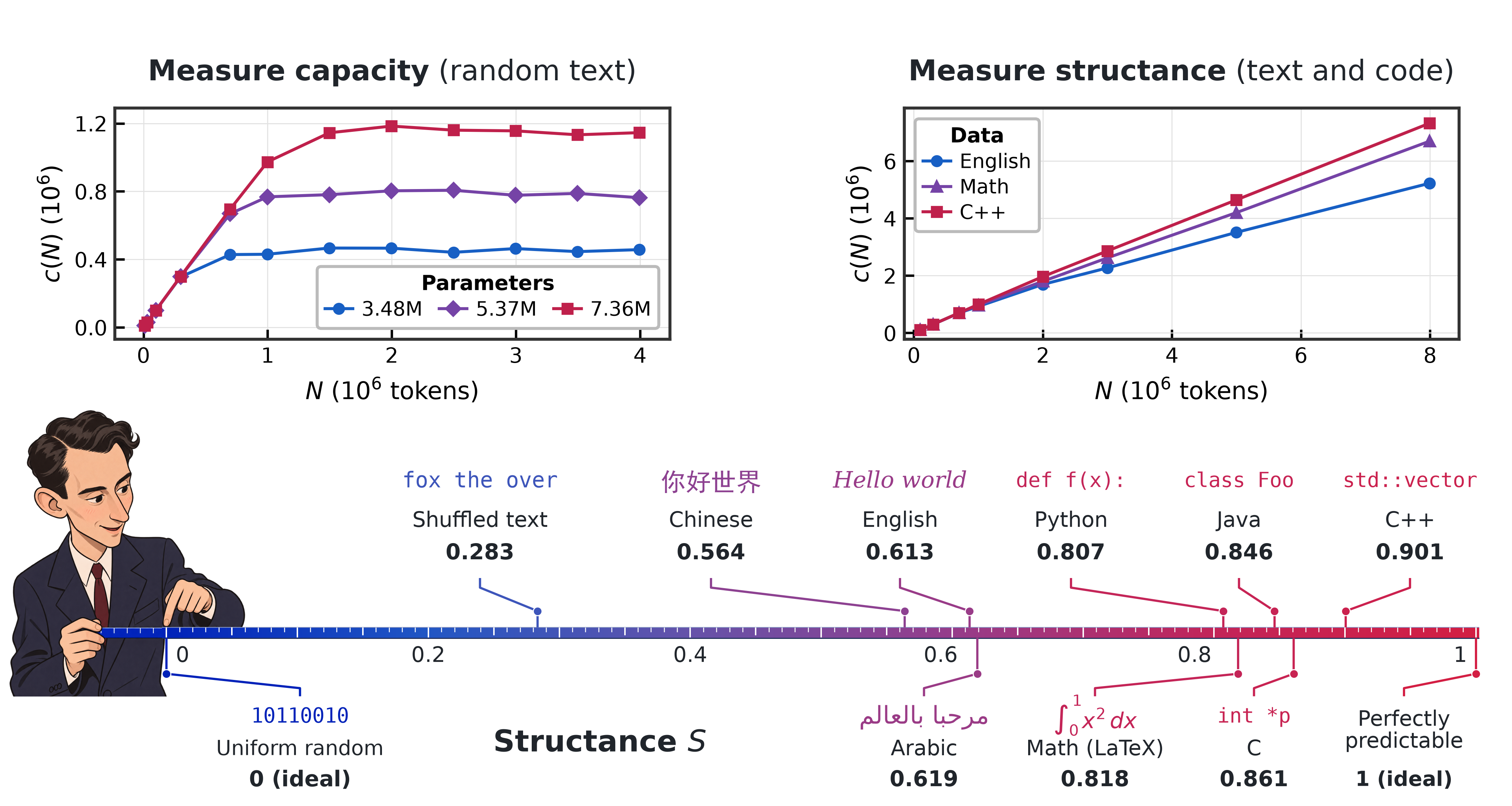}
\caption{\textbf{Recalibrated Shannon's ruler.} \textit{Top left,} the plateau of normalized information gain $c(N)$ on uniformly random tokens estimates memory capacity in token units. Larger Transformers reach higher plateaus. \textit{Top right,} for a fixed 7.36M-parameter Transformer, the late slope of normalized information gain measures Structance $S$ for English Wikipedia, ARQMath-3 \LaTeX{} formulas, and C++. \textit{Bottom,} Structance is used to compare different types of languages. Structance recalibrates the notion of redundancy originally proposed by Claude Shannon.}
\label{fig:structance_overview}
\end{figure}

\section{Introduction}
\label{sec:introduction}

How structured is a dataset? Can we say that a dataset is 20\% structured and 80\% random, while another is 60\% structured and 40\% random? Can we place different datasets on a common scale and ask, for example, whether Python is more structured than Chinese?

In 1948, Claude Shannon proposed a simple ruler for measuring the statistical structure of an information source \citep{shannon1948communication}. Given an alphabet of size $V$ and an entropy rate of $h$ bits per symbol, Shannon defined the redundancy of the source as
\begin{equation}
    R = 1 - \frac{h}{\log_2 V}.
\end{equation}
Redundancy measures the fraction of bits that can be saved by exploiting the structure of the data. By asking human subjects to predict the next letter of an English passage, Shannon estimated that ordinary written English was approximately 75\% redundant \citep{shannon1951prediction}. Subsequent studies extended this approach to other languages \citep{levitin1994entropy}.

Today, neural networks offer an opportunity to revisit Shannon's experiment on a much larger scale. We can systematically control the architecture, capacity, and training experience of a neural network, and apply the same measurement procedure to a wide variety of data beyond natural language. To make use of this opportunity, we recalibrate Shannon's ruler in two steps.

\paragraph{From structure to learnable structure.}
Shannon's redundancy is a property of the information source. In machine learning, we are often interested in a related question: how much of this structure can a particular model learn? Even with unlimited training data, a model may fail to capture all the structure in the data due to its limited expressivity or inductive biases.

Consider a learning procedure $\mathcal A$ that predicts a target $Y$ from an input $X$. The conditional entropy $H(Y|X)$ plays the role of $h$ in Shannon's ruler. We show that, under the assumptions in Section~\ref{sec:method}, the asymptotic fraction of bits saved by the learner is
\begin{equation}
    a_{\mathcal A} = \underbrace{1-\frac{H(Y|X)}{\log_2 V}}_{\text{Intrinsic structure}} - \underbrace{\frac{\Delta_\infty}{\log_2 V}}_{\text{Model--data mismatch}},
\end{equation}
where $\Delta_\infty$ is the additional number of bits per target required because the learned predictor differs from the true conditional distribution. When the model captures all the structure, we recover Shannon's original ruler for the corresponding prediction problem.

The dependence on the learner gives this ruler an additional use. By fixing the model and varying the data, we can compare the learnable structure of different datasets. By fixing the data and varying the model, we can measure how well the inductive biases of different models match the structure of the same dataset. We call the latter \emph{model--data fitness}.

\paragraph{From infinite to finite data.}
How can we measure $a_{\mathcal A}$ without an infinite supply of training data? A straightforward approach is to train a neural network and use its training loss to estimate the number of bits required per target. However, neural networks can achieve nearly zero training loss even on uniformly random labels \citep{zhang2017rethinking,arpit2017closer}. In this case, completely random data would appear to be nearly 100\% structured.

Our solution is to scale the number of training samples. The key observation is that \emph{memorization and generalization scale differently with dataset size}. A model with finite capacity can memorize only a finite number of random bits \citep{morris2025memorize}. A learned rule, however, can save bits on arbitrarily many samples.

We fix the learning procedure, train a fresh model at each dataset size $N$, and convert the final training cross-entropy $L(N)$ in nats into the total information gain $C(N)=N(\log_2 V-L(N)/\ln 2)$, which counts the bits saved relative to uniform prediction. We divide by the uniform code length per target to obtain the \emph{normalized information gain} $c(N)\equiv C(N)/\log_2 V=N(1-L(N)/\ln V)$.

Across a wide range of datasets and model architectures, we consistently observe a two-stage growth of $c(N)$. Initially, the model can memorize almost every sample, and information gain grows linearly at its maximum rate. Beyond a characteristic dataset size, the growth rate decreases and approaches a second, approximately constant value. We call this phenomenon the \emph{Memory--Structure Transition} (see Figure~\ref{fig:estimate_structance}). In the memorization phase, the slope $s_1\equiv(\frac{\Delta c}{\Delta N})_{\rm m} = 1$. However, the slope in the generalization phase $s_2\equiv (\frac{\Delta c}{\Delta N})_g$ is no greater than 1. We call $s_2$ \emph{Structance}, and for simplicity we denote it as $S$ in the following.

%We define \emph{Structance} as the normalized growth rate of information gain in the second stage,
%\begin{equation}
%    S = \frac{s_2}{\log_2 V},
%\end{equation}
%where $s_2$ is the slope of a linear fit with a free intercept.

The advantage of measuring the slope becomes clear when we consider a model that memorizes a fixed number of bits. These bits contribute to the total information gain at every dataset size and can substantially affect the average training loss. Yet they have no effect on the slope. To measure learnable structure, the contribution from memorization need not be negligible. It only needs to be approximately constant. This allows us to estimate $a_{\mathcal A}$ from finite data.

\vspace{1.2\baselineskip}

We demonstrate the interpretation and applications of Structance in three sets of experiments. First, in a gated teacher--student setup, we show that Structance recovers the fraction of teacher-generated labels under controlled conditions, giving a concrete meaning to the statement that a dataset is, for example, 60\% structured. Second, we show that Structance reflects model--data fitness in associative recall and image classification tasks. Finally, using a fixed Transformer probe, we compare natural languages, mathematical expressions, and programming languages on a common scale.

\section{Structance: The measure of data structure}
\label{sec:method}

\begin{figure}[t]
\centering
\includegraphics[width=\textwidth,height=0.46\textheight,keepaspectratio]{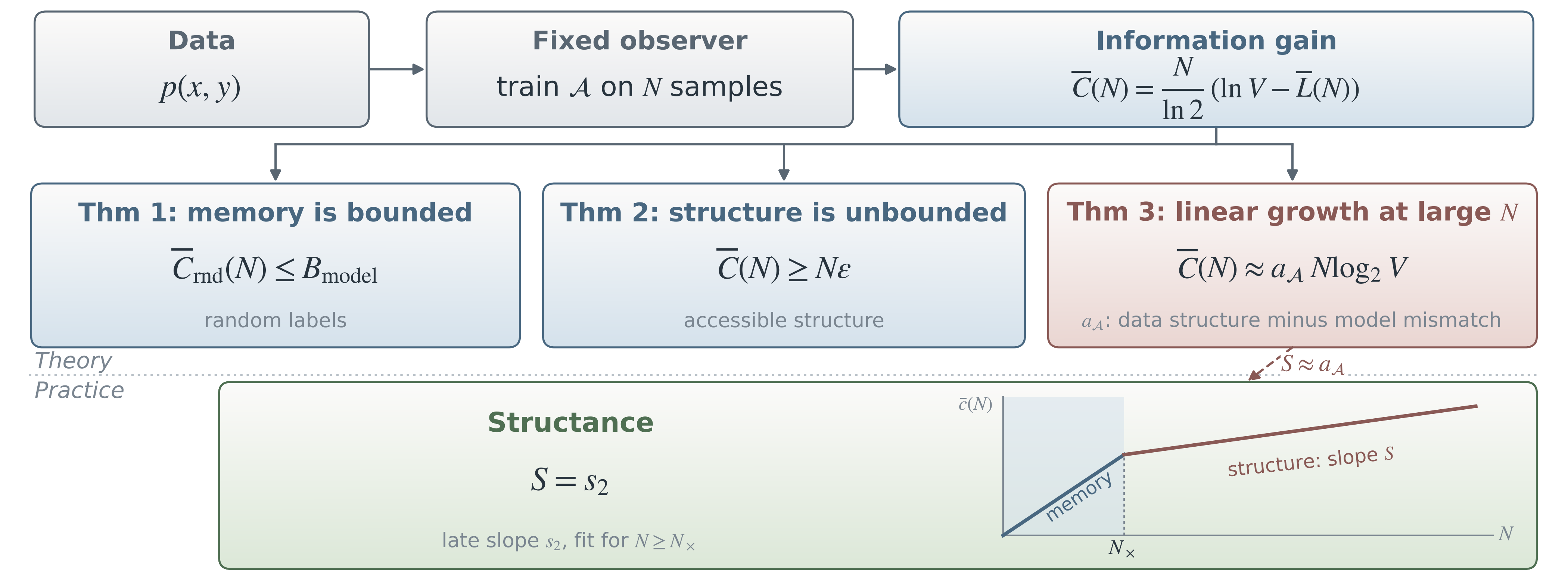}
\caption{\textbf{From theory to a measured Structance.}
For a fixed observer $\stA$, expected gain $\stC(N)$ stays bounded on random labels (Theorem~\ref{st:thm:capacity}), grows without bound with accessible structure (Theorem~\ref{st:thm:growth}), and has asymptotic normalized rate $a_{\stA}$ (Theorem~\ref{st:thm:slope}, Corollary~\ref{st:cor:upper}). The late slope of $\bar c(N)$ estimates this rate.}
\label{fig:structance_theory_map}
\end{figure}

This section is divided into a theoretical part and practical part. First, using information theory, we track how many bits a trained model saves as the number of
samples $N$ grows. Sections~\ref{st:sec:setup}--\ref{st:sec:slope} show that
this gain becomes approximately linear at large $N$, and the growth rate is a measure of data structure and model ability of capturing the structure. Then, based on the insights given by theory, section~\ref{st:sec:measure} defines Structance as its normalized late slope, and then we demonstrate the process for estimating Structance in practice. The logic of theoretical part is summarized by Figure~\ref{fig:structance_theory_map}. The process of estimating Structance is summarized by Figure~\ref{fig:estimate_structance}

\subsection{Setup and information gain}
\label{st:sec:setup}

Let $\stD_N=\{(x_i,y_i)\}_{i=1}^N$ with $y_i\in\{0,\ldots,V-1\}$, drawn
i.i.d.\ from $p(x,y)$ unless stated otherwise; for language modeling, $N$
counts the tokens on which the loss is evaluated. A learning procedure
$\stA$ maps the data and an initialization $\theta_0$ to a predictor
$q_N=\stA(\stD_N,\theta_0)\in\stQ$, where the model state fits in
$B_{\mathrm{model}}$ bits, so
\begin{equation}
|\stQ|\leq 2^{B_{\mathrm{model}}}.
\label{st:eq:budget}
\end{equation}
The architecture together with its training procedure determines which structure is accessible.

\begin{stdefinition}[Information gain]\label{st:def:gain}
Let $q_0(y\mid x)=1/V$ be the \emph{naive model} and
$L(N)=-\frac1N\sum_{i}\ln q_N(y_i\mid x_i)$ the final training
cross-entropy in nats. The \emph{training information gain} is
\begin{align}
C(N)&=\sum_{i=1}^N\log_2\frac{q_N(y_i\mid x_i)}{q_0(y_i\mid x_i)}
   =\frac{N}{\ln2}\bigl(\ln V-L(N)\bigr).
\label{st:eq:gain}
\end{align}
Its mean over datasets and training randomness is $\stC(N)=\stE[C(N)]$, and
$\stL(N)=\stE[L(N)]$. The normalized information gain is $c(N)=C(N)/\log_2 V=N(1-L(N)/\ln V)$, with expectation $\bar c(N)=\stE[c(N)]=\stC(N)/\log_2 V$.
\end{stdefinition}

$C(N)$ counts the target-coding bits the trained model saves relative to
uniform prediction (Appendix~\ref{st:app:remarks}). It satisfies
$C(N)\leq N\log_2 V$, with equality exactly when the model interpolates,
$q_N(y_i\mid x_i)=1$ for all $i$.

\subsection{Memorization is bounded; structure is not}
\label{st:sec:growth}

While training data is little, $\stC(N)\approx N\log_2 V$ whether it
memorizes or learns a rule. The two mechanisms differ beyond that range.

\begin{stdefinition}[Predictive structure]
\label{st:def:structure}
Labels are \emph{purely random} if $p(y\mid x)=1/V$
($H(Y\mid X)=\log_2 V$). The data have \emph{predictive structure} if
$H(Y\mid X)<\log_2 V$. It is \emph{accessible} to $\stQ$ if some
fixed $q\in\stQ$ satisfies
$\stE_p[\log_2(q(Y\mid X)/q_0(Y\mid X))]\geq\epsilon>0$.
\end{stdefinition}

\begin{sttheorem}[Finite gain on random labels]
\label{st:thm:capacity}
Under $|\stQ|\leq 2^{B_{\mathrm{model}}}$, if each dataset has purely random labels and
training reaches a finite loss, then for every $N$,
\[
\stC_{\mathrm{rnd}}(N)\leq B_{\mathrm{model}}.
\]
\end{sttheorem}
\nopagebreak\noindent\emph{\hyperref[st:app:capacity]{Proof in Appendix~\ref*{st:app:capacity}.}}\par

\begin{sttheorem}[Persistent gain from accessible structure]
\label{st:thm:growth}
Under $|\stQ|\leq 2^{B_{\mathrm{model}}}$, suppose the structure is accessible with saving
$\epsilon>0$ and training never does worse on its training set than the
corresponding fixed predictor. Then
\[
N\epsilon\leq\stC(N)
\leq N[\log_2 V-H(Y\mid X)]+B_{\mathrm{model}}.
\]
\end{sttheorem}
\nopagebreak\noindent\emph{\hyperref[st:app:growth]{Proof in Appendix~\ref*{st:app:growth}.}}\par

A memorized label helps describe only its own sample, so memorization gains
$O(1)$ bits in $N$; a reusable rule is paid for once and saves bits on every
further target, so its gain is $\Theta(N)$.

\subsection{Linear growth at large \texorpdfstring{$N$}{N}}
\label{st:sec:slope}

At large $N$, the training loss approaches the loss on new samples
(Appendix~\ref{st:app:gap}), which consists of the conditional uncertainty
$H(Y\mid X)$ and the model's mismatch with the true conditional
distribution. This fixes the growth rate of the gain.

\begin{sttheorem}[Asymptotic linear growth]
\label{st:thm:slope}
Let $\stQ$ be finite by $|\stQ|\leq 2^{B_{\mathrm{model}}}$, with
$\stE_p[(-\ln q(Y\mid X))^2]<\infty$ for every $q\in\stQ$, and define the
mean predictive mismatch, in bits per target,
\[
\Delta_N=\stE_{\mathrm{train},X}\!\left[
D_{\mathrm{KL},2}(p(\cdot\mid X)\|q_N(\cdot\mid X))\right]
\]
for a new input $X$. If $\Delta_N\to\Delta_\infty$, then
\[
\stC(N)=a_{\stA}N\log_2 V+o(N),
\]
where $a_{\stA}=1-[H(Y\mid X)+\Delta_\infty]/\log_2 V$.
\end{sttheorem}
\nopagebreak\noindent\emph{\hyperref[st:app:slope]{Proof in Appendix~\ref*{st:app:slope}.}}\par

We call $a_{\stA}$ the \emph{asymptotic gain rate}; to leading order the
mean gain is linear in $N$ with normalized slope $a_{\stA}\leq1$. Since
$\Delta_\infty\geq0$, it is bounded by a quantity of the data alone.

\begin{stcorollary}[Intrinsic gain rate as an upper bound]
\label{st:cor:upper}
Let $a^*=1-H(Y\mid X)/\log_2 V$ be the \emph{intrinsic gain rate} of $p$.
Under the assumptions of Theorem~\ref{st:thm:slope},
$a_{\stA}=a^*-\Delta_\infty/\log_2 V\leq a^*$, with equality if and only if
$\Delta_\infty=0$. Hence $\sup_{\stA}a_{\stA}\leq a^*$. Equality holds for a sufficiently rich model space with $\inf_{\stA}\Delta_\infty=0$.
\end{stcorollary}

Thus the growth rate combines the structure of the data ($a^*$) with what
the trained model misses ($\Delta_\infty$). Section~\ref{sec:ts} varies the
first with the model fixed; Section~\ref{sec:mdf} varies the second with the
data fixed.

\subsection{The Memory--Structure Transition}
\label{st:sec:measure}

In practice we take the gain to grow linearly once the model can no longer
memorize every target. 

\begin{stdefinition}[Structance]\label{st:def:structance}
Let $s_2$ be the slope of the fitted second segment of the mean normalized information gain $\bar c(N)$
against $N$ over measured sizes $N\geq N_\times$. The \emph{Structance} of
the data under the observer $\stA$ is $S=s_2$.
\end{stdefinition}

\begin{figure}[t]
    \centering
    \includegraphics[width=\textwidth]{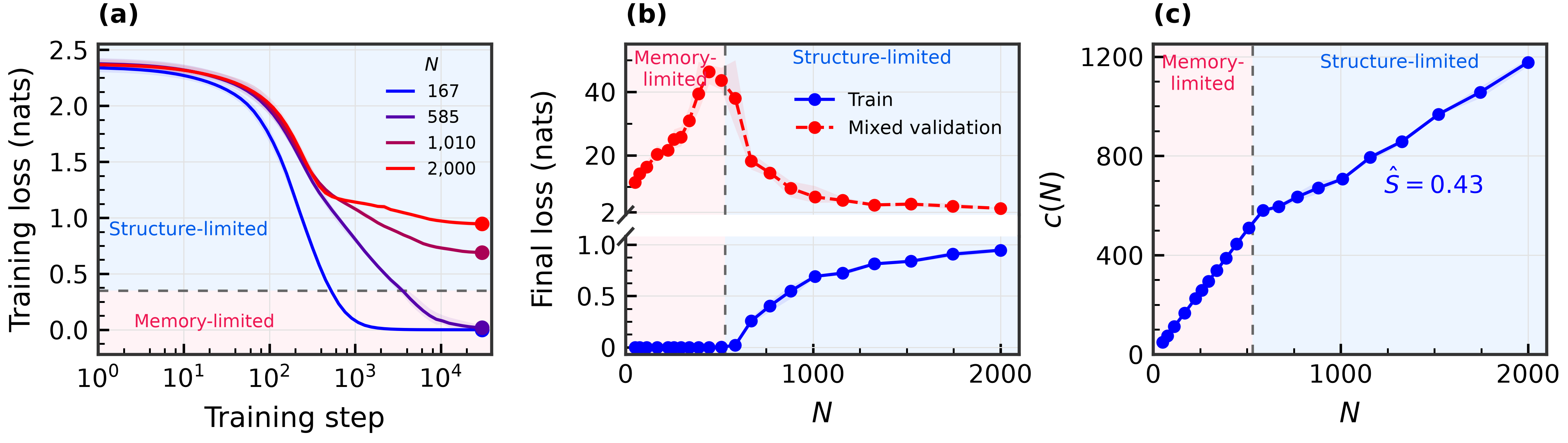}
    \caption{\textbf{The Memory--Structure Transition.} (a) Training-loss trajectories for different dataset sizes $N$. On small datasets, the model can achieve near-zero training loss through memorization. The horizontal divider is schematic. (b) Final training and validation losses. Validation loss peaks near the fitted crossover, marked by the vertical dividers. (c) Convert final training loss to $c(N)=N(1-L(N)/\ln V)$ and fit two segments to the three-seed estimate of $\bar c(N)$. The later slope gives Structance $S\approx0.432$.}
    \label{fig:estimate_structance}
\end{figure}
Figure~\ref{fig:estimate_structance} shows the process of estimating Structance. (a) We train a fresh model at each training-set size $N$. At small $N$ the
model memorizes the entire training set and the final training loss is near
zero. As $N$ grows, the loss becomes structure-limited: for non-deterministic
data it stays above zero. (b) We record the final training and validation
losses at each $N$. Validation loss generally rises at small $N$ and
falls beyond the crossover, narrowing the train--validation gap. (c) From the final training loss we compute the
normalized information gain $c(N)$. In the memory-limited phase it grows with
near-unit slope because training loss is near zero. In the
structure-limited phase the slope drops, and its value measures the learnable
structure in the data.

\section{Interpreting Structance through a Gated Teacher--Student Setup}
\label{sec:ts}

To interpret the meaning of Structance, we construct a gated teacher--student toy experiment. The dataset is defined as $\mathcal{D}=\{(x_i,y_i)\}_{i=1}^{N}$, where each input consists of a binary gate variable and a feature vector, $x_i=(g_i,z_i)$. With $r_i$ drawn independently from $\operatorname{Uniform}\{0,\ldots,9\}$, the corresponding label is generated according to

\[
y_i=
\begin{cases}
\displaystyle\arg\max_{v\in\{0,\ldots,9\}} w_v^\top z_i, & g_i=+1,\\[6pt]
r_i, & g_i=-1.
\end{cases}
\]

The gate variable $g_i\in\{-1,+1\}$ determines whether the label is generated by the teacher model or sampled randomly. The feature vector $z_i\in\mathbb{R}^9$ is drawn independently from a standard multivariate Gaussian distribution, $z_i\sim\mathcal{N}(0,I_9)$.

The teacher model is defined by ten symmetrically arranged unit vectors $\{w_v\}_{v=0}^{9}$ in $\mathbb{R}^9$, ensuring uniform marginal probabilities across the ten teacher classes (Appendix~\ref{app:details:ts}).

\begin{figure}[t]
\centering
\includegraphics[width=\textwidth]{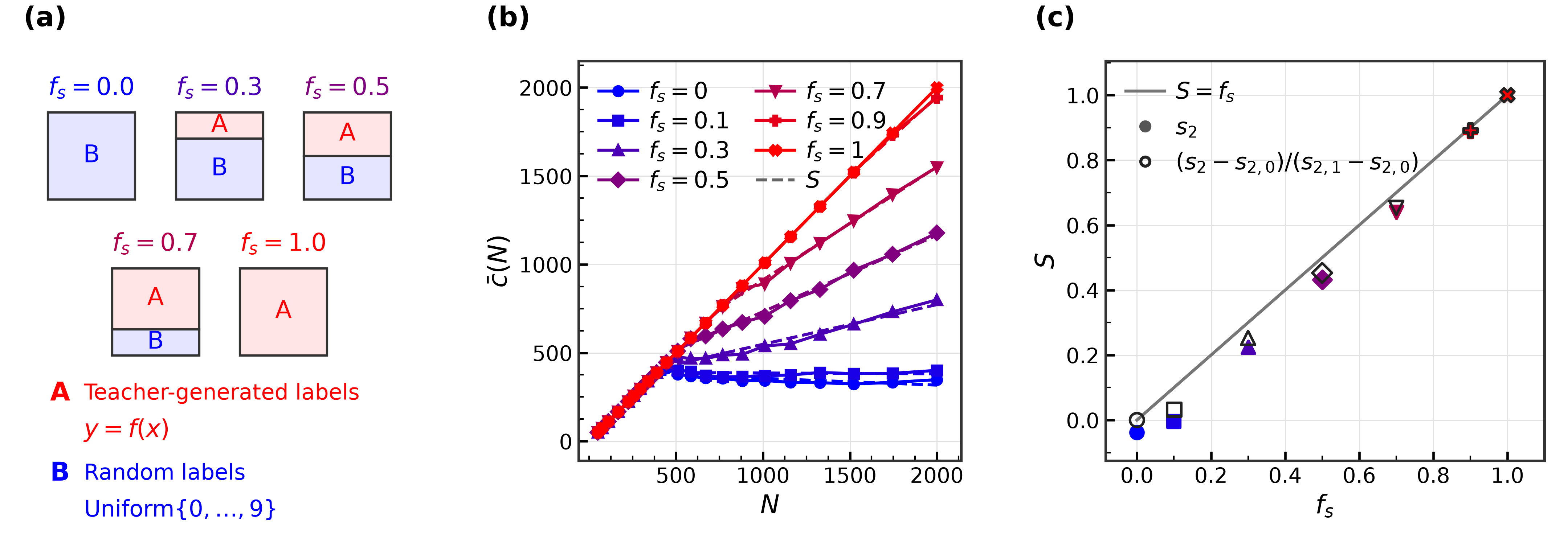}
\caption{\textbf{Gated teacher--student experiment.} (a) Teacher labels (A, gate variable $g=+1$) and uniform random labels (B, $g=-1$), mixed with teacher fraction $f_s$; $V=10$. (b) Mean normalized information gain $\bar c(N)$ versus training set size $N$. Dashed lines show the second-segment fits. (c) Measured Structance $S=s_2$ (filled) and the endpoint-calibrated estimate $S'=(s_2-s_{2,0})/(s_{2,1}-s_{2,0})$ (open), where $s_{2,0}$ and $s_{2,1}$ are the later slopes for $f_s=0$ and $f_s=1$. The gray line marks $S=f_s$.}
\label{ts}
\end{figure}

\textbf{Signal-to-Noise Ratio: Controlling Learnable Structure.} We construct a family of datasets with varying degrees of structure (Figure~\ref{ts}(a)), where a fraction $f_s$ of the input--label pairs are structured ($g_i=+1$), while the remaining fraction $1-f_s$ are randomly labeled ($g_i=-1$). We then measure the mean normalized information gain $\bar c(N)$ of a two-hidden-layer multilayer perceptron (MLP; $640$ trainable parameters) as a function of the training dataset size $N$ (training details are in Appendix~\ref{app:details:ts}).

The three-seed estimates of $\bar c(N)$ are shown in Figure~\ref{ts}(b).  The curves initially have similar slopes and separate as $N$ increases. Curves with a larger fraction of teacher-generated labels grow faster, while those dominated by random labels have nearly zero late slopes. Figure~\ref{ts}(c) shows that \textbf{the measured Structance $S$ is close to the true teacher-label fraction $f_s$}. The panel also shows the endpoint-calibrated estimate $S'$.
The calibration maps the estimates at $f_s=0$ and $f_s=1$ to $0$ and $1$, respectively.

\textbf{Separating Rules from Lookup Tables.} For a dataset containing a fraction $f_s$ of teacher-generated labels, ideal teacher learning and a finite capacity for random-label memorization predict a second-regime slope of $f_s$ for $\bar c(N)$. First, the information gain can be decomposed into contributions from structured and randomly labeled samples:
\[
\begin{aligned}
\stC(N)
&= N\frac{\ln V-\stL(N)}{\ln 2}\\
&= N\log_2 V-\frac{N}{\ln 2}
\big[f_s L_{\mathrm{s}}(N) +(1-f_s)L_{\mathrm{r}}(N)\big],
\end{aligned}
\]
where $L_{\mathrm{s}}(N)$ and $L_{\mathrm{r}}(N)$ denote
the average cross-entropy losses on structured and
randomly labeled samples, respectively.

Over the range of dataset sizes used to estimate the slope,
we assume that the information gain from random labels has
saturated at a constant $C_0$, independent of $N$, such that
\[
C_0=\frac{(1-f_s)N}{\ln 2}
\left[\ln V-L_{\mathrm{r}}(N)\right].
\]
We further assume that the network fully captures the
deterministic teacher rule, so that $L_{\mathrm{s}}(N)=0$
throughout this range. Substituting these assumptions into
the expression for $\stC(N)$ yields
\[
\begin{aligned}
\stC(N)
&=N\log_2 V-(1-f_s)N\log_2 V+C_0\\
&=f_sN\log_2 V+C_0.
\end{aligned}
\]
Thus, beyond $N_\times$ the information gain grows linearly with the
dataset size, with a slope determined by the fraction of structured
samples. Under these assumptions, Structance
(Definition~\ref{st:def:structance}) equals the true structured fraction:
\[
\begin{aligned}
S
&=\frac{\bar c(N_2)-\bar c(N_1)}
{N_2-N_1}\\
&=s_2=f_s,
\end{aligned}
\]
where $s_2$ is the second-regime slope. The free intercept of the fit
absorbs the plateau $C_0$.

\begin{figure}[t]
\centering
\includegraphics[width=\textwidth]{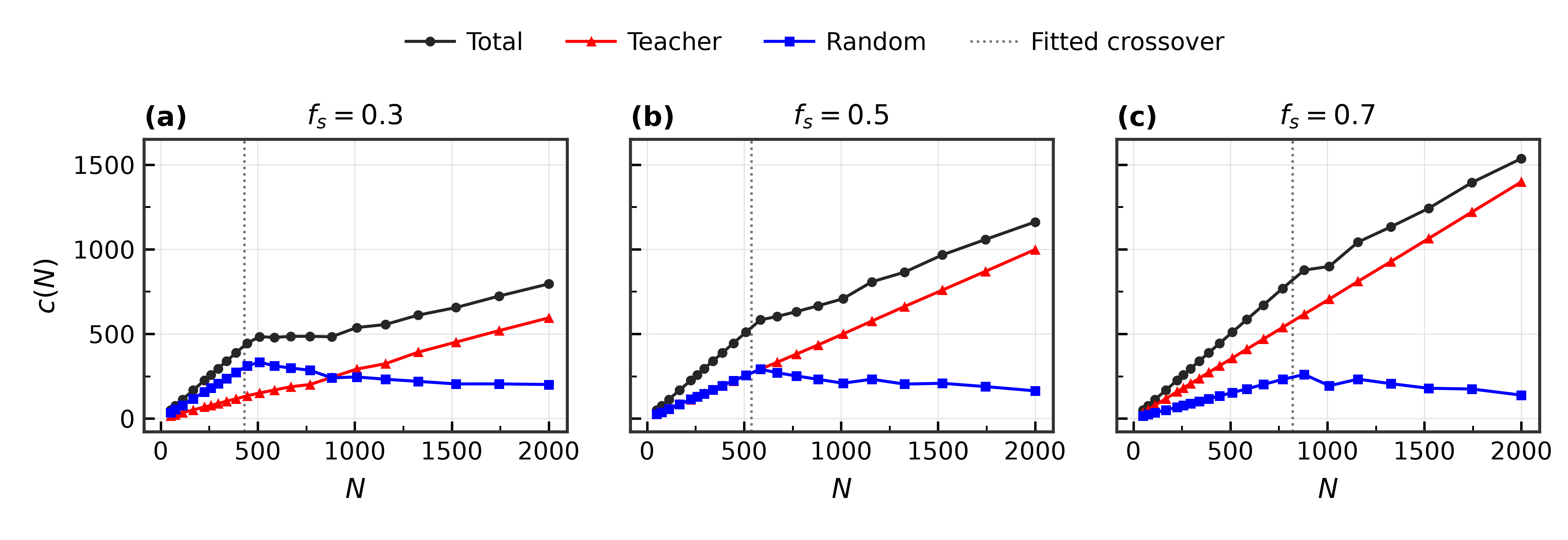}
\caption{\textbf{Superposition of structured and memorized information gains.} Additive decomposition of the total normalized training information gain $c(N)$ (black circles) into teacher-labeled ($g_i=+1$, red triangles) and randomly labeled ($g_i=-1$, blue squares) subsets for the gated teacher--student experiment ($V=10$, seed $1000$) at (a) $f_s=0.3$, (b) $f_s=0.5$, and (c) $f_s=0.7$. Dotted vertical lines mark the fitted total-gain crossovers. Teacher-labeled gain grows linearly at normalized slope $\approx f_s$ throughout, whereas randomly labeled gain grows at slope $\approx 1-f_s$ before the crossover and peaks and slowly declines afterward.}
\label{fig:ts_superposition}
\end{figure}
\textbf{Superposition.} We analyze information gain separately on teacher-labeled and randomly labeled samples to verify this additive decomposition (Figure~\ref{fig:ts_superposition}, $f_s\in\{0.3, 0.5, 0.7\}$; fitting details in Appendix~\ref{app:details:ts}). The total $c(N)$--$N$ curve is a superposition of two distinct learning behaviors occurring simultaneously inside the network. Across the entire measured range, the teacher-labeled contribution grows nearly linearly with normalized late slopes $0.299$, $0.499$, and $0.699$, closely matching $f_s$. In contrast, the randomly labeled contribution exhibits the two-regime memorization profile: before the crossover $N_\times$, it rises linearly with slope close to $1-f_s$ so that the total gain maintains unit slope; beyond $N_\times$, once memorization capacity is exhausted, it stops growing and slowly recedes. This decomposition explains why Structance closely estimates the structural fraction of the dataset: as $N$ grows, the information gain on random noise saturates and continuing growth reflects the structural part of the dataset.

\section{Structance Reflects the Inductive Bias of a Model}
\label{sec:mdf}

Whether models can generalize depends on data structure and model expressivity. Structance reflects both. In Section~\ref{sec:ts}, we show that Structance measures the structural fraction of the dataset. In this section, we look at model expressivity part: when the data is structured but the model lacks sufficient expressivity to capture it fully, it can still capture \textbf{partial structure} in the data. Furthermore, a model's expressivity is closely tied to its inductive bias: \textbf{when a model's inductive bias matches the data structure, it is more likely to estimate a higher Structance on the data}. This section introduces these two key observations.

\begin{figure}[t]
\centering
\includegraphics[width=\columnwidth]{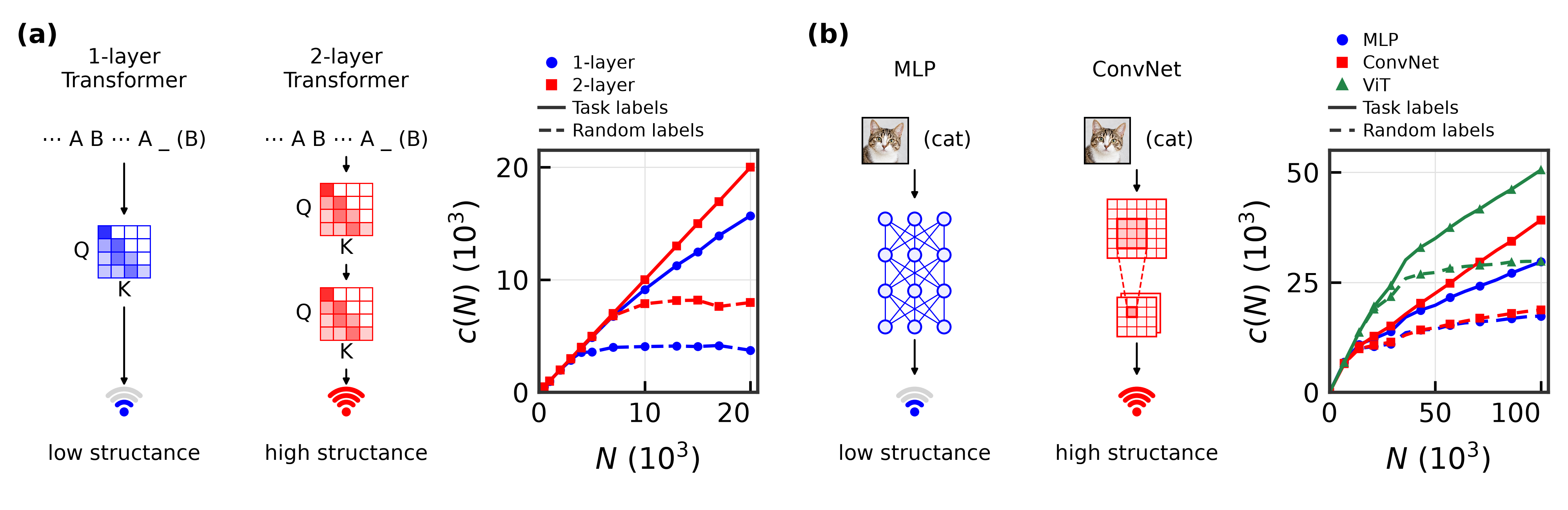}
\caption{\textbf{Structance depends on model--data alignment.} All models attain nonzero Structance on both associative recall and image classification, exceeding the late slopes of their random-label controls, but models whose inductive bias matches the task attain higher Structance. Solid curves show normalized information gain for task labels; dashed curves show random-label controls. (a) On associative recall ($V=20$), the one-layer Transformer (blue circles; $P=13{,}344$ parameters) has $S=0.685$, and the two-layer Transformer (red squares; $P=25{,}696$) has $S=0.999$. The random-label plateaus measure memorization capacity: nearly doubling the parameter count ($1.93\times$) also roughly doubles the plateau, from about $4.0\times10^{3}$ to $8.0\times10^{3}$ targets, or about $1.3$ bits per parameter for both models. (b) On ImageNet ($V=1000$), fits give $S=0.192$ for the MLP (blue circles; $P=198{,}856$), $0.327$ for the ConvNet (red squares; $P=151{,}936$), and $0.304$ for the vision Transformer (ViT, green triangles; $P=138{,}802$). }
\label{mdf}
\end{figure}

\textbf{In-Context Induction and Shortcut Learning.} At the width and head count studied here, the one-layer Transformer falls short of the two-layer model on induction. We consider an induction task known as in-context associative recall, similar to that studied by \citet{zucchet2025emergence}. In this task, a randomly generated query--label pair appears twice in each sequence, and the model must predict the label associated with the second occurrence of the query using the preceding context (Figure~\ref{mdf}(a)). The task can be solved by an induction algorithm that retrieves the label associated with the first occurrence of the query. 

As shown in Figure~\ref{mdf}(a), we compare the in-context associative recall task with a random-label control across a one-layer-attention Transformer and its two-layer counterpart (experimental details in Appendix~\ref{app:details:recall}). The one-layer model gains more information than it does on random targets and has a positive second-regime slope. By comparison, the model with two attention layers achieves a Structance $S\approx1$. Both models see the same data, and hence the same intrinsic gain rate $a^*$ (Corollary~\ref{st:cor:upper}); the gap between their estimates is consistent with a larger mismatch $\Delta_\infty$ of the one-layer model.

\textbf{Symmetry and No Free Lunch.} Structance reflects how well a model's inductive bias aligns with the data structure. For example, translation equivariance is a key inductive bias of convolutional neural networks (CNNs), making them well-suited for capturing spatial structures in natural images. Consistent with this inductive bias, CNNs estimate higher Structance than MLPs on ImageNet (Figure~\ref{mdf}(b); experimental details in Appendix~\ref{app:details:imagenet}). Both CNNs and MLPs exhibit a steeper $c(N)$--$N$ slope on ImageNet labels than on random labels, aligning with the partial-structure-capturing argument. 

Notably, two differences emerge compared to the in-context associative recall task. First, neither the MLP nor the CNN achieves a Structance close to $S=1$. Corollary~\ref{st:cor:upper} suggests two possible explanations: either the ImageNet classification task is not fully structured ($a^* < 1$), or neither model can fully capture its underlying structure ($\Delta_\infty > 0$), analogously to the lower Structance of our one-layer model on associative recall. While studies note that natural images often contain multiple objects—making single-label supervision potentially ambiguous and leading to label uncertainty~\cite{beyer2020we,northcutt2021pervasive}—it remains plausible that the ImageNet dataset is not fully structured. At the same time, the fact that humans easily recognize objects does not guarantee that current neural networks implement the same algorithms, making the inability hypothesis equally viable. 

Second, across the measured second regime, the fitted slope remains positive even for randomly assigned ImageNet labels, contrasting with the in-context associative recall task. This may reflect memorization over a finite range of $N$~\citep{zhang2017rethinking,arpit2017closer}. Appendix~\ref{st:app:randomlimit} rules out persistent positive gain for i.i.d.\ uniform labels in a fixed finite predictor family. Here labels are permuted within balanced blocks.

\begin{wrapfigure}{R}{0.50\textwidth}
\vspace{-1.0\baselineskip}
\centering
\includegraphics[width=\linewidth]{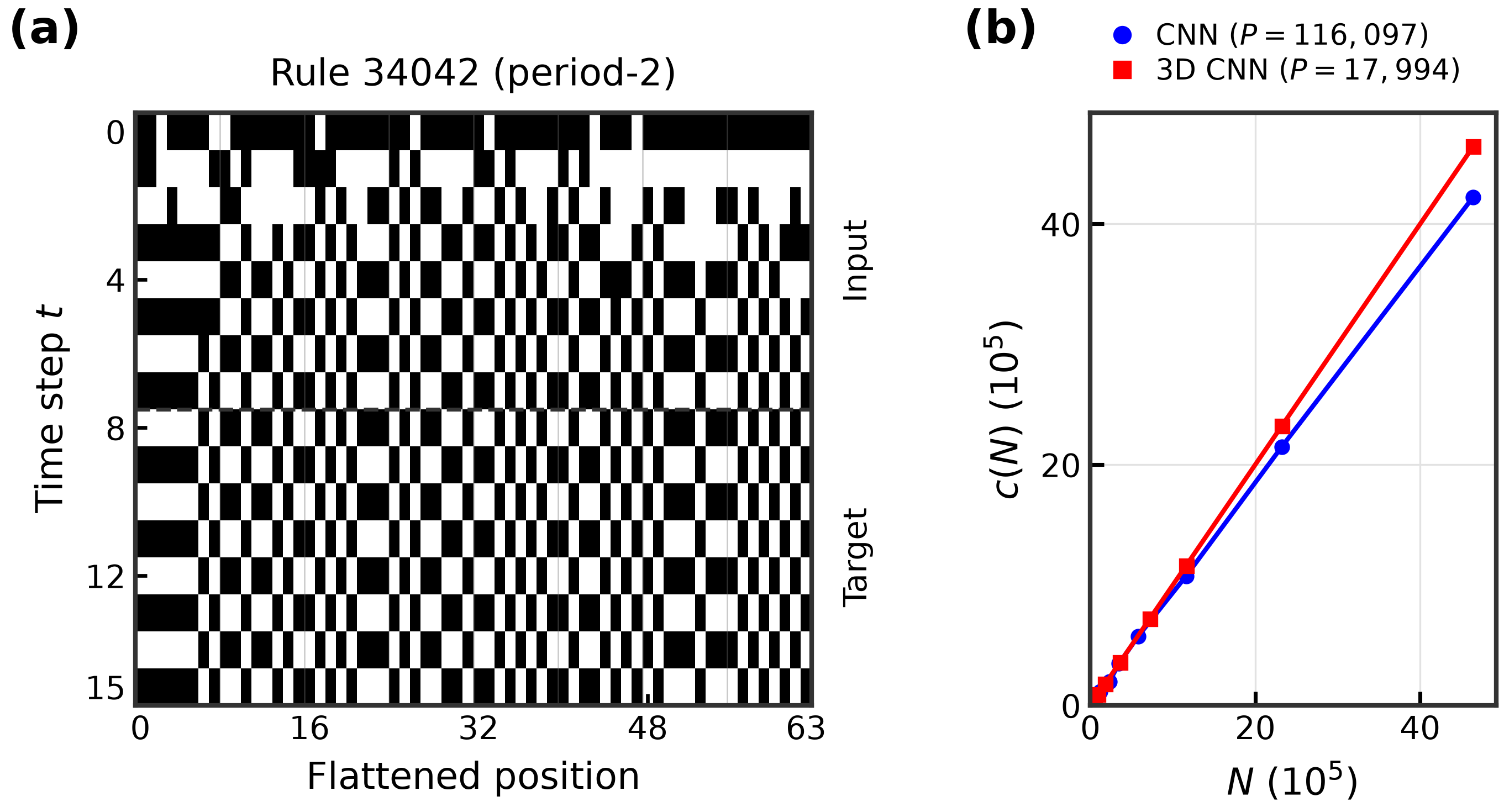}
\vspace{-0.5\baselineskip}
\caption{\textbf{Model--data fitness on multi-rule 2D cellular automata.} (a) Space--time diagram of a $16$-step trajectory on an $8\times 8$ torus (flattened row-by-row to $64$ cells; black $=1$, white $=0$) under Rule~$34042$ (period-$2$ orbit), split into observed context (\emph{Input}, $t=0$--$7$) and predicted future (\emph{Target}, $t=8$--$15$). (b) Normalized information gain $c(N)$ ($V=2$) versus prediction targets $N$ (both in units of $10^5$): the 3D CNN (red squares, $P=17{,}994$) tracks the unit-slope diagonal with $S=1.000$, outperforming the $6.5\times$ larger 2D CNN (blue circles, $P=116{,}097$, $S=0.900$).}
\label{fig:ca_fitness}
\vspace{-0.5\baselineskip}
\end{wrapfigure}

\textbf{Spatiotemporal Inductive Bias in Cellular Automata.} To test model--data fitness when each example evolves under its own unobserved dynamical law, we turn to multi-rule two-dimensional cellular automata (CA). Each trajectory evolves a binary $8\times 8$ periodic grid (torus) for $16$ time steps under a trajectory-specific outer-totalistic Life-like rule, filtered so that the context prefix uniquely determines the future rollout ($H(Y\mid X)=0$, $a^*=1$; details in Appendix~\ref{app:details:ca}). Conditioned only on the first $8$ frames ($t=0,\ldots,7$) without the rule identity, the model must predict the remaining $8$ frames ($t=8,\ldots,15$), yielding $512$ binary targets per trajectory. Because each trajectory follows its own rule, which must be inferred from the context prefix, memorizing per-rule lookup tables cannot scale; achieving $S=1$ requires inducing the local transition rule in context from consecutive frames and rolling it forward. Figure~\ref{fig:ca_fitness}(a) shows an example trajectory. In this case, the dynamics settle into a period-$2$ orbit.

We compare two convolutional architectures with contrasting spatiotemporal inductive biases (Appendix~\ref{app:details:ca}): a standard spatial \emph{2D CNN} (\emph{CNN} in Figure~\ref{fig:ca_fitness}(b), $P=116{,}097$ parameters, which stacks frames along the channel axis) and a $6.5\times$ smaller \emph{3D CNN} ($P=17{,}994$ parameters, using learned 3D spatiotemporal convolution kernels). Although the 2D CNN is equivariant to spatial translations on the torus, stacking frames along the channel dimension assigns separate weights to different frame offsets rather than enforcing a time-invariant local update operator. By contrast, the 3D CNN applies a shared local transition detector across $(t,x,y)$ that directly mirrors CA rule evaluation. 

As shown in Figure~\ref{fig:ca_fitness}(b), despite having $6.5\times$ fewer parameters, the 3D CNN tracks the lossless diagonal $c(N) = N$ across the entire range up to $N = 4.64\times 10^6$, attaining Structance $S = 1.000$ and achieving $99.1\%$--$99.3\%$ exact $8$-frame closed-loop rollout accuracy ($99.9\%$ cell accuracy) on held-out trajectories at large $N$. By contrast, the larger 2D CNN stays near the diagonal at small $N$ before bending systematically downward once the dataset size outgrows memorization ($N \geq 5.81\times 10^5$), yielding a lower Structance ($S = 0.900$) and reaching only $22.0\%$ exact $8$-frame rollout accuracy ($74.6\%$ cell accuracy) at $N = 4.64\times 10^6$. Together, these curves show that accessible structure is governed by architectural model--data fitness rather than raw parameter count: aligning inductive bias with the data's spatiotemporal symmetry unlocks essentially all intrinsic structure ($S \approx a^* = 1$) at a fraction of the model size.

\textbf{Are Images Structured?} The modest Structance observed on ImageNet ($S\approx 0.33$ for the ConvNet in Figure~\ref{mdf}(b)) raises a basic question: are images inherently less structured than symbolic tasks, or does single-label supervision over multi-object scenes introduce label ambiguity that caps Structance? To separate visual recognition from labeling ambiguity, we construct a controlled synthetic benchmark of scenes containing $K\in\{1,2,3,4\}$ non-overlapping distinct shapes drawn from $V=10$ geometric classes (Figure~\ref{fig:shapes_multiobject}(a); experimental details in Appendix~\ref{app:details:shapes}). We train a compact four-layer CNN ($19{,}770$ parameters) under two single-label rules that coincide at $K=1$: \emph{largest-object labels}, which deterministically name the shape with the largest pixel area, and \emph{random-object labels}, which assign the class of one of the $K$ visible objects uniformly at random (fixed per image).

\begin{figure}[t]
\centering
\includegraphics[width=\textwidth]{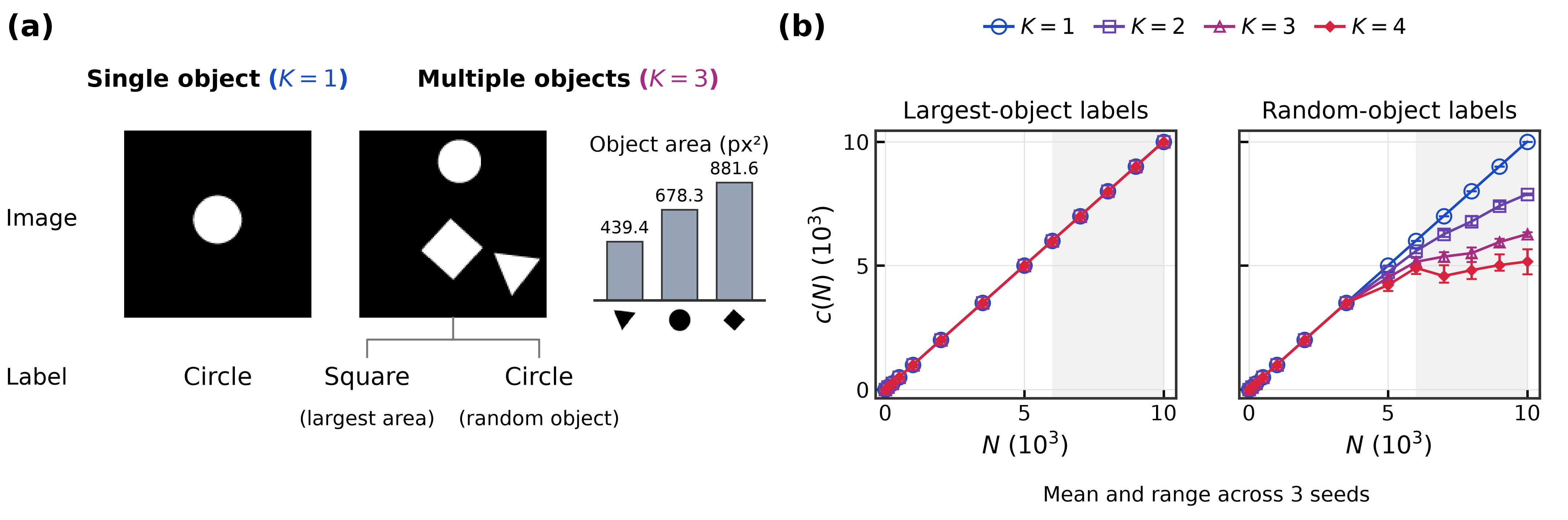}
\caption{\textbf{Multi-object scenes and single-label ambiguity in synthetic shape images.}  (a) Example $128\times 128$ grayscale scenes with $K=1$ or $K=3$ distinct shapes drawn from $V=10$ classes. For $K>1$, \emph{largest-area labels} deterministically select the shape with the largest pixel area, whereas \emph{random-object labels} choose one of the $K$ visible objects uniformly at random. (b) Normalized information gain $c(N)$ of a four-layer CNN ($19{,}770$ parameters) versus training set size $N$; points and error bars show the mean and min--max range across three seeds, and the shaded band marks the tail fitting window. Largest-object supervision yields $S=1.000$ for all $K\in\{1,2,3,4\}$, whereas random-object supervision reduces mean Structance to $0.573$, $0.282$, and $0.095$ for $K=2,3,4$.}
\label{fig:shapes_multiobject}
\end{figure}
As shown in Figure~\ref{fig:shapes_multiobject}(b), under largest-object labels the CNN tracks the unit-slope diagonal $c(N) = N$ for every $K\in\{1,2,3,4\}$, achieving mean Structance $S=1.000$ (and $>97\%$ test accuracy at $N=10{,}000$). Thus, even multi-object images are fully structured for a CNN when paired with a deterministic, learnable labeling rule. Under random-object labels, however, multi-object scenes carry irreducible label entropy $H(Y\mid X)=\log_2 K$ bits, capping the intrinsic gain rate at $a^*=1-\log_2 K/\log_2 V$ ($0.699$, $0.523$, and $0.398$ for $K=2,3,4$). Empirically, the gain curves bend downward once $N\gtrsim 4{,}000$--$5{,}000$, and mean Structance falls from $1.000$ ($K=1$) to $0.573$ ($K=2$), $0.282$ ($K=3$), and $0.095$ ($K=4$). Random selection among visible objects reduces label predictability even when the images are unchanged.

\begin{figure}[t]
\centering
\includegraphics[width=\textwidth]{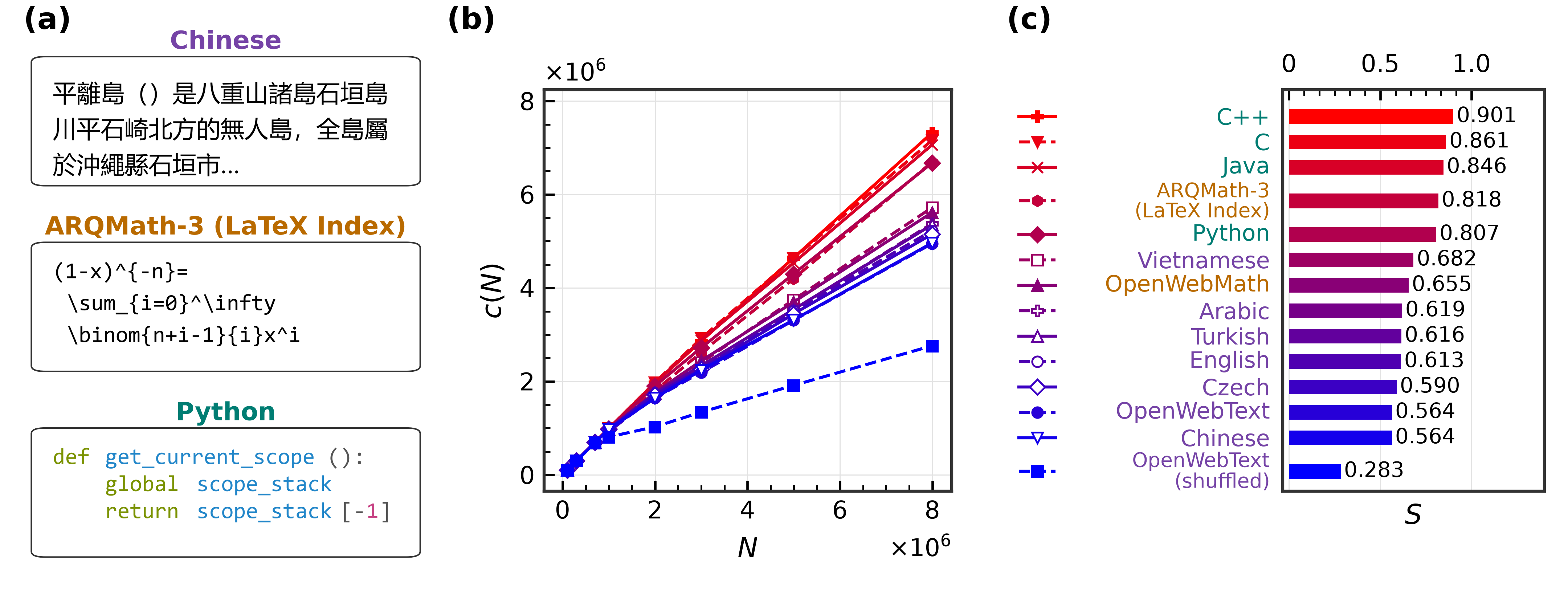}
\caption{\textbf{Comparing corpora on a common Structance ruler.} (a) Representative excerpts from Chinese Wikipedia, the ARQMath-3 LaTeX formula index, and Python source code. (b) Normalized token-level information gain $c(N)$ versus the number $N$ of next-token prediction targets ($V=50{,}257$). Different corpora share a common slope at small $N$, and then split according to their Structance. (c) Ranking of the 14 corpora by Structance $S$. Programming languages ($0.807$--$0.901$) and formal LaTeX expressions ($0.818$) rank above all natural-language corpora ($0.564$--$0.682$). Label colors denote natural language (purple), mathematics (orange), and code (teal).}
\label{copora}
\end{figure}
\section{Using Structance as a Ruler}
\label{sec:ruler}

Once the model architecture and training protocol are fixed, Structance serves as a universal ruler for comparing datasets: the fixed model acts as a probe, and its second-regime slope quantifies the learnable structure accessible to that probe. In this section, we use a fixed GPT-2-style Transformer probe to place natural languages, mathematical text, and source code on a common scale (Section~\ref{sec:ruler:fixed}), show how corpus-specific tokenizers reduce the bias of shared GPT-2 BPE (Section~\ref{sec:ruler:tokenizer}), and examine how Structance responds to mixing datasets (Section~\ref{sec:ruler:mixture}). We find a clear hierarchy of formalism: \textbf{programming languages and standalone LaTeX formulas score higher than natural languages---for example, Python has substantially higher Structance than both English and Chinese.}

\subsection{A Hierarchy of Formalism Under a Fixed Probe}
\label{sec:ruler:fixed}

\textbf{Datasets and tokenization.} We compare 14 corpora, including one shuffled control, spanning general web text, mathematics, source code, and multilingual encyclopedic prose. Specifically, we use OpenWebText~\citep{gokaslan2019openwebtext} for web text; OpenWebMath~\citep{paster2024openwebmath} and the ARQMath-3 LaTeX formula index for mathematical text; the Python, C, C++, and Java subsets of The Stack v2~\citep{lozhkov2024starcoder} for source code; and the Wikipedia snapshot in six languages (English, Vietnamese, Turkish, Czech, Chinese, and Arabic) for different languages. As a baseline control, we globally permute the original GPT-2 token stream of OpenWebText, preserving its unigram counts before decoding and retokenization. We train an independent byte-level BPE tokenizer of identical vocabulary size ($V=50{,}257$) from scratch on a held-out span of each corpus (preprocessing and tokenization details are in Appendix~\ref{app:details:corpora}). 

\textbf{Model and training.} For each corpus and prefix size up to $N\approx 8\times 10^6$ targets, we train a fixed $7.36$M-parameter four-layer causal Transformer probe from scratch on $1{,}024$-token blocks using AdamW until training loss converges, evaluating information gain at the checkpoint with the lowest full-prefix training loss (architecture and optimization details are in Appendix~\ref{app:details:corpora}).

\textbf{Results.} Figure~\ref{copora} presents the normalized gain curves and the resulting Structance hierarchy. All four programming languages sit near the top of the ruler---C++ ($0.901$), C ($0.861$), Java ($0.846$), and Python ($0.807$)---cleanly surpassing every natural-language corpus. Mathematical corpora reflect their degree of formalization: standalone symbolic expressions in ARQMath-3 ($0.818$) group with source code, whereas OpenWebMath ($0.655$), which interleaves equations with natural-language exposition, falls within the natural-language range. Across natural languages, all six Wikipedia editions and OpenWebText cluster within a narrow band from $0.564$ to $0.682$: Vietnamese ($0.682$), Arabic ($0.619$), Turkish ($0.616$), English ($0.613$), Czech ($0.590$), OpenWebText ($0.564$), and Chinese ($0.564$). Globally shuffling OpenWebText cuts its Structance in half from $0.564$ to $0.283$: the residual $0.283$ is consistent with the gain from nonuniform unigram frequencies alone. Under matched vocabulary sizes and an identical probe, Python ($0.807$) is thus substantially more structured than both English ($0.613$) and Chinese ($0.564$).

\subsection{Why Corpus-Specific Tokenizers? Reducing Tokenizer Bias}
\label{sec:ruler:tokenizer}

Why train a separate tokenizer for each corpus instead of applying a single off-the-shelf vocabulary such as GPT-2 BPE~\citep{radford2019language}? Tokenization acts as a static front-end compressor prior to the neural network (see also Appendix~\ref{app:tokenization} for changing different tokenizers on the same dataset). Let $B$ denote the raw UTF-8 byte length of the $N$ target tokens, so that uniform byte coding costs $8B$ bits. Total byte-level information gain $C_{\mathrm{total}}(N)$ decomposes additively into a tokenizer gain $C_{\mathrm{tokenizer}}(N)$ and the token-level model gain $C_{\mathrm{model}}(N)$ of Definition~\ref{st:def:gain}:
\begin{equation}
C_{\mathrm{total}}(N)
= 8B - \frac{N L(N)}{\ln 2}
= \underbrace{\bigl(8B - N\log_2 V\bigr)}_{C_{\mathrm{tokenizer}}(N)}
+ \underbrace{N\!\left(\log_2 V - \frac{L(N)}{\ln 2}\right)}_{C_{\mathrm{model}}(N)}.
\label{eq:byte_decomposition}
\end{equation}

\begin{wrapfigure}{r}{0.45\textwidth}
\vspace{-1.0\baselineskip}
\centering
\includegraphics[width=\linewidth]{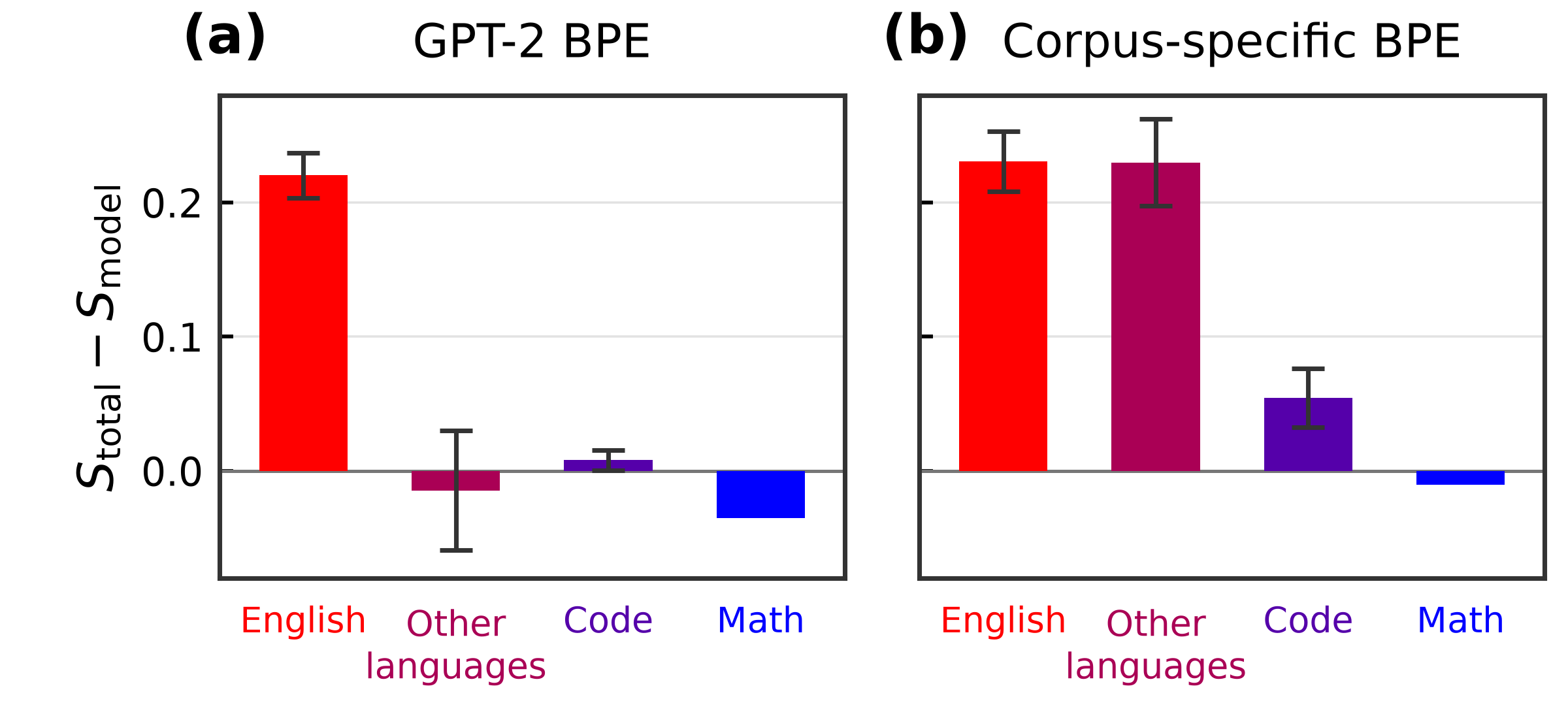}
\vspace{-0.6\baselineskip}
\caption{\textbf{Tokenizer bias of shared GPT-2 BPE.} Byte-level minus token-level Structance $S_{\mathrm{total}} - S_{\mathrm{model}}$ across English ($n=2$), other languages ($n=5$), code ($n=4$), and LaTeX math ($n=1$; mean $\pm$ SD). (a) Shared GPT-2 BPE favors English while penalizing other scripts. (b) Corpus-specific BPE narrows the gap between the two natural-language groups.}
\label{fig:tokenizer_bias}
\vspace{-0.6\baselineskip}
\end{wrapfigure}
Defining the \emph{tokenizer efficiency} $h = 8B/N$ in raw bits per token (which is effectively constant across prefix sizes $N$ for a fixed corpus and tokenizer). The role of $h$ is similar to $\log_2 V$: it places $C_{\mathrm{total}}(N)$ and $C_{\mathrm{tokenizer}}(N)$ on a common unit-slope token scale against $N$, just as $\log_2 V$ normalizes $C_{\mathrm{model}}(N)$. Taking second-regime slopes with respect to $N$, we define byte-level Structance $S_{\mathrm{total}}$ as the late slope of $C_{\mathrm{total}}(N)/h$, tokenizer Structance $S_{\mathrm{tokenizer}}$ as the slope of $C_{\mathrm{tokenizer}}(N)/h$, and model Structance $S_{\mathrm{model}}$ as the late slope of $c(N)=C_{\mathrm{model}}(N)/\log_2 V$ (matching $S$ in Figure~\ref{copora}). These slopes quantify how much byte-level regularity is absorbed upfront by subword tokenization rather than left for the Transformer to predict.

As shown in Figure~\ref{fig:tokenizer_bias}(a), applying the English-trained GPT-2 BPE across all corpora introduces a strong tokenizer bias toward its training domain. GPT-2 BPE merges frequent English words into single tokens ($>4.2$ bytes/token, $S_{\mathrm{tokenizer}}>0$), yielding a large positive tokenizer contribution on English Wikipedia and OpenWebText ($S_{\mathrm{total}} - S_{\mathrm{model}} = +0.220 \pm 0.017$). By contrast, on the five non-English languages GPT-2 BPE fragments characters and diacritics into short byte pieces, driving $S_{\mathrm{total}} - S_{\mathrm{model}}$ slightly negative ($-0.015 \pm 0.045$; down to $-0.081$ on Chinese where $1.40$ bytes/token gives $S_{\mathrm{tokenizer}}=-0.395$), alongside near-zero or negative gaps on source code ($+0.008 \pm 0.008$) and ARQMath-3 formulas ($-0.035$).

Under such a mismatched vocabulary, structure that is ignored by tokenizer is reflected by the Transformer model (for instance, pushing $S_{model}$ for Chinese to $0.795$ and Arabic to $0.863$ under GPT-2 BPE) while shrinking the raw text visible within a $1{,}024$-token window. Training a corpus-specific BPE ($V=50{,}257$) on each dataset substantially reduces this asymmetry (Figure~\ref{fig:tokenizer_bias}(b)): the non-English language group rises to $S_{\mathrm{total}} - S_{\mathrm{model}} = +0.230 \pm 0.032$, virtually matching English ($+0.231 \pm 0.022$). This closer match in subword compression makes comparisons of $S_{\mathrm{model}}$ less sensitive to tokenizer bias.

\subsection{Structance of Mixed Corpora}
\label{sec:ruler:mixture}

So far, we have considered individual datasets and gated mixtures of structured and random data. What happens when we mix two structured datasets without explicitly identifying their domains? How does Structance vary with the mixing fraction? If the preceding context rapidly identifies which component generated a sequence and a single shared network can represent both distributions without severe capacity interference, the mixture's asymptotic gain rate should interpolate approximately linearly between its pure-component endpoints, $S(\alpha)\approx \alpha S(1) + (1-\alpha)S(0)$, whereas $S(\alpha)$ will be slightly below the endpoint chord if the algorithms for two dataset compete with each other.

\begin{figure}[t]
\centering
\includegraphics[width=\textwidth]{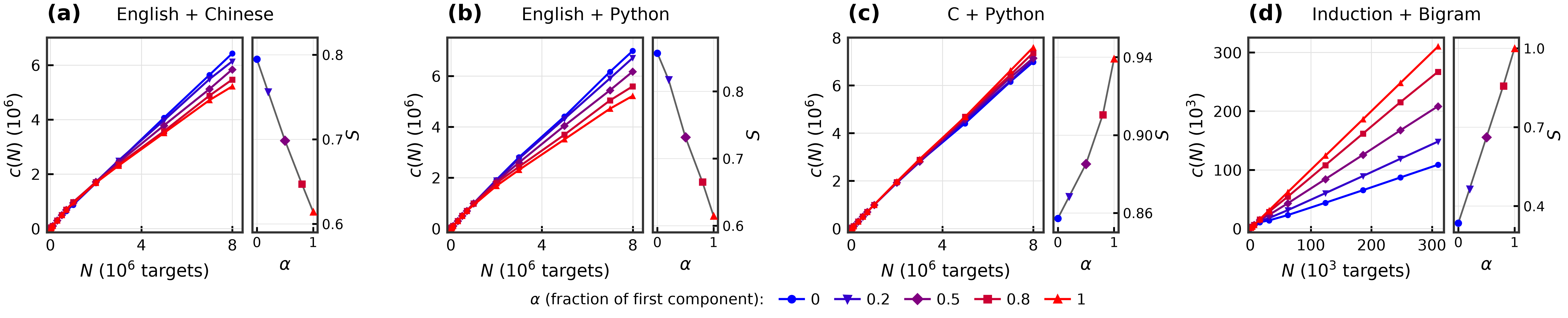}
\caption{\textbf{Structance interpolates smoothly across real and synthetic data mixtures.} Each panel plots normalized information gain $c(N)$ versus prediction targets $N$ (left) and fitted second-regime Structance $S$ versus the fraction $\alpha\in\{0,0.2,0.5,0.8,1\}$ of the first-named component (right). (a--c) Pairwise block-level mixtures of real corpora---\emph{English + Chinese}, \emph{English + Python}, and \emph{C + Python}---tokenized with a single shared GPT-2 BPE vocabulary ($V=50{,}257$) and probed with the $7.36$M-parameter Transformer up to $N\approx 8\times 10^6$ targets. (d) Controlled synthetic mixture of deterministic periodic \emph{Induction} ($a^*=1$) and a stochastic Markov \emph{Bigram} chain ($a^*=0.35$) over $V=64$ tokens (sequence length $32$, final-token supervision), probed with a two-layer causal Transformer ($27{,}776$ parameters) up to $N=3.1\times 10^5$ targets.}
\label{fig:corpus_mixtures}
\end{figure}

\textbf{Real-world corpus mixtures.} Figure~\ref{fig:corpus_mixtures}(a--c) tests three pairwise mixtures spanning natural language and source code: \emph{English + Chinese} (language--language), \emph{English + Python} (language--code), and \emph{C + Python} (code--code). For each pair and mixing ratio $\alpha\in\{0,0.2,0.5,0.8,1\}$ ($\alpha$ denoting the share of the first-named corpus), we train the $7.36$M-parameter Transformer probe from scratch across prefix sizes up to $N\approx 8\times 10^6$ targets (mixture construction details are in Appendix~\ref{app:details:corpora}). All real-corpus mixtures here are tokenized uniformly with the shared GPT-2 BPE tokenizer ($V=50{,}257$) rather than training separate tokenizers for each mixture: we do not compare Structance across datasets, so it is more convenient to use a common tokenizer for measuring Structance on their mixtures. Across all three pairs, $S(\alpha)$ varies monotonically and smoothly between the pure endpoints. Both \emph{English + Chinese} and \emph{English + Python} track the linear chord between their endpoints within $|\Delta S|\leq 0.009$. On \emph{C + Python}, $S(\alpha)$ rises monotonically with a mild sub-additive bow of $0.005$--$0.013$ below the linear chord, reflecting shared-parameter allocation counts when both components demand rich syntactic representations.

\textbf{Synthetic mechanism mixture.} To verify this behavior when ground-truth conditional entropies are known exactly, Figure~\ref{fig:corpus_mixtures}(d) mixes two sequence-generating mechanisms over a shared alphabet ($V=64$; Appendix~\ref{app:details:corpora}): a deterministic periodic \emph{Induction} generator ($\alpha=1$, intrinsic gain rate $a^*=1$) and a stochastic Markov \emph{Bigram} chain ($\alpha=0$, $a^*=0.35$). Probed up to $N=3.1\times 10^5$ targets, a two-layer causal Transformer learns both the induction circuit and the bigram transition table within a single set of weights, and measured Structance increases nearly linearly across $\alpha\in\{0,0.2,0.5,0.8,1\}$. Together, real and synthetic mixtures confirm that under a fixed vocabulary and probe, Structance responds proportionally to corpus composition.

\section{Related Work}
\label{sec:related_work}

\subsection{Compression and Description Length}

Compression provides an information-theoretic view of learning, since predictive probabilities determine how efficiently observed data can be encoded \citep{shannon1948communication,cover2006elements}.
For a learned predictor, a complete code must also make the predictor available to the decoder, motivating the MDL trade-off between data fit and model-description cost \citep{rissanen1978mdl,barron1998mdl}.
In neural networks, this requirement is addressed through weight-description costs \citep{hinton1993description} and coding schemes that explicitly transmit or sequentially reconstruct the predictor \citep{blier2018description}.
These ideas have supported linguistic probes that assess both predictive quality and learning effort \citep{voita2020mdl}, as well as studies of prediction--compression equivalence across modalities and its implications for tokenization and scaling \citep{deletang2024compression}.
Building on this coding perspective, our $C(N)$ measures target-code savings relative to uniform prediction, conditional on the inputs and the trained predictor.
We examine how normalized information gain $c(N)$ grows with sample size and use its second-regime slope to measure the structure accessible to the learner.

\subsection{Memorization, Capacity, and Generalization}

Classical capacity theory relates the richness of hypothesis classes to agreement between empirical and population behavior \citep{vapnik1971uniform}; neural VC bounds and interpolation constructions characterize representational capacity \citep{bartlett2019vc,yun2019memorization}. Networks can fit random labels \citep{zhang2017rethinking}, but learning simple patterns depends on data and training \citep{arpit2017closer}, and experiments on recurrent networks distinguish storage capacity from learning difficulty \citep{collins2017capacity}. Memorization plateaus therefore characterize experimental setups, not architectures alone.

Double-descent studies show that increasing capacity beyond interpolation can improve test performance and that sample size and training duration can have nonmonotonic effects \citep{belkin2019reconciling,nakkiran2020deep}. Memorizing labels of rare examples can also be necessary for near-optimal generalization in a long-tailed mixture model \citep{feldman2020longtail}. Structance measures persistent aggregate gains across sample sizes. Other measures address canary exposure \citep{carlini2019secret}, extraction \citep{carlini2021extracting}, and conditional verbatim continuation \citep{carlini2023quantifying}. Closely related, \citet{morris2025memorize} combined code lengths, a reference model, and random-data experiments to distinguish unintended memorization from generalization and estimate language-model capacity. We build on this approach by measuring how quickly information gain continues to grow after memorization saturates. This growth rate quantifies the structure the learner can capture.

\subsection{Usable Information and Task Complexity}

Dataset difficulty has been characterized geometrically \citep{ho2002complexity}, through Task2Vec embeddings based on a probe network's Fisher information to represent tasks and their relationships \citep{achille2019task2vec}, and through information-theoretic accounts of task structure and transfer \citep{achille2021information}. These approaches use models to characterize data and show that task complexity can depend on the model and learning process.

\citet{xu2020usable} introduced predictive $\mathcal{V}$-information, an analogue of mutual information that measures how much conditioning on $X$ reduces the expected log loss for $Y$ relative to the best predictor without $X$ in the same family. \citet{ethayarajh2022difficulty} applied it to dataset difficulty and introduced pointwise measurements. Structance estimates the fraction of structure in a dataset accessible to a given learner. Its uniform baseline counts savings from both unequal target frequencies and input-dependent regularities. Normalizing by the uniform code length $\log_2 V$ puts datasets with different vocabulary sizes on a common scale for comparison under a fixed probe. To see the connection, let $H_{\mathcal{F}}(Y\mid X)$ denote the optimal population log loss in nats for a predictive family $\mathcal{F}$. If a differentiable interpolation of the mean training loss satisfies $\stL(N)\to H_{\mathcal{F}}(Y\mid X)$ and $N\stL'(N)\to0$, then
\[
\bar{c}'(N)
\longrightarrow
1-\frac{H_{\mathcal{F}}(Y\mid X)}{\ln V}.
\]
In practice, we estimate the second-regime slope of $c(N)$ over a finite range of sample sizes. Once the gain from memorization is approximately constant, it contributes mainly to the intercept. We can therefore estimate Structance from training data without excluding memorization or extrapolating to infinite sample size.

\subsection{Learning Curves and Scaling Laws}

Learning-curve studies report empirical power laws \citep{hestness2017scaling}, generalization predictors across model and dataset scales \citep{rosenfeld2020constructive}, and language-model loss scaling \citep{kaplan2020scaling}. Studies of compute-optimal training emphasize joint control of model size and the number of training tokens \citep{hoffmann2022computeoptimal}; theory distinguishes scaling mechanisms \citep{bahri2024scaling}, and pruning can alter error scaling \citep{sorscher2022pruning}. Conventional scaling laws typically describe how prediction loss decreases with data or model size. We study how cumulative normalized information gain $c(N)$ grows with dataset size under a fixed learning procedure. Empirically, we observe a Memory--Structure Transition in the approximately piecewise-linear growth of $c(N)$. The initial slope is close to one, and the typically shallower second-regime slope estimates learnable structure.

\section{Conclusion}
\label{sec:conclusion}

We revisited Shannon's redundancy through the lens of neural networks and introduced Structance as a measure of learnable structure in finite data. Our theory relates the asymptotic rate of normalized information gain to the intrinsic structure of the data and the mismatch between the model and the data. Empirically, we observed a Memory--Structure Transition that allows us to estimate learnable structure from the second-regime slope of $c(N)$.

In a gated teacher--student setup, Structance closely tracked the fraction of teacher-generated labels. Experiments on in-context associative recall and ImageNet showed how Structance reflects the fit between a model's inductive bias and the structure of the data. With a fixed Transformer probe and corpus-specific tokenizers, all four programming language corpora scored above all natural-language corpora. Python, the lowest-scoring code corpus ($S=0.807$), exceeded the highest natural-language score ($S=0.682$).

Together, these results suggest that Shannon's ruler can be recalibrated to measure how much structure a given learner can capture from finite data.

%restatable

\clearpage
\bibliography{references}

@article{shannon1948communication,
  title = {A Mathematical Theory of Communication},
  author = {Shannon, C. E.},
  journal = {Bell System Technical Journal},
  volume = {27},
  number = {3},
  pages = {379--423},
  year = {1948},
  url = {https://onlinelibrary.wiley.com/doi/10.1002/j.1538-7305.1948.tb01338.x},
  doi = {10.1002/j.1538-7305.1948.tb01338.x}
}

@article{rissanen1978mdl,
  title = {Modeling by shortest data description},
  author = {Rissanen, Jorma},
  journal = {Automatica},
  volume = {14},
  number = {5},
  pages = {465--471},
  year = {1978},
  url = {https://www.sciencedirect.com/science/article/pii/0005109878900055},
  doi = {10.1016/0005-1098(78)90005-5}
}

@article{barron1998mdl,
  title = {The Minimum Description Length Principle in Coding and Modeling},
  author = {Barron, Andrew and Rissanen, Jorma and Yu, Bin},
  journal = {IEEE Transactions on Information Theory},
  volume = {44},
  number = {6},
  pages = {2743--2760},
  year = {1998},
  url = {https://ieeexplore.ieee.org/document/720554/},
  doi = {10.1109/18.720554}
}

@inproceedings{hinton1993description,
  title = {Keeping the Neural Networks Simple by Minimizing the Description Length of the Weights},
  author = {Hinton, Geoffrey E. and van Camp, Drew},
  booktitle = {Proceedings of the Sixth Annual Conference on Computational Learning Theory},
  pages = {5--13},
  publisher = {Association for Computing Machinery},
  year = {1993},
  url = {https://doi.org/10.1145/168304.168306},
  doi = {10.1145/168304.168306}
}

@inproceedings{blier2018description,
  title = {The Description Length of Deep Learning Models},
  author = {Blier, L{\'e}onard and Ollivier, Yann},
  booktitle = {Advances in Neural Information Processing Systems},
  volume = {31},
  year = {2018},
  url = {https://proceedings.neurips.cc/paper_files/paper/2018/hash/3b712de48137572f3849aabd5666a4e3-Abstract.html},
  eprint = {1802.07044},
  archivePrefix = {arXiv},
  publisher = {Curran Associates, Inc.},
  editor = {Bengio, S. and Wallach, H. and Larochelle, H. and Grauman, K. and Cesa-Bianchi, N. and Garnett, R.}
}

@inproceedings{voita2020mdl,
  title = {Information-Theoretic Probing with Minimum Description Length},
  author = {Voita, Elena and Titov, Ivan},
  booktitle = {Proceedings of the 2020 Conference on Empirical Methods in Natural Language Processing (EMNLP)},
  pages = {183--196},
  publisher = {Association for Computational Linguistics},
  year = {2020},
  url = {https://aclanthology.org/2020.emnlp-main.14/},
  doi = {10.18653/v1/2020.emnlp-main.14},
  eprint = {2003.12298},
  archivePrefix = {arXiv}
}

@inproceedings{zhang2017rethinking,
  title = {Understanding Deep Learning Requires Rethinking Generalization},
  author = {Zhang, Chiyuan and Bengio, Samy and Hardt, Moritz and Recht, Benjamin and Vinyals, Oriol},
  booktitle = {International Conference on Learning Representations},
  year = {2017},
  url = {https://openreview.net/forum?id=Sy8gdB9xx},
  eprint = {1611.03530},
  archivePrefix = {arXiv}
}

@inproceedings{arpit2017closer,
  title = {A Closer Look at Memorization in Deep Networks},
  author = {Arpit, Devansh and Jastrz{\k{e}}bski, Stanis{\l}aw and Ballas, Nicolas and Krueger, David and Bengio, Emmanuel and Kanwal, Maxinder S. and Maharaj, Tegan and Fischer, Asja and Courville, Aaron and Bengio, Yoshua and Lacoste-Julien, Simon},
  booktitle = {Proceedings of the 34th International Conference on Machine Learning},
  series = {Proceedings of Machine Learning Research},
  volume = {70},
  pages = {233--242},
  publisher = {PMLR},
  year = {2017},
  url = {https://proceedings.mlr.press/v70/arpit17a.html},
  eprint = {1706.05394},
  archivePrefix = {arXiv}
}

@inproceedings{collins2017capacity,
  title = {Capacity and Trainability in Recurrent Neural Networks},
  author = {Collins, Jasmine and Sohl-Dickstein, Jascha and Sussillo, David},
  booktitle = {International Conference on Learning Representations},
  year = {2017},
  url = {https://research.google/pubs/capacity-and-trainability-in-recurrent-neural-networks/},
  eprint = {1611.09913},
  archivePrefix = {arXiv}
}

@inproceedings{yun2019memorization,
  title = {Small {ReLU} Networks Are Powerful Memorizers: A Tight Analysis of Memorization Capacity},
  author = {Yun, Chulhee and Sra, Suvrit and Jadbabaie, Ali},
  booktitle = {Advances in Neural Information Processing Systems},
  volume = {32},
  year = {2019},
  url = {https://papers.neurips.cc/paper_files/paper/2019/hash/dbea3d0e2a17c170c412c74273778159-Abstract.html},
  eprint = {1810.07770},
  archivePrefix = {arXiv},
  publisher = {Curran Associates, Inc.},
  editor = {Wallach, H. and Larochelle, H. and Beygelzimer, A. and d'Alch{\'e}-Buc, F. and Fox, E. and Garnett, R.}
}

@inproceedings{carlini2019secret,
  title = {The Secret Sharer: Evaluating and Testing Unintended Memorization in Neural Networks},
  author = {Carlini, Nicholas and Liu, Chang and Erlingsson, {\'U}lfar and Kos, Jernej and Song, Dawn},
  booktitle = {28th USENIX Security Symposium (USENIX Security 19)},
  pages = {267--284},
  publisher = {USENIX Association},
  year = {2019},
  url = {https://www.usenix.org/conference/usenixsecurity19/presentation/carlini},
  eprint = {1802.08232},
  archivePrefix = {arXiv}
}

@inproceedings{carlini2021extracting,
  title = {Extracting Training Data from Large Language Models},
  author = {Carlini, Nicholas and Tram{\`e}r, Florian and Wallace, Eric and Jagielski, Matthew and Herbert-Voss, Ariel and Lee, Katherine and Roberts, Adam and Brown, Tom and Song, Dawn and Erlingsson, {\'U}lfar and Oprea, Alina and Raffel, Colin},
  booktitle = {30th USENIX Security Symposium (USENIX Security 21)},
  pages = {2633--2650},
  publisher = {USENIX Association},
  year = {2021},
  url = {https://www.usenix.org/conference/usenixsecurity21/presentation/carlini-extracting},
  eprint = {2012.07805},
  archivePrefix = {arXiv}
}

@inproceedings{carlini2023quantifying,
  title = {Quantifying Memorization Across Neural Language Models},
  author = {Carlini, Nicholas and Ippolito, Daphne and Jagielski, Matthew and Lee, Katherine and Tram{\`e}r, Florian and Zhang, Chiyuan},
  booktitle = {International Conference on Learning Representations},
  year = {2023},
  url = {https://arxiv.org/abs/2202.07646},
  eprint = {2202.07646},
  archivePrefix = {arXiv}
}

@inproceedings{feldman2020longtail,
  title = {Does Learning Require Memorization? A Short Tale about a Long Tail},
  author = {Feldman, Vitaly},
  booktitle = {Proceedings of the 52nd Annual ACM SIGACT Symposium on Theory of Computing},
  pages = {954--959},
  publisher = {Association for Computing Machinery},
  year = {2020},
  url = {https://doi.org/10.1145/3357713.3384290},
  doi = {10.1145/3357713.3384290},
  eprint = {1906.05271},
  archivePrefix = {arXiv}
}

@article{bartlett2019vc,
  title = {Nearly-tight {VC}-dimension and Pseudodimension Bounds for Piecewise Linear Neural Networks},
  author = {Bartlett, Peter L. and Harvey, Nick and Liaw, Christopher and Mehrabian, Abbas},
  journal = {Journal of Machine Learning Research},
  volume = {20},
  number = {63},
  pages = {1--17},
  year = {2019},
  url = {https://jmlr.org/papers/v20/17-612.html},
  eprint = {1703.02930},
  archivePrefix = {arXiv}
}

@inproceedings{xu2020usable,
  title = {A Theory of Usable Information under Computational Constraints},
  author = {Xu, Yilun and Zhao, Shengjia and Song, Jiaming and Stewart, Russell and Ermon, Stefano},
  year = {2020},
  booktitle = {International Conference on Learning Representations},
  url = {https://openreview.net/forum?id=r1eBeyHFDH}
}

@inproceedings{ethayarajh2022difficulty,
  title = {Understanding Dataset Difficulty with {$\mathcal{V}$}-Usable Information},
  author = {Ethayarajh, Kawin and Choi, Yejin and Swayamdipta, Swabha},
  year = {2022},
  booktitle = {Proceedings of the 39th International Conference on Machine Learning},
  series = {Proceedings of Machine Learning Research},
  volume = {162},
  pages = {5988--6008},
  publisher = {PMLR},
  url = {https://proceedings.mlr.press/v162/ethayarajh22a.html},
  editor = {Chaudhuri, Kamalika and Jegelka, Stefanie and Song, Le and Szepesvari, Csaba and Niu, Gang and Sabato, Sivan}
}

@inproceedings{achille2019task2vec,
  title = {{Task2Vec}: Task Embedding for Meta-Learning},
  author = {Achille, Alessandro and Lam, Michael and Tewari, Rahul and Ravichandran, Avinash and Maji, Subhransu and Fowlkes, Charless and Soatto, Stefano and Perona, Pietro},
  year = {2019},
  booktitle = {Proceedings of the IEEE/CVF International Conference on Computer Vision},
  pages = {6430--6439},
  url = {https://openaccess.thecvf.com/content_ICCV_2019/html/Achille_Task2Vec_Task_Embedding_for_Meta-Learning_ICCV_2019_paper.html},
  publisher = {IEEE},
  doi = {10.1109/ICCV.2019.00653}
}

@article{achille2021information,
  title = {The information complexity of learning tasks, their structure and their distance},
  author = {Achille, Alessandro and Paolini, Giovanni and Mbeng, Glen and Soatto, Stefano},
  year = {2021},
  journal = {Information and Inference: A Journal of the IMA},
  volume = {10},
  number = {1},
  pages = {51--72},
  doi = {10.1093/imaiai/iaaa033},
  url = {https://academic.oup.com/imaiai/article/10/1/51/6059450}
}

@misc{hestness2017scaling,
  title = {Deep Learning Scaling is Predictable, Empirically},
  author = {Hestness, Joel and Narang, Sharan and Ardalani, Newsha and Diamos, Gregory and Jun, Heewoo and Kianinejad, Hassan and Patwary, Md. Mostofa Ali and Yang, Yang and Zhou, Yanqi},
  year = {2017},
  eprint = {1712.00409},
  archivePrefix = {arXiv},
  primaryClass = {cs.LG},
  url = {https://arxiv.org/abs/1712.00409},
  howpublished = {arXiv preprint arXiv:1712.00409}
}

@misc{kaplan2020scaling,
  title = {Scaling Laws for Neural Language Models},
  author = {Kaplan, Jared and McCandlish, Sam and Henighan, Tom and Brown, Tom B. and Chess, Benjamin and Child, Rewon and Gray, Scott and Radford, Alec and Wu, Jeffrey and Amodei, Dario},
  year = {2020},
  eprint = {2001.08361},
  archivePrefix = {arXiv},
  primaryClass = {cs.LG},
  url = {https://arxiv.org/abs/2001.08361},
  howpublished = {arXiv preprint arXiv:2001.08361}
}

@inproceedings{hoffmann2022computeoptimal,
  title = {An empirical analysis of compute-optimal large language model training},
  author = {Hoffmann, Jordan and Borgeaud, Sebastian and Mensch, Arthur and Buchatskaya, Elena and Cai, Trevor and Rutherford, Eliza and de Las Casas, Diego and Hendricks, Lisa Anne and Welbl, Johannes and Clark, Aidan and Hennigan, Thomas and Noland, Eric and Millican, Katherine and van den Driessche, George and Damoc, Bogdan and Guy, Aurelia and Osindero, Simon and Simonyan, Kar{\'e}n and Elsen, Erich and Vinyals, Oriol and Rae, Jack and Sifre, Laurent},
  year = {2022},
  booktitle = {Advances in Neural Information Processing Systems},
  volume = {35},
  pages = {30016--30030},
  url = {https://papers.neurips.cc/paper_files/paper/2022/hash/c1e2faff6f588870935f114ebe04a3e5-Abstract-Conference.html},
  editor = {Koyejo, S. and Mohamed, S. and Agarwal, A. and Belgrave, D. and Cho, K. and Oh, A.},
  publisher = {Curran Associates, Inc.}
}

@inproceedings{rosenfeld2020constructive,
  title = {A Constructive Prediction of the Generalization Error Across Scales},
  author = {Rosenfeld, Jonathan S. and Rosenfeld, Amir and Belinkov, Yonatan and Shavit, Nir},
  year = {2020},
  booktitle = {International Conference on Learning Representations},
  url = {https://arxiv.org/abs/1909.12673}
}

@article{bahri2024scaling,
  title = {Explaining neural scaling laws},
  author = {Bahri, Yasaman and Dyer, Ethan and Kaplan, Jared and Lee, Jaehoon and Sharma, Utkarsh},
  year = {2024},
  journal = {Proceedings of the National Academy of Sciences},
  volume = {121},
  number = {27},
  pages = {e2311878121},
  doi = {10.1073/pnas.2311878121},
  url = {https://www.pnas.org/doi/10.1073/pnas.2311878121}
}

@inproceedings{sorscher2022pruning,
  title = {Beyond neural scaling laws: beating power law scaling via data pruning},
  author = {Sorscher, Ben and Geirhos, Robert and Shekhar, Shashank and Ganguli, Surya and Morcos, Ari},
  year = {2022},
  booktitle = {Advances in Neural Information Processing Systems},
  volume = {35},
  pages = {19523--19536},
  url = {https://papers.neurips.cc/paper_files/paper/2022/hash/7b75da9b61eda40fa35453ee5d077df6-Abstract-Conference.html},
  editor = {Koyejo, S. and Mohamed, S. and Agarwal, A. and Belgrave, D. and Cho, K. and Oh, A.},
  publisher = {Curran Associates, Inc.}
}

@article{ho2002complexity,
  title = {Complexity Measures of Supervised Classification Problems},
  author = {Ho, Tin Kam and Basu, Mitra},
  year = {2002},
  journal = {IEEE Transactions on Pattern Analysis and Machine Intelligence},
  volume = {24},
  number = {3},
  pages = {289--300},
  doi = {10.1109/34.990132},
  url = {https://doi.org/10.1109/34.990132}
}

@book{cover2006elements,
  title = {Elements of Information Theory},
  author = {Cover, Thomas M. and Thomas, Joy A.},
  year = {2006},
  publisher = {John Wiley \& Sons},
  edition = {2nd},
  doi = {10.1002/047174882X},
  url = {https://onlinelibrary.wiley.com/doi/book/10.1002/047174882X}
}

@article{vapnik1971uniform,
  title = {On the Uniform Convergence of Relative Frequencies of Events to Their Probabilities},
  author = {Vapnik, V. N. and Chervonenkis, A. Ya.},
  year = {1971},
  journal = {Theory of Probability \& Its Applications},
  volume = {16},
  number = {2},
  pages = {264--280},
  doi = {10.1137/1116025},
  url = {https://epubs.siam.org/doi/10.1137/1116025}
}

@inproceedings{paster2024openwebmath,
  title = {{OpenWebMath}: An open dataset of high-quality mathematical web text},
  author = {Paster, Keiran and {Dos Santos}, Marco and Azerbayev, Zhangir and Ba, Jimmy},
  year = {2024},
  booktitle = {International Conference on Learning Representations},
  url = {https://proceedings.iclr.cc/paper_files/paper/2024/hash/5949a8750a110ce1f0631b1776c500a2-Abstract-Conference.html},
}

@misc{morris2025memorize,
  title = {How Much Do Language Models Memorize?},
  author = {Morris, John X. and Sitawarin, Chawin and Guo, Chuan and Kokhlikyan, Narine and Suh, G. Edward and Rush, Alexander M. and Chaudhuri, Kamalika and Mahloujifar, Saeed},
  year = {2025},
  eprint = {2505.24832},
  archivePrefix = {arXiv},
  primaryClass = {cs.CL},
  doi = {10.48550/arXiv.2505.24832},
  url = {https://arxiv.org/abs/2505.24832},
  howpublished = {{arXiv} preprint {arXiv:2505.24832}}
}

@article{belkin2019reconciling,
  title = {Reconciling Modern Machine-Learning Practice and the Classical Bias--Variance Trade-Off},
  author = {Belkin, Mikhail and Hsu, Daniel and Ma, Siyuan and Mandal, Soumik},
  journal = {Proceedings of the National Academy of Sciences},
  volume = {116},
  number = {32},
  pages = {15849--15854},
  year = {2019},
  doi = {10.1073/pnas.1903070116},
  url = {https://doi.org/10.1073/pnas.1903070116}
}

@inproceedings{nakkiran2020deep,
  title = {Deep Double Descent: Where Bigger Models and More Data Hurt},
  author = {Nakkiran, Preetum and Kaplun, Gal and Bansal, Yamini and Yang, Tristan and Barak, Boaz and Sutskever, Ilya},
  booktitle = {International Conference on Learning Representations},
  year = {2020},
  url = {https://openreview.net/forum?id=B1g5sA4twr}
}

@inproceedings{deletang2024compression,
  title = {Language Modeling Is Compression},
  author = {Del{\'e}tang, Gr{\'e}goire and Ruoss, Anian and Duquenne, Paul-Ambroise and Catt, Elliot and Genewein, Tim and Mattern, Christopher and Grau-Moya, Jordi and Wenliang, Li Kevin and Aitchison, Matthew and Orseau, Laurent and Hutter, Marcus and Veness, Joel},
  booktitle = {International Conference on Learning Representations},
  year = {2024},
  url = {https://openreview.net/forum?id=jznbgiynus}
}

@misc{zucchet2025emergence,
  title         = {The emergence of sparse attention: impact of data distribution and benefits of repetition},
  author        = {Zucchet, Nicolas and {d'Angelo}, Francesco and Lampinen, Andrew K. and Chan, Stephanie C. Y.},
  year          = {2025},
  eprint        = {2505.17863},
  archivePrefix = {arXiv},
  primaryClass  = {cs.LG},
  howpublished  = {arXiv preprint arXiv:2505.17863},
  doi           = {10.48550/arXiv.2505.17863},
  url           = {https://arxiv.org/abs/2505.17863}
}

@article{beyer2020we,
  title={Are we done with ImageNet?},
  author={Beyer, Lucas and Zhai, Xiaohua and Kolesnikov, Alexander and Houlsby, Neil},
  journal={arXiv preprint arXiv:2006.07159},
  year={2020}
}

@inproceedings{northcutt2021pervasive,
  title={Pervasive label errors in test sets destabilize machine learning benchmarks},
  author={Northcutt, Curtis and Athalye, Anish and Mueller, Jonas},
  booktitle={Proceedings of the Neural Information Processing Systems Track on Datasets and Benchmarks},
  volume={1},
  year={2021}
}

@misc{gokaslan2019openwebtext,
  title = {{OpenWebText} Corpus},
  author = {Gokaslan, Aaron and Cohen, Vanya},
  howpublished = {\url{http://Skylion007.github.io/OpenWebTextCorpus}},
  year = {2019}
}

@article{lozhkov2024starcoder,
  title = {{StarCoder} 2 and {The Stack} v2: The Next Generation},
  author = {Lozhkov, Anton and Li, Raymond and Ben Allal, Loubna and Cassano, Federico and Lamy-Poirier, Joel and Tazi, Nouamane and Tang, Ao and Pykhtar, Dmytro and Liu, Jiawei and Wei, Yuxiang and others},
  journal = {arXiv preprint arXiv:2402.19173},
  year = {2024}
}

@misc{radford2019language,
  title = {Language Models are Unsupervised Multitask Learners},
  author = {Radford, Alec and Wu, Jeffrey and Child, Rewon and Luan, David and Amodei, Dario and Sutskever, Ilya},
  howpublished = {OpenAI technical report},
  year = {2019}
}

@article{shannon1951prediction,
  author  = {Shannon, Claude E.},
  title   = {Prediction and Entropy of Printed {English}},
  journal = {Bell System Technical Journal},
  year    = {1951},
  volume  = {30},
  number  = {1},
  pages   = {50--64},
  doi     = {10.1002/j.1538-7305.1951.tb01366.x}
}

@article{levitin1994entropy,
  author  = {Levitin, L. B. and Reingold, Z.},
  title   = {Entropy of Natural Languages: Theory and Experiment},
  journal = {Chaos, Solitons \& Fractals},
  year    = {1994},
  volume  = {4},
  number  = {5},
  pages   = {709--743},
  doi     = {10.1016/0960-0779(94)90079-5}
}
\bibliographystyle{plainnat}

%%%%%%%%%%%%%%%%%%%%%%%%%%%%%%%%%%%%%%%%%%%%%%%%%%%%%%%%%%%%%%%%%%%%%%%%%%%%%%%
%%%%%%%%%%%%%%%%%%%%%%%%%%%%%%%%%%%%%%%%%%%%%%%%%%%%%%%%%%%%%%%%%%%%%%%%%%%%%%%
% APPENDIX
%%%%%%%%%%%%%%%%%%%%%%%%%%%%%%%%%%%%%%%%%%%%%%%%%%%%%%%%%%%%%%%%%%%%%%%%%%%%%%%
%%%%%%%%%%%%%%%%%%%%%%%%%%%%%%%%%%%%%%%%%%%%%%%%%%%%%%%%%%%%%%%%%%%%%%%%%%%%%%%
\clearpage
\appendix

\section*{Appendix Outline}

This appendix provides the theoretical proofs, experimental specifications, and supplementary analyses supporting the main text.

\medskip
{\parfillskip=0pt\noindent\textbf{\hyperref[st:app:proofs]{Appendix~\ref*{st:app:proofs}. Proofs and Scope of the Results}}\nobreak\dotfill\nobreak\textbf{\pageref{st:app:proofs}}\par}\nopagebreak\vspace{2pt}\noindent
Provides remarks on the definitions in Section~\ref{sec:method} (Appendix~\ref{st:app:remarks}) and complete proofs of our theoretical results: the finite random-label capacity bound of Theorem~\ref{st:thm:capacity} (Appendix~\ref{st:app:capacity}), the source-coding lower bound (Appendix~\ref{st:app:sourcecoding}), persistent linear growth under accessible structure in Theorem~\ref{st:thm:growth} (Appendix~\ref{st:app:growth}), the asymptotic large-$N$ gain rate of Theorem~\ref{st:thm:slope} (Appendix~\ref{st:app:slope}), convergence of the training--population loss gap (Appendix~\ref{st:app:gap}), and why a finite-range random-label plateau vanishes in the strict $N\to\infty$ limit (Appendix~\ref{st:app:randomlimit}).

\medskip
{\parfillskip=0pt\noindent\textbf{\hyperref[app:details]{Appendix~\ref*{app:details}. Experimental Details}}\nobreak\dotfill\nobreak\textbf{\pageref{app:details}}\par}\nopagebreak\vspace{2pt}\noindent
Details dataset constructions, model architectures, optimization schedules, stopping criteria, and slope-fitting windows for all main-text experiments: the random-token capacity sweep (Appendix~\ref{app:details:random}), gated teacher--student and superposition analyses (Appendix~\ref{app:details:ts}), in-context associative recall (Appendix~\ref{app:details:recall}), ImageNet classification across MLP, ConvNet, and ViT (Appendix~\ref{app:details:imagenet}), multi-rule 2D cellular automata (Appendix~\ref{app:details:ca}), multi-object synthetic shapes (Appendix~\ref{app:details:shapes}), and the 14-corpus ruler, corpus-specific tokenizers, and real/synthetic data mixtures (Appendix~\ref{app:details:corpora}).

\medskip
{\parfillskip=0pt\noindent\textbf{\hyperref[app:loss-scaling]{Appendix~\ref*{app:loss-scaling}. From Information-Gain Scaling to Training-Loss Scaling}}\nobreak\dotfill\nobreak\textbf{\pageref{app:loss-scaling}}\par}\nopagebreak\vspace{2pt}\noindent
Derives an affine two-part coding law linking second-regime Structance and memorization capacity to training-loss scaling in $(N,P)$ (Appendix~\ref{app:loss-scaling:derivation}), and validates the resulting $P/N$ collapse across $132$ fraction--width curves (Appendix~\ref{app:loss-scaling:empirical}).

\medskip
{\parfillskip=0pt\noindent\textbf{\hyperref[app:regression]{Appendix~\ref*{app:regression}. Structance for Regression Tasks}}\nobreak\dotfill\nobreak\textbf{\pageref{app:regression}}\par}\nopagebreak\vspace{2pt}\noindent
Extends information gain and Structance $S\in[0,1]$ to continuous scalar regression under a Gaussian observation model (Appendix~\ref{app:regression:derivation}) and verifies the theory across five univariate signal--noise mixture benchmarks (Appendix~\ref{app:regression:experiment}).

\medskip
{\parfillskip=0pt\noindent\textbf{\hyperref[app:parameters]{Appendix~\ref*{app:parameters}. Structance and Model Size}}\nobreak\dotfill\nobreak\textbf{\pageref{app:parameters}}\par}\nopagebreak\vspace{2pt}\noindent
Examines how measured Structance scales with trainable parameter count and input resolution across width sweeps on the gated teacher--student benchmark and ImageNet ConvNets at $32\times 32$ and $224\times 224$.

\medskip
{\parfillskip=0pt\noindent\textbf{\hyperref[app:tokenization]{Appendix~\ref*{app:tokenization}. Tokenization Changes the Observer}}\nobreak\dotfill\nobreak\textbf{\pageref{app:tokenization}}\par}\nopagebreak\vspace{2pt}\noindent
Compares character, locally trained byte-level BPE, and word-level tokenizations on a fixed OpenWebText snapshot to show how changing the prediction unit alters the effective observer and token-level Structance.

\medskip
{\parfillskip=0pt\noindent\textbf{\hyperref[app:visual-domains]{Appendix~\ref*{app:visual-domains}. Structance across Visual Domains}}\nobreak\dotfill\nobreak\textbf{\pageref{app:visual-domains}}\par}\nopagebreak\vspace{2pt}\noindent
Applies a fixed CNN probe across the six DomainNet visual styles sharing a 345-class label space, showing that visually sparse domains such as Quickdraw exhibit higher accessible label-predictive structure than complex imagery.

\medskip
{\parfillskip=0pt\noindent\textbf{\hyperref[app:multiobject]{Appendix~\ref*{app:multiobject}. Multiple Objects and Single-Label Supervision}}\nobreak\dotfill\nobreak\textbf{\pageref{app:multiobject}}\par}\nopagebreak\vspace{2pt}\noindent
Presents a bilateral cross-occlusion test on multi-object ImageNet images with ResNet-18 and ResNet-50, demonstrating coexisting class-specific signals that contribute to conditional label entropy under single-label annotation.

\clearpage
% BEGIN integrated structance proofs (revision 12)
\section{Proofs and scope of the results}
\label{st:app:proofs}

\subsection{Remarks on the definitions in Section~\ref{sec:method}}
\label{st:app:remarks}

\paragraph{Observer and units.}
The observer comprises the architecture, optimizer, stopping criterion,
training-budget schedule and numerical precision; a training seed specifies
one realization of $\stA$. Inputs are conditioning information: we measure
the code lengths of targets, not of inputs and targets jointly. Losses $L$
use nats; code lengths, entropies, and KL divergences with subscript $2$ use
bits.

\paragraph{Code-length interpretation.}
The naive model codes every target with $\log_2 V$ bits, for a total of
$\mathcal L_0=N\log_2 V$. A trained model available to both sender and
receiver codes the same targets with $\mathcal L_{q_N}=NL(N)/\ln2$ bits, so
$C(N)=\mathcal L_0-\mathcal L_{q_N}$. These are ideal code lengths, which may
be fractional. Transmitting the model as well would give the two-part length
$\ell(q_N)+\mathcal L_{q_N}$ and net saving $C(N)-\ell(q_N)$; we report $C(N)$
and use the model cost only in the proofs. For example, with binary labels a
final loss of $0.4$ bits per target gives $C(N)=0.6N$ bits. The gain is
negative precisely when $L(N)>\ln V$.

\paragraph{Structure.}
At $H(Y\mid X)=0$ the inputs determine the labels; intermediate entropy
allows both regularity and uncertainty within each target. Nonuniform label
frequencies also count as structure relative to the uniform baseline.

\paragraph{On Theorems~\ref{st:thm:capacity}--\ref{st:thm:slope}.}
Global empirical loss minimization is one sufficient way to meet the
training condition of Theorem~\ref{st:thm:growth}, whose upper bound
respects source coding: the complete model-plus-label description is at
least $NH(Y\mid X)$ bits. Theorem~\ref{st:thm:capacity} bounds the
random-label gain at every $N$. For a fixed finite family and i.i.d.\ uniform
labels, the expected positive part of the gain tends to zero
(Appendix~\ref{st:app:randomlimit}), so positive plateaus are
finite-range phenomena. In Theorem~\ref{st:thm:slope}, the $o(N)$ remainder
need not vanish, so the growth is approximately rather than exactly linear;
if $\stL(N)\leq\ln V$ for all $N$, then $0\leq a_{\stA}\leq1$.
Corollary~\ref{st:cor:upper} follows because $D_{\mathrm{KL},2}\geq0$ gives
$\Delta_N\geq0$ for every $N$, hence $\Delta_\infty\geq0$; equality in
$\sup_{\stA}a_{\stA}\leq a^*$ holds whenever some observer learns the true
conditional distribution asymptotically.

\subsection{Finite capacity}
\label{st:app:capacity}

\paragraph{Proof idea.}
Uniform random labels have conditional entropy $N\log_2 V$ bits.
Describe the labels in two parts: a description of the trained model,
followed by a description of the labels using that model. The corresponding
ideal length is $B_{\mathrm{model}}+\mathcal L_{q_N}$.
We first show that these lengths satisfy Kraft's inequality even when a
different model is trained for each label sequence. The source-coding lower
bound then gives
$B_{\mathrm{model}}+\stE[\mathcal L_{q_N}\mid x_{1:N}]\geq N\log_2 V$.
Subtracting the target loss yields the information-gain bound.
The required source-coding inequality is proved in
Section~\ref{st:app:sourcecoding} below.

\begin{proof}[Proof of Theorem~\ref{st:thm:capacity}]
\emph{Step 1: list the models available to training.}
Fix the inputs $x_{1:N}$ and an independent training seed. Index the
$M$ possible predictors by $m=1,\ldots,M$, and write their sequence
probabilities as
\[
q_m(\mathbf y)=\prod_{i=1}^Nq_m(y_i\mid x_i),
\qquad \sum_{\mathbf y}q_m(\mathbf y)=1.
\]
For each label sequence $\mathbf y$, let $m(\mathbf y)$ be the model selected
by training. Its total target loss is
\[
\mathcal L_{q_N}(\mathbf y)
=-\log_2 q_{m(\mathbf y)}(\mathbf y).
\]
\emph{Step 2: check the lengths when the model is chosen from the data.}
Different label sequences can select different models. Nevertheless, the
two-part ideal lengths satisfy
\begin{align*}
\sum_{\mathbf y}2^{-[B_{\mathrm{model}}+\mathcal L_{q_N}(\mathbf y)]}
&=2^{-B_{\mathrm{model}}}\sum_{\mathbf y}q_{m(\mathbf y)}(\mathbf y)\\
&=2^{-B_{\mathrm{model}}}\sum_{m=1}^M
  \sum_{\mathbf y:\,m(\mathbf y)=m}q_m(\mathbf y)\\
&\leq2^{-B_{\mathrm{model}}}\sum_{m=1}^M
  \sum_{\mathbf y}q_m(\mathbf y)\\
&=2^{-B_{\mathrm{model}}}M\leq1.
\end{align*}
The second equality groups label sequences by the model selected for each
one; the inequality enlarges each group to all label sequences. Each model
has total probability one, so the sum is controlled by the number of models.

\emph{Step 3: convert the length bound into a gain bound.}
Applying the source-coding lower bound to these lengths and the uniform distribution
on $V^N$ sequences gives
\[
B_{\mathrm{model}}+\stE[\mathcal L_{q_N}\mid x_{1:N}]
\geq N\log_2 V.
\]
Since $C(N)=N\log_2 V-\mathcal L_{q_N}$, it follows that
$\stE[C(N)\mid x_{1:N}]\leq B_{\mathrm{model}}$.
Replacing $B_{\mathrm{model}}$ by $\log_2 M$ in the same calculation
gives $\stE[C(N)\mid x_{1:N}]\leq\log_2 M$.
Also, $\mathcal L_{q_N}\geq0$, so $C(N)\leq N\log_2 V$.
Combining these inequalities proves
\[
\stE[C(N)\mid x_{1:N}]
\leq\min\{N\log_2 V,\;\log_2 M\}
\leq B_{\mathrm{model}}.
\]
The bound holds for every fixed training seed, hence also after averaging
over training randomness. Averaging over inputs yields
$\stC_{\mathrm{rnd}}(N)\leq B_{\mathrm{model}}$ for every $N$.
\end{proof}

\newpage
\subsection{Source-coding lower bound}
\label{st:app:sourcecoding}

Kraft's inequality states that the lengths of a binary prefix code satisfy
$\sum_j2^{-\ell_j}\leq1$. We use this standard result without proving it.
The following form of the source-coding converse applies also to real-valued
ideal lengths satisfying the same inequality.

\paragraph{Lemma (entropy lower bound on mean description length).}
Let a finite source have probabilities $p_1,\ldots,p_K>0$ with
$\sum_jp_j=1$, and entropy $H=-\sum_jp_j\log_2p_j$.
If real lengths $\ell_1,\ldots,\ell_K$ satisfy
\[
\sum_{j=1}^K2^{-\ell_j}\leq1,
\]
then
\[
\sum_{j=1}^Kp_j\ell_j\geq H.
\]

\begin{proof}
Write $\bar\ell=\sum_jp_j\ell_j$.
Convexity of $2^x$ and Jensen's inequality give
\begin{align*}
2^{H-\bar\ell}
&=2^{\sum_jp_j(-\log_2p_j-\ell_j)}\\
&\leq\sum_jp_j\,2^{-\log_2p_j-\ell_j}\\
&=\sum_j2^{-\ell_j}\leq1.
\end{align*}
Thus $H-\bar\ell\leq0$, which proves $\bar\ell\geq H$.
\end{proof}

\subsection{Persistent gain on structured data}
\label{st:app:growth}
\begin{proof}[Proof of Theorem~\ref{st:thm:growth}]
\emph{Lower bound: compare training to one reusable predictor.}
Let $q_{\mathrm{ref}}$ be the fixed predictor in the assumption. Since
training matches its training performance and samples are i.i.d.,
\begin{align*}
\frac{\stL(N)}{\ln2}
&\leq\stE\!\left[-\frac1N\sum_{i=1}^N
\log_2q_{\mathrm{ref}}(Y_i\mid X_i)\right]\\
&=\stE_p[-\log_2q_{\mathrm{ref}}(Y\mid X)]
\leq\log_2 V-\epsilon.
\end{align*}
Substituting into $\stC(N)=N\log_2 V-N\stL(N)/\ln2$ gives
$\stC(N)\geq N\epsilon\to\infty$.
\emph{Upper bound: include the cost of describing the model.}
The Kraft calculation in the proof of
Theorem~\ref{st:thm:capacity} holds for any label distribution. Apply the
source-coding lower bound on the support of the conditional label
distribution and average over inputs and training randomness:
\[
B_{\mathrm{model}}+\frac{N\stL(N)}{\ln2}
\geq H(Y_{1:N}\mid X_{1:N})=NH(Y\mid X).
\]
Rearranging proves the upper bound. Thus the complete description obeys
the entropy lower bound even though the target code is shorter than the
uniform baseline.
\end{proof}

\newpage
\subsection{The large-data slope}
\label{st:app:slope}

\paragraph{Auxiliary training and new-sample losses.}
Throughout this subsection the assumptions of Theorem~\ref{st:thm:slope}
apply. Its finite-family and second-moment conditions make all losses
below finite, so the subtraction in the gain decomposition is valid.
The mean training loss $\stL(N)=\stE[L(N)]$ was defined in
Definition~\ref{st:def:gain}. For the same learned predictor $q_N$, set
\[
\overline L_{\mathrm{new}}(N)
=\stE_{\mathrm{train},(X',Y')}[-\ln q_N(Y'\mid X')],
\]
where $(X',Y')\sim p$ is independent of the training data and randomness.
Both losses use nats; dividing by $\ln2$ gives bits per target.
Their difference separates training performance from prediction on new
samples. In particular,
\begin{align*}
\stC(N)
&=N\left[\log_2 V-\frac{\overline L_{\mathrm{new}}(N)}{\ln2}\right]\\
&\quad+\frac{N}{\ln2}
\left[\overline L_{\mathrm{new}}(N)-\stL(N)\right].
\end{align*}
The proof controls the loss gap without assuming optimal training and
uses convergence of mean predictive mismatch to obtain a limiting slope.

\begin{proof}[Proof of Theorem~\ref{st:thm:slope}]
\emph{Step 1: show that the mean training and new-sample losses approach
each other.}
For a fixed candidate $q$, write its empirical and population losses as
\[
L(N;q)=-\frac1N\sum_{i=1}^N\ln q(Y_i\mid X_i),
\qquad L(q)=\stE_p[-\ln q(Y\mid X)].
\]
For any data-dependent selection $q_N\in\stQ$, we have
$\stL(N)=\stE[L(N;q_N)]$ and
$\overline L_{\mathrm{new}}(N)=\stE[L(q_N)]$. Hence
\begin{align*}
\left|\overline L_{\mathrm{new}}(N)-\stL(N)\right|
&\leq\stE\!\left[|L(q_N)-L(N;q_N)|\right]\\
&\leq\stE\!\left[\max_{q\in\stQ}|L(q)-L(N;q)|\right]\\
&\leq\left(\sum_{q\in\stQ}\stE[(L(N;q)-L(q))^2]\right)^{1/2}\\
&=\left(\frac1N\sum_{q\in\stQ}
\operatorname{Var}_p[-\ln q(Y\mid X)]\right)^{1/2}\longrightarrow0.
\end{align*}
The third inequality bounds the maximum by the Euclidean norm and uses
Jensen's inequality. The equality uses i.i.d. samples and
$\stE[L(N;q)]=L(q)$. The variance sum is a finite constant because $p$
and the finite family $\stQ$ are fixed. No minimization property is used.

\emph{Step 2: split new-sample loss into uncertainty and mismatch.}
Conditional on training, $q_N$ is fixed and $(X',Y')$ is independent.
Adding and subtracting its true conditional log probability gives
\begin{align*}
\frac{\overline L_{\mathrm{new}}(N)}{\ln2}
&=\stE[-\log_2p(Y'\mid X')]
+\stE\!\left[\log_2\frac{p(Y'\mid X')}{q_N(Y'\mid X')}\right]\\
&=H(Y\mid X)+\Delta_N.
\end{align*}
Here $\Delta_N$ is the mean predictive mismatch defined in the theorem.

\emph{Step 3: take the limit of gain per target.}
Substitution into the gain decomposition above yields
\[
\stC(N)=N\!\left[\log_2 V-H(Y\mid X)-\Delta_N\right]
+O(\sqrt N),
\]
where the $O(\sqrt N)$ remainder comes from Step 1. After division by
$N\log_2 V$, it vanishes. Using $\Delta_N\to\Delta_\infty$ gives
$a_{\stA}=1-[H(Y\mid X)+\Delta_\infty]/\log_2 V$, and hence
$\stC(N)=a_{\stA}N\log_2 V+o(N)$.
\end{proof}

\subsection{The training--new-sample gap and the large-\texorpdfstring{$N$}{N} threshold}
\label{st:app:gap}

Section~\ref{st:sec:measure} illustrates how training and
validation losses vary with sample size. For a theoretical comparison, define
the absolute gap, in bits per label, between the expected new-sample and
training losses of the same trained predictor,
\[
g_N=\frac{\left|\overline L_{\mathrm{new}}(N)-\stL(N)\right|}{\ln 2}.
\]
Fix a tolerance $\tau>0$ in bits per label, and define
\[
N^*(\tau)=\min\bigl\{n\in\mathbb Z_{\geq0}:
g_m\leq\tau\ \text{for all integers }m>n\bigr\},
\]
with $N^*(\tau)=+\infty$ if the set is empty. We call $N>N^*(\tau)$ the
\emph{large-$N$ regime} at tolerance $\tau$.

Under the assumptions of Theorem~\ref{st:thm:slope}, write
$K=\sum_{q\in\stQ}\operatorname{Var}_p[-\ln q(Y\mid X)]$, which is finite.
Step~1 of the proof above gives $g_N\leq\sqrt{K/N}/\ln2$, so
\[
N^*(\tau)\leq\left\lceil\frac{K}{(\tau\ln2)^2}\right\rceil<\infty
\qquad\text{for every }\tau>0.
\]
A finite set of observations cannot determine $N^*(\tau)$.
The observed training--validation gap can serve as a diagnostic
within a fitting window. The crossover $N_\times$ is estimated from the gain curve and need not
coincide with $N^*(\tau)$.

\newpage
\subsection{Why a random-label plateau is not a strict asymptotic capacity}
\label{st:app:randomlimit}

This subsection considers independent uniform labels, for which the
uniform predictor minimizes population log loss. If the same input
occurs more than once in the training set, its independently drawn
labels can differ across occurrences. At finite sample sizes,
lookup-table memorization of input--label pairs can still yield a
positive training gain and an apparent plateau.

\paragraph{Claim.}
Let $X_i$ be i.i.d. from a fixed input distribution and let $Y_i$ be
independent uniform labels. For a fixed finite predictor family $\stQ$
and any data-dependent selection $q_N\in\stQ$,
\[
\stE[(C(N))_+]\longrightarrow0,
\qquad \limsup_{N\to\infty}\stC_{\mathrm{rnd}}(N)\leq0.
\]
Here $(C(N))_+=\max\{C(N),0\}$ is the positive part of the gain. Thus any finite nonnegative limit of the mean gain must be zero.
No global optimization or inclusion of $q_0$ in $\stQ$ is required.

\begin{proof}
\emph{Step 1: control a single fixed predictor.}
For a fixed $q\in\stQ$, define its random-label gain and affinity by
\[
Z_N(q)=\sum_{i=1}^N\log_2[Vq(Y_i\mid X_i)],
\qquad \rho_q=\stE\sqrt{Vq(Y\mid X)}.
\]
For every $x$, Cauchy--Schwarz gives
\[
\frac1V\sum_{y=0}^{V-1}\sqrt{Vq(y\mid x)}\leq1,
\]
with equality exactly when $q(y\mid x)=1/V$ for all $y$.
Consequently $\rho_q\leq1$, with equality exactly when $q=q_0$ almost
surely under the input distribution. Such predictors have $Z_N(q)=0$
almost surely. For every other predictor $\rho_q<1$, and independence gives
\[
\stE[2^{Z_N(q)/2}]=\rho_q^N.
\]
Markov's inequality and tail integration imply
\begin{align*}
\stE[(Z_N(q))_+]
&=\int_0^\infty\Pr(Z_N(q)>t)\,dt\\
&\leq\int_0^\infty\rho_q^N2^{-t/2}\,dt
=\frac{2}{\ln2}\rho_q^N.
\end{align*}
\emph{Step 2: allow training to select any member of the finite family.}
Since $C(N)=Z_N(q_N)$, every training rule satisfies
\[
(C(N))_+\leq\sum_{q\in\stQ}(Z_N(q))_+.
\]
The terms equivalent to $q_0$ vanish; each remaining term has expectation
tending to zero. The sum is finite, proving $\stE[(C(N))_+]\to0$.
Finally $\stC_{\mathrm{rnd}}(N)\leq\stE[(C(N))_+]$ proves the limsup bound
and the assertion about nonnegative limits.
\end{proof}

This result requires i.i.d. inputs from one fixed distribution; it is not
asserted for arbitrary dependent input designs. It uses no loss-moment
assumption: zero predicted probabilities give $Z_N=-\infty$, with
$2^{-\infty}=0$ and positive part zero. The finite-capacity bound of
Theorem~\ref{st:thm:capacity} remains valid at every sample size.

\paragraph{A finite-range example.}
Take a constant input, $V=2$, and
\[
\stQ=\{(1/2,1/2),(3/4,1/4),(1/4,3/4)\}.
\]
Empirical log-loss minimization gives mean random-label gains approximately
$0.585$, $0.587$, $0.0205$, and $2.35\times10^{-16}$ bits at
$N=1,10,100,1000$, respectively. An early, nearly flat range can therefore
coexist with a zero strict limit.
% END integrated structance proofs

\clearpage
\section{Experimental Details}
\label{app:details}

This section provides complete dataset constructions, model architectures, optimization protocols, and slope-estimation windows for all experiments reported in the main text. Across all tasks, each point on a $c(N)$--$N$ curve corresponds to an independent model trained from scratch on a fixed dataset (or nested prefix) of $N$ supervised prediction targets. Training information gain $C(N) = \frac{N}{\ln 2}(\ln V - L(N))$ (Definition~\ref{st:def:gain}) is always evaluated deterministically over the full $N$-target training set in evaluation mode without dropout or data augmentation, accumulating mini-batch losses in double precision (\texttt{FP64}) where applicable. Unless specified otherwise, Structance $S=s_2$ (Definition~\ref{st:def:structance}) is estimated via unweighted, free-intercept ordinary least squares (OLS) on $c(N)$ versus $N$ over the second regime $N \ge N_\times$.

\subsection{Random-Token Capacity Sweep (Figure~\ref{fig:structance_overview}, Left)}
\label{app:details:random}

\paragraph{Data.}
We generate a frozen stream of independent uniform integer token IDs drawn from $\{0,\ldots,50{,}256\}$ ($V=50{,}257$, matching the GPT-2 vocabulary size; NumPy \texttt{PCG64}, seed $0$), stored in $1{,}024$-token sequences with no inserted separator tokens ($1{,}023$ causal next-token targets per sequence and no cross-sequence conditioning). Nested prefixes shared across model sizes span $12$ nominal token budgets $\{0.01, 0.03, 0.1, 0.3, 0.7, 1.0, 1.5, 2.0, 2.5, 3.0, 3.5, 4.0\}\times 10^6$, rounded down to $\lfloor N_{\mathrm{nom}}/1024\rfloor$ complete blocks (up to $3{,}995{,}838$ prediction targets).

\paragraph{Architectures and training.}
We train three four-layer, four-head decoder-only GPT-2 Transformers with context length $1{,}024$, hidden widths $d_{\mathrm{model}}\in\{64, 96, 128\}$, feed-forward widths $4d_{\mathrm{model}}\in\{256, 384, 512\}$, exact GELU activations, LayerNorm ($\epsilon=10^{-5}$), learned absolute positional embeddings, tied input and output embeddings, linear biases enabled (output-head bias disabled), zero dropout, and normal weight initialization ($\sigma=0.02$). Counting the tied embedding matrix once, these widths yield $P = 3{,}482{,}048$ ($3.48$M), $5{,}370{,}528$ ($5.37$M), and $7{,}357{,}312$ ($7.36$M) trainable parameters. Every run uses seed $0$, \texttt{BF16} mixed-precision forward/backward passes with \texttt{FP32} master parameters, batch size $64$ sequences (wrapping permutations across epoch boundaries), and AdamW with $(\beta_1,\beta_2)=(0.9,0.95)$, $\epsilon=10^{-8}$, weight decay $0.1$, and global gradient-norm clipping at $1.0$. The learning rate warms up linearly from $0$ to $6\times 10^{-4}$ over $100$ updates, decays via a cosine schedule to $6\times 10^{-5}$ by update $5{,}000$, and remains constant at $6\times 10^{-5}$ thereafter. Full-prefix training loss is evaluated every $500$ updates; starting at update $6{,}000$, training halts when the $1{,}000$-update full-prefix improvement falls below $0.01$~nats/token ($L(t-1000)-L(t)<0.01$), up to a hard cap of $50{,}000$ updates. Information gain $C(N)$ is computed at the checkpoint achieving the lowest full-prefix training loss.

\subsection{Gated Teacher--Student and Superposition (Figures~\ref{fig:estimate_structance}, \ref{ts}, and~\ref{fig:ts_superposition})}
\label{app:details:ts}

\paragraph{Data generation.}
Each input $x_i=(g_i,z_i)\in\mathbb{R}^{10}$ concatenates a binary gate $g_i\in\{-1,+1\}$ with a feature vector $z_i\sim\mathcal{N}(0,I_9)$ over $V=10$ output classes. The fixed linear teacher $\{w_v\}_{v=0}^9\subset\mathbb{R}^9$ places ten unit vectors at the vertices of a centered regular $9$-simplex ($\langle w_u,w_v\rangle=-1/9$ for $u\neq v$), ensuring uniform marginal class probabilities by rotational symmetry. For each teacher fraction $f_s\in\{0, 0.1, 0.3, 0.5, 0.7, 0.9, 1.0\}$ and sample size $N$, exactly $\operatorname{round}(f_s N)$ examples have $g_i=+1$ and receive the deterministic label $y_i=\arg\max_v w_v^\top z_i$, while the remaining $N-\operatorname{round}(f_s N)$ examples have $g_i=-1$ and receive independent uniform labels $r_i\sim\operatorname{Uniform}\{0,\ldots,9\}$. We evaluate a $21$-point grid $N\in\{50,\allowbreak 75,\allowbreak 112,\allowbreak 167,\allowbreak 225,\allowbreak 258,\allowbreak 295,\allowbreak 339,\allowbreak 388,\allowbreak 445,\allowbreak 510,\allowbreak 585,\allowbreak 670,\allowbreak 769,\allowbreak 881,\allowbreak 1{,}010,\allowbreak 1{,}158,\allowbreak 1{,}327,\allowbreak 1{,}522,\allowbreak 1{,}745,\allowbreak 2{,}000\}$ with seeds $1000$, $1001$, and $1002$ and an independent $200$-sample validation split at the same $f_s$; Figure~\ref{fig:estimate_structance} illustrates this estimation pipeline on the $f_s=0.5$ condition.

\paragraph{Model, optimization, and crossover fitting.}
The student is a two-hidden-layer ReLU MLP of width $16$ ($10\to 16\to 16\to 10$, $P=640$ trainable parameters, bias-free linear layers and affine LayerNorm before each ReLU), trained from scratch for $30{,}000$ full-batch Adam updates ($(\beta_1,\beta_2)=(0.9,0.999)$, $\epsilon=10^{-8}$, zero weight decay, no early stopping) with a cosine learning-rate decay from $10^{-3}$ to $0$. In Figures~\ref{fig:estimate_structance} and~\ref{ts}, we average $c(N)$ over the three seeds at each $N$ for each $f_s$. A continuous two-segment OLS fit to this mean determines the memory--structure crossover $N_\times$ and second-regime slope $s_2$. For the superposition analysis (Figure~\ref{fig:ts_superposition}, seed $1000$), total training gain at each $N$ is decomposed into exact subset sums over structured ($g_i=+1$) and random ($g_i=-1$) training examples, $C(N) = C_{\mathrm{teacher}}(N) + C_{\mathrm{random}}(N)$, and two-segment OLS lines are fitted to each subset while holding the knot fixed at the corresponding total-gain crossover ($N_\times\approx 431, 537, 821$ for $f_s=0.3, 0.5, 0.7$).

\subsection{In-Context Associative Recall (Figure~\ref{mdf}(a))}
\label{app:details:recall}

\paragraph{Task and splits.}
Sequences have length $10$ over a $V=20$ token alphabet. Among the $20\times 19=380$ ordered distinct-token query--value pairs $(A,B)$ ($A\neq B$), $20\%$ ($76$ pairs) are held out for a fixed $2{,}000$-sequence validation set (validation seed $43$) and the remaining $304$ pairs generate the training sets (data seed $42$). Every sequence embeds two occurrences of a sampled pair $(A,B)$, and cross-entropy loss is applied solely at the second occurrence's value position ($1$ supervised target per sequence; all other positions masked). In the random-label control, input sequences are identical while each example's single supervised target is replaced independently from $\operatorname{Uniform}\{0,\ldots,19\}$ (shared across both model depths at each $N$). Training sizes cover $12$ values: $N\in\{500,\allowbreak 1{,}000,\allowbreak 2{,}000,\allowbreak 3{,}000,\allowbreak 4{,}000,\allowbreak 5{,}000,\allowbreak 7{,}000,\allowbreak 10{,}000,\allowbreak 13{,}000,\allowbreak 15{,}000,\allowbreak 17{,}000,\allowbreak 20{,}000\}$.

\paragraph{Models and training.}
We compare $1$-layer and $2$-layer decoder-only pre-LayerNorm GPT Transformers ($4$ attention heads, embedding width $32$, GELU MLP width $128$, learned positional embeddings over $10$ positions, tied token and output-head embeddings, all linear biases disabled, zero dropout), containing $P=13{,}344$ and $P=25{,}696$ trainable parameters, respectively (model seed $2026$; normal initialization $\sigma=0.02$ with residual output projections scaled by $1/\sqrt{2L}$). Each run trains for $200$ epochs with batch size $128$ using AdamW at a constant learning rate of $10^{-3}$ ($(\beta_1,\beta_2)=(0.9,0.999)$, $\epsilon=10^{-8}$, weight decay $10^{-2}$). Final training loss $L(N)$ is averaged over full-training-set evaluations across the last $10$ epochs ($191$--$200$).

\subsection{ImageNet Classification: MLP, ConvNet, and ViT (Figure~\ref{mdf}(b))}
\label{app:details:imagenet}

\paragraph{Data and label conditions.}
RGB images from ImageNet-1k ($V=1{,}000$ classes) are resized with bilinear antialiasing to $32\times 32$, normalized using standard per-channel means $(0.485,0.456,0.406)$ and standard deviations $(0.229,0.224,0.225)$, and used without data augmentation. Nested training prefixes are sliced from a class-balanced ordering containing exactly one image per class in every $1{,}000$-image block (subset seed $20261008$) across $14$ trained sizes $N\in\{7, 14, 21, 29, 36, 43, 50, 57, 64, 71, 79, 86, 93, 100\}\times 10^3$, together with the analytic origin $C(0)=0$. For the random-label control, labels are independently permuted via a balanced random permutation within each $1{,}000$-image block, preserving exact class balance while eliminating image--label dependence.

\paragraph{Architectures and training.}
Three architectures are trained from scratch across three paired seeds ($7101, 7102, 7103$) with zero dropout:
\begin{enumerate}[leftmargin=1.6em,itemsep=2pt,topsep=3pt]
    \item \emph{MLP} ($P=198{,}856$): flattened $3{,}072$-unit input followed by two width-$48$ GELU hidden layers with biases ($3072\to 48\to 48\to 1000$) and no normalization layers.
    \item \emph{ConvNet} ($P=151{,}936$): four $3\times 3$ convolutional stages with channels $3\to 12\to 24\to 48\to 96$ (stride $2$ in the last three stages), GELU activations, biases, no normalization or residual connections, global average pooling, and a $96\to 1000$ linear classifier (calibrated on random labels up to $N=256\text{k}$ to match the MLP's random-label capacity within $10\%$).
    \item \emph{ViT} ($P=138{,}802$): non-overlapping $8\times 8$ linear patch projection ($16$ patches plus a learned class token and learned absolute positional embeddings), four pre-LayerNorm Transformer blocks of hidden width $42$ with $3$ attention heads (head dimension $14$) and GELU MLP width $168$ (LayerNorm $\epsilon=10^{-6}$), followed by final LayerNorm and a $42\to 1000$ linear head on the class token.
\end{enumerate}
Every model is trained for $300$ epochs in \texttt{BF16} mixed precision (\texttt{FP32} parameters and optimizer state) with batch size $4{,}096$ using fused AdamW (peak learning rate $2\times 10^{-3}$, $(\beta_1,\beta_2)=(0.9,0.999)$, $\epsilon=10^{-8}$, zero weight decay), a $5$-epoch linear warmup, and cosine decay to $2\times 10^{-5}$. Training loss $L(N)$ is the mean of deterministic full-subset evaluations at epochs $280$, $290$, and $300$. Second-regime Structance $S$ is averaged across the three per-seed free-intercept OLS slopes fitted over the final five points ($N\in\{71, 79, 86, 93, 100\}\times 10^3$).

\subsection{Multi-Rule 2D Cellular Automata (Figure~\ref{fig:ca_fitness})}
\label{app:details:ca}

\paragraph{Rule pool, trajectory generation, and self-consistency filter.}
Outer-totalistic Life-like cellular automata on an $8\times 8$ periodic binary grid (torus) comprise $2^{18}=262{,}144$ possible rules, each specified by an $18$-bit transition table indexed by a cell's binary state and its Moore-$8$ live-neighbor count $\{0,\ldots,8\}$. We partition the $262{,}144$ rules deterministically (seed $42$) into two disjoint halves and draw all trajectories uniformly from the $131{,}072$-rule pool. Each trajectory initializes $t=0$ with i.i.d.\ Bernoulli cells at density $\rho\sim\operatorname{Uniform}[0.2,0.8)$ and evolves for $16$ steps ($t=0,\ldots,7$ observed context; $t=8,\ldots,15$ predicted future; $512$ binary targets per trajectory, $V=2$). Candidate trajectories pass an acceptance filter requiring that every $(\text{state},\text{neighbor-count})$ entry queried during $t=8,\ldots,15$ occurs at least once among transitions observed in $t=0,\ldots,7$ (and excluding any exact match to the held-out $2{,}048$-trajectory validation corpus, seed $43$), ensuring $H(Y\mid X)=0$ ($a^*=1$). Nested prefixes of $M$ trajectories ($N=512M$) are taken from a frozen $12{,}955$-trajectory training pool (data seed $20261130$) across parameter-matched ratios $N/P\in\{0.5, 1, 2, 3, 5, 10, 20, 40\}$, plus three large-$N$ 3D CNN runs matched directly to the largest 2D CNN prefixes ($M\in\{2{,}268, 4{,}535, 9{,}070\}$, i.e., $N\in\{1.16, 2.32, 4.64\}\times 10^6$, reaching $N/P\approx 258$).

\paragraph{Architectures and optimization.}
The spatial \emph{2D CNN} (\texttt{ARCNN}, $P=116{,}097$) stacks the $8$ context frames and the current teacher-forced frame along the channel axis into a $9\times 8\times 8$ input, followed by four circular-padded $3\times 3$ \texttt{Conv2d} layers ($64$ channels, ReLU) and a $1\times 1$ output head predicting the next $8\times 8$ frame. The spatiotemporal \emph{3D CNN} (\texttt{ConstructiveCNN}, $P=17{,}994$) applies a shared learned 3D local transition detector across $(t,x,y)$ (\texttt{det\_feat} $=3$, \texttt{det\_split} $=27$), pools context transition evidence through a spatial sum pyramid and temporal merge (\texttt{agg\_init} $=\text{``ones''}$), and predicts target logits through a concatenated $54\to 128\to 64\to 1$ MLP head. Every fit trains from scratch (seed $42$) for $50{,}000$ updates at batch size $64$ trajectories (\texttt{BF16} training autocast, \texttt{FP32} weights and evaluation, \texttt{FP64} loss reduction) under unweighted teacher-forced binary cross-entropy using Adam ($(\beta_1,\beta_2)=(0.9,0.999)$, $\epsilon=10^{-8}$, zero weight decay, global gradient clip $1.0$) with a warmup--stable--decay (WSD) schedule: $200$-step linear warmup to $\eta_{\max}$ ($10^{-3}$ for 2D CNN; $5\times 10^{-4}$ for 3D CNN), constant $\eta_{\max}$ through step $48{,}000$, and linear decay to $0$ over steps $48{,}001$--$50{,}000$. Held-out rollout metrics evaluate greedy closed-loop $8$-frame generation at step $50{,}000$ on all $2{,}048$ validation trajectories; we fit $S$ to the last four training gains, starting at $N=580{,}608$ for the 2D CNN and $719{,}872$ for the 3D CNN, followed in both cases by $1{,}161{,}216$, $2{,}321{,}920$, and $4{,}643{,}840$.

\subsection{Multi-Object Synthetic Shape Scenes (Figure~\ref{fig:shapes_multiobject})}
\label{app:details:shapes}

\paragraph{Scene rendering and label rules.}
Each $128\times 128$ grayscale image (\texttt{uint8} divided by $255$, filled white interiors on a black background) displays $K\in\{1,2,3,4\}$ distinct shapes sampled uniformly without replacement from $V=10$ canonical geometric classes: circle, $2{:}1$ ellipse, equilateral triangle, square, $2{:}1$ rectangle, regular pentagon, regular hexagon, five-point star, equal-arm plus cross, and semicircle (master seed $20261117$). Shapes are rasterized analytically on a $512\times 512$ binary grid and downsampled by $4\times 4$ box averaging. The largest shape's nominal area is drawn from $\operatorname{Uniform}[500,900]$~$\text{px}^2$; each additional shape has nominal area $r_i A_{\max}$ with $r_i\sim\operatorname{Uniform}[0.4,0.8]$ and rotation $\theta_i\sim\operatorname{Uniform}[0,2\pi)$. Centroid coordinates are rejection-sampled (up to $10{,}000$ attempts) to enforce a $4$-pixel canvas margin, $\ge 5$-pixel Euclidean separation between nonzero supports, $\le 2\%$ raster-area tolerance, and a unique largest raster area at slot $0$ (every other object $\le 0.8\times$ the largest). Each accepted scene permanently records two single-label targets: \emph{largest-object} (class of the largest-raster-area shape) and \emph{random-object} (class of one of the $K$ visible objects drawn uniformly once at synthesis time). Nested training subsets across $12$ sizes $N\in\{100,\allowbreak 250,\allowbreak 500,\allowbreak 1{,}000,\allowbreak 2{,}000,\allowbreak 3{,}500,\allowbreak 5{,}000,\allowbreak 6{,}000,\allowbreak 7{,}000,\allowbreak 8{,}000,\allowbreak 9{,}000,\allowbreak 10{,}000\}$ are strictly class-balanced ($N/10$ distinct images per class), paired with $1{,}000$ validation and $1{,}000$ test images per $K$.

\paragraph{Model and training.}
The probe is a four-layer CNN ($P=19{,}770$ parameters) with \texttt{Conv2d} channels $1\to 8\to 16\to 24\to 24$, kernel sizes $(5,3,3,5)$ (stride $1$, same padding, biases, ReLU), \texttt{MaxPool2d(2)} after the first three layers, concatenated global mean and global max pooling ($48$ features), and a $48\to 10$ linear head. All $252$ runs ($7$ tasks $\times$ $12$ sizes $\times$ $3$ seeds: $7101, 7102, 7103$) train from scratch in deterministic \texttt{FP32} (TF32 disabled, no augmentation) for $5{,}000$ updates at batch size $128$ using AdamW (peak learning rate $10^{-3}$, $(\beta_1,\beta_2)=(0.9,0.999)$, $\epsilon=10^{-8}$, zero weight decay), with a $500$-update linear warmup and cosine decay to $3\times 10^{-4}$ at update $5{,}000$. Final training loss $L(N)$ averages full-subset evaluations at updates $4{,}500$, $4{,}750$, and $5{,}000$, and $S$ is averaged over per-seed free-intercept OLS fits across the tail window $N\in\{6{,}000, 7{,}000, 8{,}000, 9{,}000, 10{,}000\}$.

\subsection{Cross-Corpus Ruler, Tokenization, and Data Mixtures (Figures~\ref{fig:structance_overview}, \ref{copora}, \ref{fig:tokenizer_bias}, and~\ref{fig:corpus_mixtures})}
\label{app:details:corpora}

\paragraph{14-corpus provenance and preprocessing.}
The cross-corpus ruler spans six Wikipedia editions (\texttt{en}, \texttt{vi}, \texttt{tr}, \texttt{cs}, \texttt{zh}, \texttt{ar}; preserving inter-article EOT markers and dedicated $4{,}883$-block validation splits), OpenWebText, OpenWebMath, four programming languages from The Stack v2 (\texttt{Python}, \texttt{C}, \texttt{C++}, \texttt{Java}; concatenated document-wise in archived shard order without inserting inter-document EOT tokens), the ARQMath-3 LaTeX formula index (standalone formulas concatenated without inter-formula EOT markers), and a shuffled OpenWebText control obtained via a global seed-$0$ random permutation of the OpenWebText token stream. In the Stack v2 \texttt{C} archive, one anomalous $\sim 6.5$M-token auto-generated numeric-array header file (\texttt{/scaler/src/horizInputData.h}) is excised at document boundaries and refilled seamlessly from subsequent \texttt{C} files in order so that large-$N$ slopes reflect representative C source code rather than a single literal table.

\paragraph{Corpus-specific vs.\ shared GPT-2 BPE and ruler fits.}
In the corpus-specific arm (Figures~\ref{fig:structance_overview}, \ref{copora}, and~\ref{fig:tokenizer_bias}(b)), an independent byte-level BPE tokenizer ($V=50{,}257$: all $256$ base bytes, learned merges with minimum frequency $2$, and one reserved EOT ID; GPT-2 pre-tokenization regex with \texttt{add\_prefix\_space=False} and lossless byte fallback) is fitted from scratch on a disjoint $\sim 100$~MB span of each corpus's training split, strictly disjoint from all language-model training prefixes and validation blocks. The shared-tokenizer comparison arm (Figure~\ref{fig:tokenizer_bias}(a)) applies off-the-shelf GPT-2 BPE ($V=50{,}257$) to the identical source prefixes. Nested training prefixes cover nominal token budgets $\{0.1, 0.3, 0.7, 1, 2, 3, 5, 8\}\times 10^6$ ($8$ sizes for $12$ corpora; $7$ sizes for English and Vietnamese with $1$M omitted, giving $110$ runs per tokenizer arm), packed into $1{,}024$-token blocks ($1{,}023$ causal targets per full block; partial trailing blocks masked). Every grid point trains the $7.36$M-parameter ($7{,}357{,}312$) four-layer, width-$128$, four-head Transformer probe (seed $0$) under the exact AdamW, learning-rate, $500$-step full-prefix evaluation, and $0.01$-nat/token window-stopping protocol specified in Appendix~\ref{app:details:random}. Two-segment free-intercept OLS selects the transition knot on each curve (minimum $2$ points per segment, tail $R^2\ge 0.95$). In Figure~\ref{fig:tokenizer_bias}, $C_{\mathrm{total}}(N)$, $C_{\mathrm{tokenizer}}(N)$, and $C_{\mathrm{model}}(N)$ (Equation~\eqref{eq:byte_decomposition}) are regressed over the same tail subset per corpus and normalized by $h=8B/N$ and $\log_2 V$, respectively, grouped into \emph{English} (English Wikipedia, OpenWebText; $n=2$), \emph{Other languages} (\texttt{vi}, \texttt{tr}, \texttt{cs}, \texttt{zh}, \texttt{ar}; $n=5$), \emph{Code} (\texttt{C++}, \texttt{C}, \texttt{Java}, \texttt{Python}; $n=4$), and \emph{Math} (ARQMath-3; $n=1$).

\paragraph{Real-world pairwise mixtures (Figure~\ref{fig:corpus_mixtures}(a--c)).}
We form block-level mixtures for \emph{English + Chinese}, \emph{English + Python}, and \emph{C + Python} using the shared GPT-2 BPE vocabulary ($V=50{,}257$). Across $13$ nominal token budgets $\{0.01, 0.03, 0.05, 0.1, 0.3, 0.5, 0.7, 1, 2, 3, 5, 7, 8\}\times 10^6$ ($B_{\mathrm{blk}}=\lfloor N_{\mathrm{nom}}/1024\rfloor$ complete $1{,}024$-token blocks, up to $7{,}991{,}676$ prediction targets) and five mixing ratios $\alpha\in\{0, 0.2, 0.5, 0.8, 1\}$, each training set combines $B_A=\lfloor\alpha B_{\mathrm{blk}}+0.5\rfloor$ contiguous blocks from the first corpus and $B_B=B_{\mathrm{blk}}-B_A$ blocks from the second with zero within-block switches. All runs train the $7.36$M Transformer probe under the protocol of Appendix~\ref{app:details:random}. The pure English endpoint omits the $1$M budget. For each curve we fit two independent OLS lines with free intercepts to $c(N)$ versus actual target count $N$. We select the interior grid point shared by both segments that minimizes the sum of squared relative residuals across the two fits. The second slope $s_2$ gives $S(\alpha)$.

\paragraph{Synthetic induction--bigram mixture (Figure~\ref{fig:corpus_mixtures}(d)).}
Sequences of length $32$ over a shared alphabet $V=64$ receive cross-entropy supervision solely on the final token $x_{31}$ given $x_{0:30}$ ($1$ target per sequence; no domain marker). The \emph{Induction} generator ($\alpha=1$) draws a period $K\in\{4,5,6,7\}$ uniformly, samples $K$ distinct tokens without replacement, and tiles that motif across all $32$ positions ($H(x_{31}\mid x_{0:30})=0$, $a^*=1$). The \emph{Bigram} generator ($\alpha=0$) samples length-$32$ trajectories from a stationary Markov chain over $\{0,\ldots,63\}$ calibrated to exact conditional row entropy $3.9$~bits ($a^*=1-3.9/\log_2 64=0.35$). Across $\alpha\in\{0, 0.2, 0.5, 0.8, 1\}$ and $10$ target budgets $N\in\{1.24, 3.1, 6.2, 15.5, 31, 62, 124, 186, 248, 310\}\times 10^3$ ($50$ runs), we combine $\operatorname{round}(\alpha N)$ induction and $N-\operatorname{round}(\alpha N)$ bigram sequences and train a two-layer causal pre-LayerNorm Transformer ($d_{\mathrm{model}}=32$, $4$ heads, FFN width $128$, context $31$, exact GELU, tied embeddings, all biases disabled, zero dropout; $P=27{,}776$ parameters; model seed $2026$) in \texttt{FP32} (\texttt{FP64} loss accumulation) for $15{,}000$ updates at batch size $128$ using AdamW ($(\beta_1,\beta_2)=(0.9,0.999)$, $\epsilon=10^{-8}$, weight decay $10^{-2}$, global grad clip $1.0$, $200$-step linear warmup to $10^{-3}$ then cosine decay to $10^{-4}$). Normalized information gain $c(N)$ is taken at the lowest $100$-step full-prefix checkpoint, and $S(\alpha)$ uses the same two-segment fitting rule as in panels (a--c).

\clearpage
\section{From Information-Gain Scaling to Training-Loss Scaling}
\label{app:loss-scaling}
\subsection{First principled derivation}

\label{app:loss-scaling:derivation}

\paragraph{Setup.} Let $\mathcal{D}_N = \{(x_i, y_i)\}_{i = 1}^N$ be the
training set and let $\hat{\theta}_{N, P}$ be the parameters of a probe with
$P$ parameters after training. All code lengths are in bits. We define the
fixed training loss per example as
\[ \ell_{\mathrm{tr}} (N, P) = - \frac{1}{N}  \sum_{i = 1}^N \log_2
q_{\hat{\theta}_{N, P}} (y_i \mid x_i), \]
which is evaluated on the same examples used for training. Repeated passes
over the data do not change $N$. Consistent with the main text, $C (N, P) = N
\log_2 V - N \ell_{\mathrm{tr}} (N, P)$, where $V$ is the size of the target
alphabet.

\paragraph{Two-part code and reference length.} To encode the targets, we can
first transmit the model and then transmit the targets using the model's
predictive distribution. Let each parameter cost $A$ bits on average. The
total length is
\begin{equation}
\mathcal{L} (N, P) = AP + N \ell_{\mathrm{tr}} (N, P) \hspace{0.27em} \ge
\hspace{0.27em} \mathcal{I}_N, \label{eq:app-bound}
\end{equation}
where $\mathcal{I}_N$ is the shortest description of the targets given the
inputs within the same description system. We assume that there exists
$N_{\mathrm{id}}$ beyond which the shortest description consists of a fixed
rule of length $K$ plus irreducible conditional randomness at rate $h$ bits
per example:
\begin{equation}
\mathcal{I}_N = K + hN, \qquad N \ge N_{\mathrm{id}} .
\label{eq:app-reference}
\end{equation}
Equation~\eqref{eq:app-reference} is an idealization. Rules with continuous
parameters typically add terms of order $\log N$. Within a finite fitting
window, such terms are absorbed into the constant and the remainder defined
below.

\paragraph{Decomposing the excess.} Consider an idealized model with $P_0$
parameters and per-parameter cost $A_0$ that represents exactly the rule, so
that $A_0 P_0 = K$ and its training loss equals $h$. Write $A = A_0 +
A^{\ast}$, where $A^{\ast} \ge 0$ captures representational inefficiency. For
$P > P_0$, the extra capacity $A_0  (P - P_0)$ can be used to memorize the
particular noise realization in $\mathcal{D}_N$, which lowers the training
loss below $h$. The net cost of this memorization is
\[ W (N, P) = A_0  (P - P_0) - N (h - \ell_{\mathrm{tr}}) . \]
With these definitions, the excess over the reference is
$\mathcal{L}-\mathcal{I}_N = A^{\ast} P + W$, and solving for the total
training code length gives the identity
\begin{equation}
N \ell_{\mathrm{tr}} = hN + K - A_0 P + W (N, P) . \label{eq:app-identity}
\end{equation}
The coefficient $A^{\ast}$ cancels, so representational inefficiency does not
enter the training loss. Equation~\eqref{eq:app-identity} is an accounting
identity and has no empirical content until $W$ is specified.

\paragraph{The modeling assumption.} Within a fitting window with $N \ge
N_{\mathrm{id}}$, $P > P_0$, and $\ell_{\mathrm{tr}}$ bounded away from zero,
we assume that the net memorization cost is affine around the reference model:
\begin{equation}
W (N, P) = \alpha N + \beta (P - P_0) + \phi (N, P), \label{eq:app-ansatz}
\end{equation}
where $\phi$ is a remainder that is small in the window. The coefficient
$\alpha$ is residual misfit per example that the probe never removes, and
$\beta \ge 0$ is the per-parameter loss in memorization efficiency, that is,
the fraction of each parameter's bits that does not translate into saved
residual bits. Substituting \eqref{eq:app-ansatz} into \eqref{eq:app-identity}
gives
\begin{equation}
N \ell_{\mathrm{tr}} = bN - \gamma P + K_{\mathrm{eff}} + \phi (N, P),
\label{eq:app-plane}
\end{equation}
with
\[ b = h + \alpha, \qquad \gamma = A_0 - \beta, \qquad K_{\mathrm{eff}} = K -
\beta P_0 = \gamma P_0 . \]
Assumption~\eqref{eq:app-ansatz} is therefore equivalent to assuming that the
total training code length is an affine function of $(N, P)$ in the window.
This is the only empirical assumption of the derivation.

\paragraph{Interpretation of the coefficients.} Dividing Equation~\eqref{eq:app-plane} by $N$ and substituting into $C(N,P)=N\log_2 V-N\ell_{\mathrm{tr}}$ gives, up to the remainder $\phi$,
\begin{equation}
\ell_{\mathrm{tr}}(N,P)\simeq b-\gamma\,\frac{P-P_0}{N},
\qquad
C(N,P)\simeq(\log_2 V-b)\,N+\gamma\,(P-P_0).
\label{eq:app-coefficients}
\end{equation}
Each coefficient therefore has a direct meaning in terms of the information-gain curve. First, $b$ is the large-$N$ training code length per example, and the slope of $C$ in $N$ is $\log_2 V-b$. By Definition~\ref{st:def:structance},
\[
\frac{b}{\log_2 V}=1-S,
\qquad
S=1-\frac{h+\alpha}{\log_2 V}.
\]
Thus $b$ measures the unstructured fraction $1-S$ of each target in bits. Its two parts mirror Corollary~\ref{st:cor:upper}: $h$ plays the role of the conditional entropy $H(Y\mid X)$ and fixes the intrinsic gain rate $a^*=1-h/\log_2 V$, while $\alpha$ plays the role of the mismatch $\Delta_\infty$ that the probe never removes. A probe with $\alpha=0$ attains $S=a^*$. Second, $\gamma=A_0-\beta$ is the number of target bits that one parameter saves through memorization. It sets the extrapolated intercept $\gamma(P-P_0)$ of the second regime, which is the finite memorization contribution. This intercept grows linearly with model size, consistent with the random-label plateaus in Figure~\ref{mdf}(a), where nearly doubling $P$ roughly doubles the plateau. Third, $K_{\mathrm{eff}}=\gamma P_0$ shows that the $P_0$ parameters used to encode the rule cannot also memorize noise, so only the surplus $P-P_0$ contributes to the intercept. Finally, the representational inefficiency $A^{\ast}$ cancels: it lengthens the two-part code but changes neither $b$ nor $\gamma$. Structance is therefore a property of the training loss, not of the model description length. In the notation of the next subsection, $b$ is the plateau $(1-S)\log_2 V$ and $C_0=\gamma(P-P_0)$ is the intercept. When $P_0\ll P$, this reduces to $C_0\simeq\gamma P$, so the fitted coefficient $k(f_s)$ estimates $\gamma$.

\subsection{Empirical law and test}

\label{app:loss-scaling:empirical}
The information-gain curve separates the extensive contribution of reusable structure from a finite memorization contribution. The definition in Section~\ref{sec:method} gives the exact identity
\begin{equation}
L(N)=\ln V-\frac{C(N)\ln2}{N}.
\label{eq:app:loss-identity}
\end{equation}
Write a fitted second-regime curve as $C(N)\simeq C_0+SN\log_2V$, where $C_0$ is its extrapolated intercept in bits. Substitution yields
\begin{equation}
L(N)\simeq(1-S)\ln V-\frac{C_0\ln2}{N}.
\label{eq:app:loss-tail}
\end{equation}
Thus $S$ sets the large-data training-loss level, while $C_0/N$ measures the per-sample benefit from memorization. Combining this branch with near-zero training loss at small $N$ gives
\begin{equation}
L(N)\simeq\ln2\left[b-\frac{C_0}{N}\right]_+,
\qquad b=(1-S)\log_2V,
\label{eq:app:clipped-loss}
\end{equation}
where $[x]_+=\max(x,0)$. At fixed model size, training loss increases toward its plateau as more samples must share a finite memorization contribution. At fixed $N$, a larger $C_0$ lowers training loss. This distinction specifies which scaling direction is being considered.

\paragraph{Controlled test.}
We extend the gated teacher--student experiment to $f_s=0,0.1,\ldots,1$ and widths $w=8,16,20,28,32,35,41,46,51,56,60,64$, again with $P=w^2+24w$ and three seeds. Full-batch Adam uses a cosine schedule from $0.003$ to zero over 30,000 updates, with zero weight decay. The combined sweep contains 12,984 final training measurements across 132 fraction--width curves. For each curve with $f_s<1$, we fit $b$ and $C_0$ in Equation~\eqref{eq:app:clipped-loss} to the three-seed mean loss, weighting all measured sizes equally. The $f_s=1$ endpoint is retained as a deterministic-label control; the zero-loss model at $b=0$ makes $C_0$ unidentifiable there.

\begin{figure}[htbp]
\centering
\includegraphics[width=\textwidth]{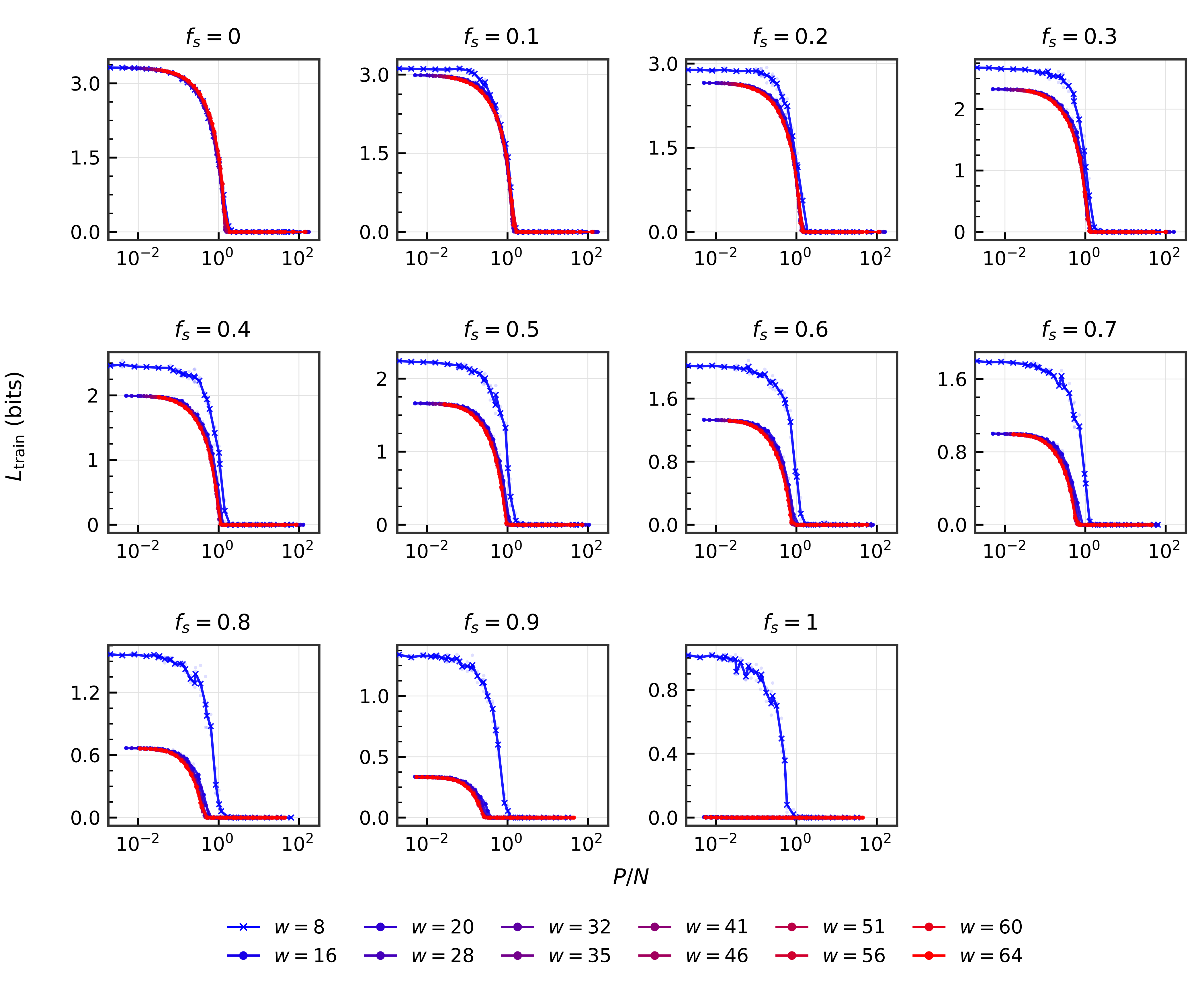}
\caption{\textbf{Measured training loss versus $P/N$.} Each panel fixes the teacher fraction $f_s$. Colors distinguish the 12 hidden widths, with crosses marking $w=8$. Lines connect three-seed means after 30,000 full-batch Adam updates, and faint points show individual seeds. Loss is in bits per sample.}
\label{fig:app:scaling}
\end{figure}

\begin{figure}[htbp]
\centering
\includegraphics[width=\textwidth]{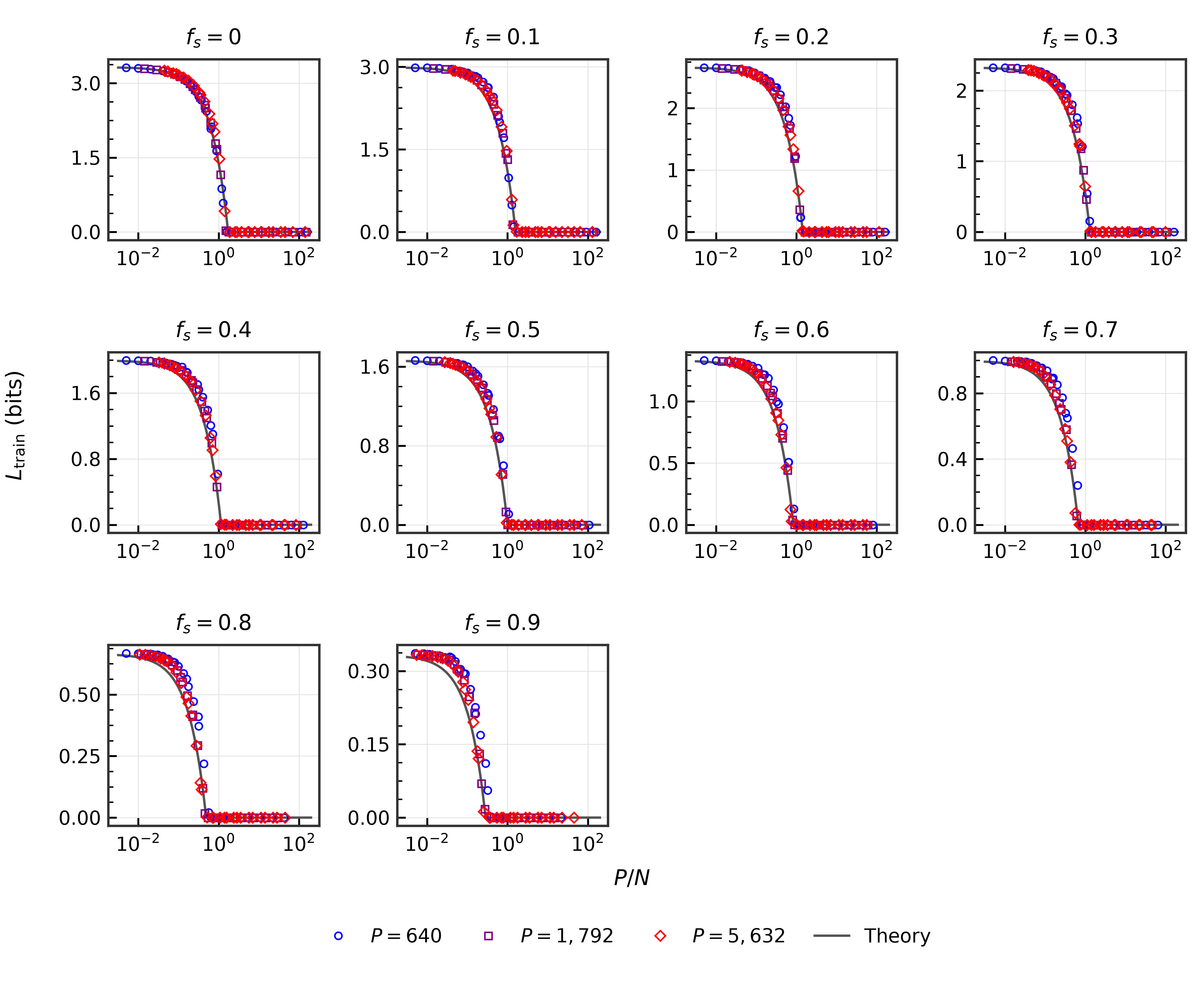}
\caption{\textbf{Predicted and measured training loss.} Open markers show three-seed means after 30,000 updates at $P=640$, $1{,}792$, and $5{,}632$. The gray line shows the prediction from the fitted boundary $N_*=q(f_s)P$ and the conditional-entropy plateau. Loss is in bits per sample. The comparison covers $f_s=0,0.1,\ldots,0.9$.}
\label{fig:app:scaling-theory}
\end{figure}

Figure~\ref{fig:app:scaling} shows measured training loss as a function of $P/N$ across all teacher fractions and widths. For $w\geq16$, the curves at a fixed fraction track one another closely on this axis. The gated teacher--student construction has $H(Y\mid X)=(1-f_s)\log_2V$, predicting $b\simeq(1-f_s)\log_2V$ when the teacher is learned. Within each fraction, the empirical intercept is approximately proportional to parameter count, $C_0\simeq k(f_s)P$. Separate through-origin fits across the 12 widths give $R^2=0.996$--$0.999$ for $f_s=0,0.1,\ldots,0.9$. The coefficient decreases from about $1.98$ bits per parameter at $f_s=0$ to $1.25$ at $f_s=0.9$. Consequently, a compact empirical description is
\begin{equation}
L(N)\simeq\ln2\left[(1-f_s)\log_2V-\frac{k(f_s)P}{N}\right]_+.
\end{equation}
Figure~\ref{fig:app:scaling-theory} compares this form with measured losses at three parameter counts. Both loss figures report bits per sample, obtained by dividing $L(N)$ by $\ln 2$. The gray curve uses the conditional-entropy plateau and the fitted zero-loss boundary $N_*=q(f_s)P$, giving
\[
L(N)\simeq(1-f_s)\ln 10\left[1-q(f_s)\frac{P}{N}\right]_+,
\qquad q(f_s)=\frac{0.5808}{(1-f_s)^{0.7818}}.
\]
The coefficients of $q$ come from the boundary slopes at $f_s=0,0.1,\ldots,0.9$, using widths $w\geq16$. The same prediction applies to all three parameter counts at each fraction.

\clearpage
\section{Structance for Regression Tasks}
\label{app:regression}

Sections~\ref{sec:method}--\ref{sec:ruler} define information gain and Structance for discrete targets $y\in\{0,\ldots,V-1\}$ relative to a uniform baseline. Here we extend the framework to continuous scalar regression under a Gaussian error model, derive the mapping between the large-$N$ slope and bounded Structance $S\in[0,1]$, and validate it on a controlled function-fitting benchmark.

\subsection{Gaussian-Error Derivation: Tail Slope and Structance}
\label{app:regression:derivation}

\paragraph{Gaussian information gain.}
Let $\stD_N=\{(x_i,y_i)\}_{i=1}^N$ with $y_i\in\mathbb{R}$ be a continuous regression dataset, and let $f_\theta(x)$ denote a trained regression predictor. Retaining the log-likelihood ratio form of Definition~\ref{st:def:gain}, we equip both the input-free baseline $q_0$ and the trained predictor $q_\theta$ with Gaussian observation models whose variances match their empirical mean squared errors on $\stD_N$:
\begin{equation}
q_0(y)=\mathcal{N}(\bar y, D_0),
\qquad
q_\theta(y\mid x)=\mathcal{N}\bigl(f_\theta(x), D_N\bigr),
\label{eq:app:reg-models}
\end{equation}
where $\bar y=\frac1N\sum_{i=1}^N y_i$, $D_0=\frac1N\sum_{i=1}^N(y_i-\bar y)^2$ is the empirical target variance, and $D_N=\frac1N\sum_{i=1}^N(y_i-f_\theta(x_i))^2$ is the training MSE. Evaluating the mean negative log-densities on $\stD_N$ in bits, both quadratic terms equal $\frac1{2\ln 2}$ and cancel in the difference:
\[
-\frac1N\sum_{i=1}^N\log_2 q_0(y_i)=\frac12\log_2(2\pi e D_0),
\qquad
-\frac1N\sum_{i=1}^N\log_2 q_\theta(y_i\mid x_i)=\frac12\log_2(2\pi e D_N).
\]
The resulting Gaussian training information gain is
\begin{equation}
C(N)
=\sum_{i=1}^N\log_2\frac{q_\theta(y_i\mid x_i)}{q_0(y_i)}
=\frac{N}{2}\log_2\frac{D_0}{D_N}
=N\log_2\frac{\sqrt{D_0}}{\mathrm{RMSE}_N}.
\label{eq:app:reg-gain}
\end{equation}
Viewed through a fine quantization of $Y$ into bins of width $\delta>0$, the discrete coding costs $\frac12\log_2(2\pi e D_0/\delta^2)$ and $\frac12\log_2(2\pi e D_N/\delta^2)$ cancel both $2\pi e$ and the common precision $\delta$, leaving $C(N)$ invariant to joint rescaling of the targets and predictions. Because $q_0$ and $q_\theta$ specify a Gaussian likelihood family rather than the true target density, $C(N)$ measures predictive savings within that family rather than distribution-free mutual information.

\paragraph{Tail slope and regression Structance.} For regression, $s_2$ denotes the slope of $C(N)$ in bits per sample because there is no finite alphabet size $V$.
Suppose $(X,Y)$ has finite marginal variance $\sigma_0^2=\operatorname{Var}(Y)>0$, and decompose $Y=\mu^*(X)+\xi$ around the Bayes-optimal conditional mean $\mu^*(x)=\stE[Y\mid X=x]$, so that $\sigma_0^2=\operatorname{Var}(\mu^*(X))+\sigma_{\mathrm{irr}}^2$ with irreducible conditional variance $\sigma_{\mathrm{irr}}^2=\stE[\operatorname{Var}(Y\mid X)]$. At large $N$, as $D_0\to\sigma_0^2$ and $D_N$ approaches a limiting population MSE $D_\infty=\sigma_{\mathrm{irr}}^2+\varepsilon_\infty$---where $\varepsilon_\infty=\stE[(f_{\theta_N}(X)-\mu^*(X))^2]\geq 0$ is the observer's function-approximation mismatch---the information gain grows linearly with asymptotic slope (in bits per sample)
\begin{equation}
s_2
=\lim_{N\to\infty}\frac{C(N)}{N}
=\frac12\log_2\frac{\sigma_0^2}{D_\infty}
=-\frac12\log_2\!\left(1-R_{\mathrm{eff}}^2\right),
\qquad
R_{\mathrm{eff}}^2=1-\frac{D_\infty}{\sigma_0^2}.
\label{eq:app:reg-slope}
\end{equation}
For $0<D_\infty\leq\sigma_0^2$, the regression slope $s_2$ is nonnegative and diverges as $D_\infty\to 0$. Inverting Equation~\eqref{eq:app:reg-slope} on this domain gives the normalized \emph{regression Structance} $S\in[0,1)$:
\begin{equation}
s_2=-\frac12\log_2(1-S^2)
\quad\Longleftrightarrow\quad
S=\sqrt{1-2^{-2s_2}}.
\label{eq:app:reg-structance}
\end{equation}
Under this definition, $S=0$ when $s_2=0$ ($D_\infty=\sigma_0^2$, pure unpredictability), $S\to 1$ as $s_2\to\infty$ ($D_\infty\to 0$, noiseless recovery), and $S=\sqrt{R_{\mathrm{eff}}^2}=\sqrt{S^{*2}-\varepsilon_\infty/\sigma_0^2}\leq S^*$, where $S^*=\sqrt{1-\sigma_{\mathrm{irr}}^2/\sigma_0^2}$ is the intrinsic regression Structance, mirroring Corollary~\ref{st:cor:upper} by combining intrinsic predictability with model mismatch.

\paragraph{Connection to ungated signal--noise mixtures.}
Consider an ungated continuous counterpart of Section~\ref{sec:ts}:
\begin{equation}
Y=B\,g(X)+(1-B)\,\eta,
\qquad
B\sim\operatorname{Bernoulli}(a),
\qquad
\eta\sim\mathcal{N}(0,1),
\label{eq:app:reg-mixture}
\end{equation}
where $B,X,\eta$ are mutually independent, $a\in[0,1)$ is the mixture probability, and $g(X)$ is standardized to $\stE[g(X)]=0$ and $\stE[g(X)^2]=1$. Then $\sigma_0^2=\operatorname{Var}(Y)=1$. Because the learner observes only $X$ and not $B$, the MSE-optimal predictor is $\mu^*(x)=\stE[Y\mid X=x]=a\,g(x)$, with conditional variance $\operatorname{Var}(Y\mid X)=(1-a)+a(1-a)g(X)^2$ and expected irreducible MSE $\sigma_{\mathrm{irr}}^2=\stE[\operatorname{Var}(Y\mid X)]=1-a^2$. Substituting $\sigma_0^2=1$ and $D_\infty=1-a^2+\varepsilon_\infty$ into Equations~\eqref{eq:app:reg-slope}--\eqref{eq:app:reg-structance} gives
\begin{equation}
s_2=-\frac12\log_2(1-a^2+\varepsilon_\infty),
\qquad
S=\sqrt{a^2-\varepsilon_\infty}.
\label{eq:app:reg-mixture-slope}
\end{equation}
Thus, whenever the observer learns the conditional mean accurately ($\varepsilon_\infty=0$), the tail slope obeys $s_2=-\frac12\log_2(1-a^2)$ and regression Structance equals the true structured mixture probability, $S=a$.

\subsection{Single-Function Toy Regression Benchmark}
\label{app:regression:experiment}

\paragraph{Tasks and protocol.}
We draw scalar inputs $X\sim\operatorname{Uniform}(-3,3)$ and generate targets via Equation~\eqref{eq:app:reg-mixture} for five univariate teacher functions, each standardized on a $200{,}001$-point uniform grid over $[-3,3]$ to zero mean and unit variance: \emph{Linear} ($x$), \emph{Quadratic} ($x^2$), \emph{Sine} ($\sin x$), \emph{Double sine} ($\sin x + 0.5\sin 3x$), and \emph{Gaussian bump} ($\exp(-x^2/2)$). The fixed observer is a two-layer ReLU MLP ($1\to 20\to 1$ with biases; $61$ trainable parameters), trained independently from scratch for each condition using full-batch Adam at learning rate $10^{-3}$ for up to $15{,}000$ updates (early-stopping patience $2{,}500$). We evaluate six dataset sizes $N\in\{10\text{k},20\text{k},40\text{k},60\text{k},80\text{k},100\text{k}\}$ across five paired seeds and $30$ mixture probabilities $a\in[0,1)$ up to $a=0.9999$. For each seed, $s_2$ is estimated via free-intercept ordinary least squares ($C(N)\simeq b+s_2 N$) over $N=10\text{k}$--$100\text{k}$, and we apply Equation~\eqref{eq:app:reg-structance} only to nonnegative five-seed mean slopes. For negative estimates we report the signed slope alone.

\begin{figure}[htbp]
\centering
\includegraphics[width=\textwidth]{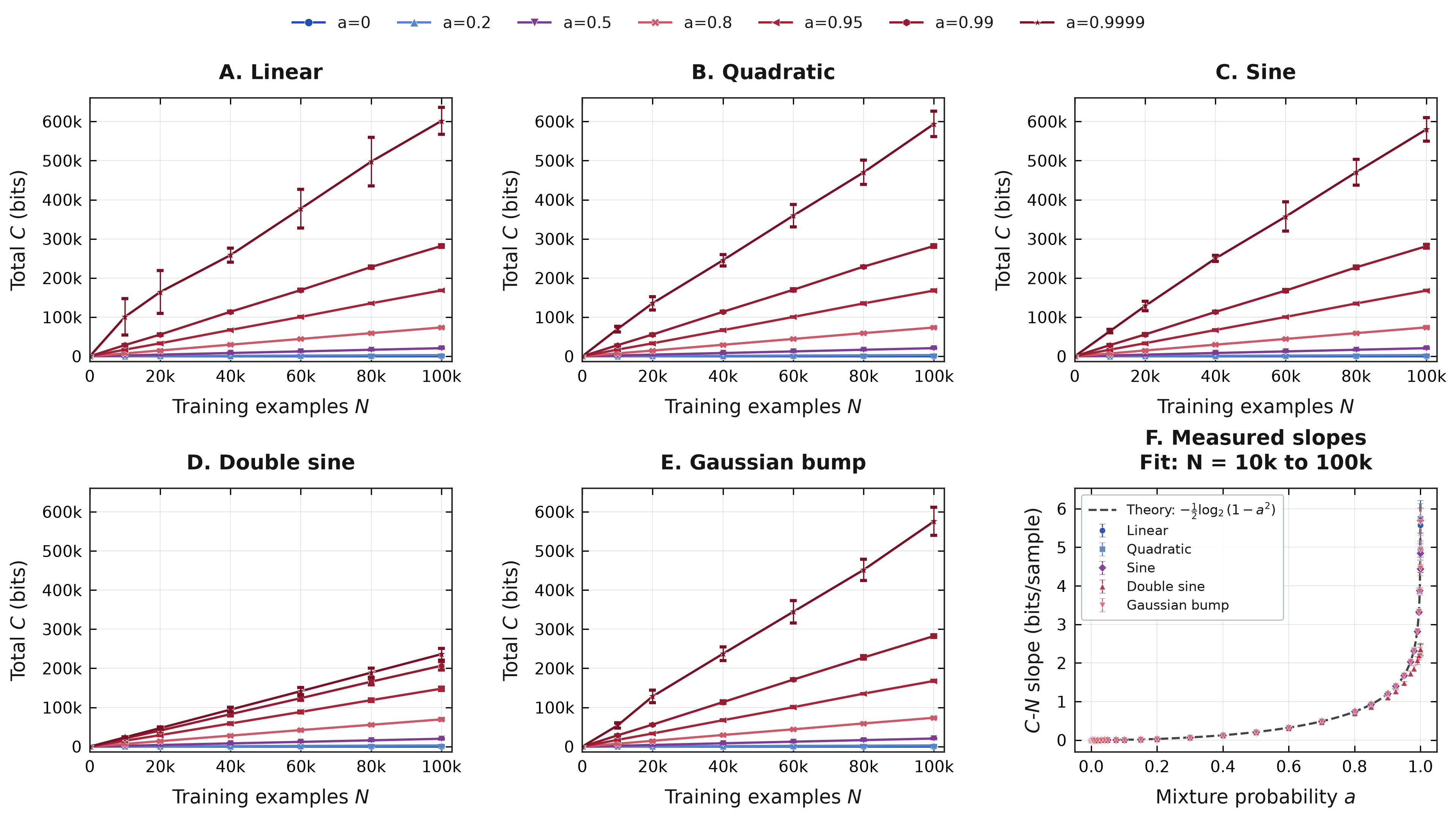}
\caption{\textbf{Information gain and slope scaling on single-function regression tasks.} Targets follow the ungated mixture $Y=B\,g(X)+(1-B)\,\eta$ with $X\sim\operatorname{Uniform}(-3,3)$, $B\sim\operatorname{Bernoulli}(a)$, and $\eta\sim\mathcal{N}(0,1)$, fitted by a two-layer ReLU MLP ($61$ parameters). (A--E) Total Gaussian information gain $C(N)=\frac{N}{2}\log_2(D_0/D_N)$ versus training set size $N\in\{10\text{k},20\text{k},40\text{k},60\text{k},80\text{k},100\text{k}\}$ (points and error bars show five-seed means $\pm$ SD; $C_0=0$ by convention and excluded from fits). (F) Fitted $C$--$N$ slopes $s_2$ across $30$ mixture probabilities $a\in[0,1)$ compared with the zero-mismatch theory $s_2=-\frac12\log_2(1-a^2)$ (dashed), under which regression Structance $S=\sqrt{1-2^{-2s_2}}$ equals $a$. \emph{Double sine} bends below the ideal curve near $a=1$ due to residual function-approximation error ($\varepsilon_\infty\approx 0.038$).}
\label{fig:app:regression}
\end{figure}

\paragraph{Results.}
Figure~\ref{fig:app:regression}(A--E) shows the measured $C(N)$ curves across $N=10\text{k}$--$100\text{k}$. At $a=0$ (pure Gaussian noise), $C(N)$ remains flat with slope near zero ($\approx -8\times 10^{-6}$ bits/sample), consistent with zero asymptotic gain per sample. For all $a>0$, $C(N)$ grows linearly with $N$ at rates that increase monotonically with $a$. Figure~\ref{fig:app:regression}(F) compares the fitted slopes across the full $30$-point scan of $a$ against the zero-mismatch prediction $s_2=-\frac12\log_2(1-a^2)$. Four of the five tasks---\emph{Linear}, \emph{Quadratic}, \emph{Sine}, and \emph{Gaussian bump}---track the theoretical curve closely across the entire range: inverting via $S=\sqrt{1-2^{-2s_2}}$ recovers $S=0.4990$, $0.5005$, $0.4994$, and $0.4984$ at $a=0.5$ (RMSE $\leq 0.0019$ across nine mid-range values $a\in[0.15,0.85]$), and $S\approx 0.9998$ at $a=0.9999$ ($s_2=5.57$--$5.74$ bits/sample). By contrast, \emph{Double sine} follows the theoretical curve through moderate $a$ ($S=0.4914$ at $a=0.5$ and $0.7869$ at $a=0.8$) before bending downward at high $a$ and saturating at $s_2=2.36$ bits/sample ($S=0.9809$) at $a=0.9999$. Independent evaluation on $200{,}000$ fresh inputs per seed confirms that the $20$-unit ReLU MLP retains a conditional-mean approximation error $\varepsilon_\infty\approx 0.0381$ on $\sin x+0.5\sin 3x$ (versus $\leq 1.8\times 10^{-4}$ on the other four functions), quantitatively matching Equation~\eqref{eq:app:reg-mixture-slope} ($\sqrt{0.9999^2-0.0381}\approx 0.9807$; an additional three-cosine random Fourier control with larger mismatch $\varepsilon_\infty\approx 0.0872$ at $a=0.5$ similarly yields $S=0.4041\approx\sqrt{0.5^2-0.0872}$). Together, these results confirm that Gaussian-error Structance extends our framework cleanly to continuous regression, accurately recovering $a$ when model expressivity suffices while reflecting approximation mismatch when it does not.

\clearpage
\section{Structance and Model Size}
\label{app:parameters}

\begin{figure}[htbp]
\centering
\includegraphics[width=\textwidth]{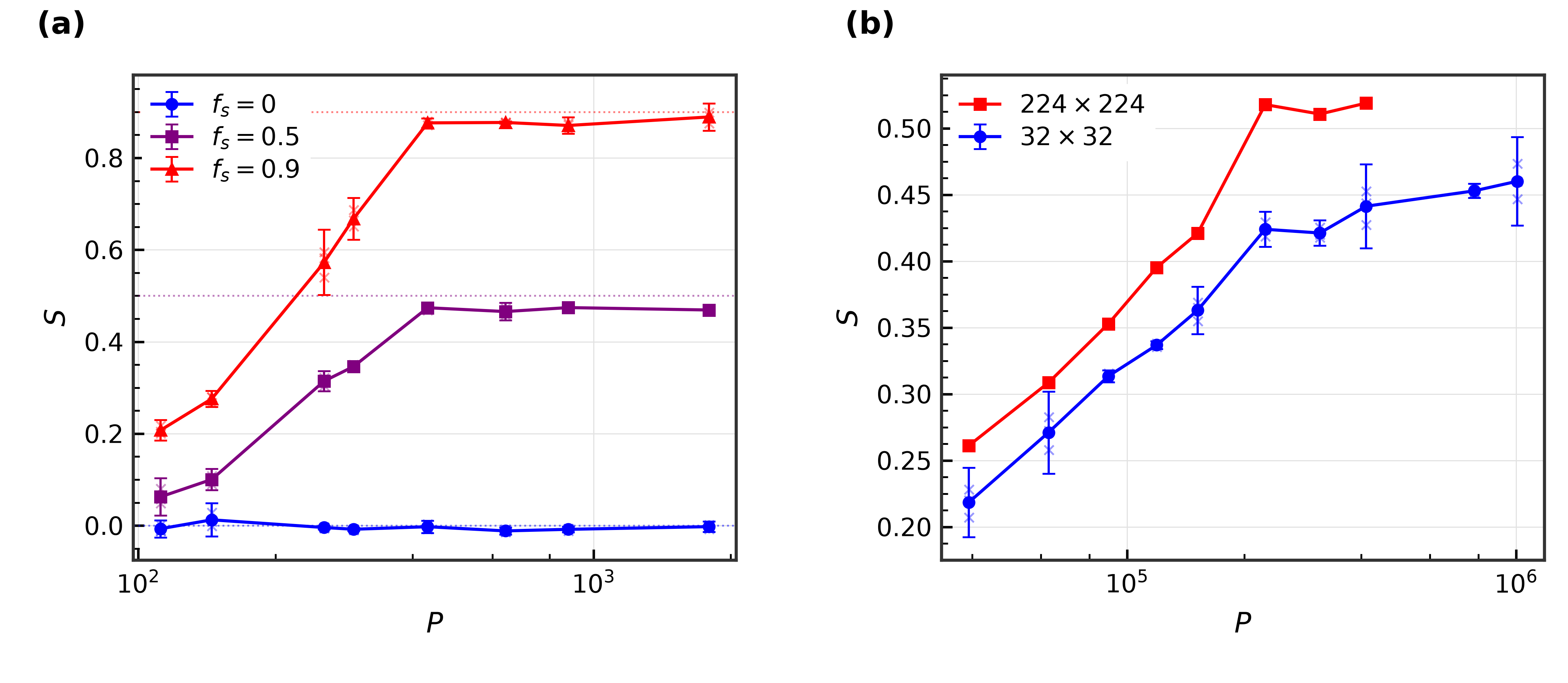}
\caption{\textbf{Structance versus trainable parameter count.} (a) Gated teacher--student data at three teacher fractions $f_s$. Dotted lines mark the generating fractions. (b) ImageNet ConvNets at two resolutions, trained on true labels without augmentation. Error bars show 95\% Student-$t$ intervals across three seeds where available. The $224\times224$ curve uses seed 7101. Faint crosses show individual-seed estimates.}
\label{fig:app:parameters}
\end{figure}

Increasing model size changes how much of a dataset's structure the observer can extract. Figure~\ref{fig:app:parameters} tests this dependence on the gated teacher--student task and on ImageNet.

\paragraph{Gated teacher--student sweep.}
We use the data construction of Section~\ref{sec:ts}, with $V=10$, gates $g\in\{-1,+1\}$, and teacher fractions $f_s\in\{0,0.5,0.9\}$. The student has two equally wide hidden layers, each followed by LayerNorm and ReLU; linear layers have no biases. Widths $w=4,5,8,9,12,16,20,32$ give $P=w^2+24w$ trainable parameters. Each configuration is trained with three seeds, full-batch Adam, a peak learning rate of $0.003$, and zero weight decay, with a budget of 30,000 updates. We fit a free-intercept line to the last five measured sizes of each normalized $c(N)$--$N$ curve. For $f_s=0.5$ and $0.9$, the estimates rise with width and approach approximately $0.47$ and $0.88$ once $w\geq12$; the random-label estimates remain near zero. A sufficiently expressive student can therefore recover most of the controlled predictive structure.

\paragraph{ImageNet sweep.}
We train four-layer ConvNets with $3\times3$ kernels, channels $[c,2c,4c,8c]$, GELU activations, global average pooling, and a 1,000-class head. We vary $c$ over $4,\allowbreak6,\allowbreak8,\allowbreak10,\allowbreak12,\allowbreak16,\allowbreak20,\allowbreak24$, adding $36$ and $42$ at $32\times32$ resolution. Images are directly resized to squares, normalized, and used without augmentation. Training uses AdamW with zero weight decay, a peak learning rate of $0.002$, an effective batch of 4,096, and a 50,000-update cap. Three seeds are used at $32\times32$ and one at $224\times224$. Free-intercept fits use the recorded tail windows: five points for the original $32\times32$ sweep, five and four post-bend points for $c=36$ and $42$, and five or six points at $224\times224$. The $32\times32$ estimate rises from $0.218$ to $0.460$ across the measured parameter range. At $224\times224$, the largest three models reach approximately $0.51$--$0.52$. Both model expressivity and the information retained in the input representation affect measured Structance. \paragraph{Discussion.} The teacher--student sweep separates two effects of increasing width. At $f_s=0.5$, widening the student from $w=4$ to $12$ raises $S$ from $0.063$ to $0.474$. Increasing the parameter count more than fourfold from $w=12$ to $32$ leaves $S$ near $0.47$. Together with the roughly linear growth of the memorization intercept $C_0$ with $P$ in Appendix~\ref{app:loss-scaling}, this suggests that once the student captures most of the teacher's rule, additional parameters mainly increase how much it can memorize. \par On ImageNet, wider models generally attain higher $S$, although the trend is not strictly monotonic. At all eight matched widths, the $224\times224$ input yields a higher estimate than the $32\times32$ input for seed 7101. Finer image detail may make class cues more accessible to the same network. The single high-resolution seed and the varying fit windows limit what we can infer about the size of this advantage or where $S$ might plateau.

\clearpage
\section{Tokenization Changes the Observer}
\label{app:tokenization}

Tokenization determines the prediction alphabet, the size of each prediction unit, and the amount of source text visible within a fixed context window. We compare character, locally trained byte-level BPE, and word tokenizations of a fixed OpenWebText snapshot containing approximately 250 million characters. All three streams follow the same document order. Character tokenization has $V=4{,}236$; BPE and word tokenization each have $V=50{,}257$. The word vocabulary contains the most frequent 50,255 pieces plus two special tokens, mapping unseen pieces to an unknown token.

\paragraph{Protocol.}
We train four-layer decoder-only Transformers with width 128, four attention heads, feed-forward width 512, tied embeddings, zero dropout, and 1,024-token blocks. The character model has 1,466,624 parameters; the BPE and word models each have 7,357,312. Eleven nominal prefix sizes from $10^4$ to $3\times10^7$ are rounded down to complete blocks, and the retained token count is used as $N$. All 33 runs use seed 0. AdamW uses $(\beta_1,\beta_2)=(0.9,0.95)$, weight decay $0.1$, gradient clipping at 1, and batches of 64 blocks. After a 100-update warmup to $6\times10^{-4}$, the learning rate is reduced by a factor of four on training-loss plateaus, down to $9.375\times10^{-6}$. Training stops after a plateau at this minimum rate, with a cap of 50,000 updates; all 33 runs meet that criterion. Information gain is computed from the retained best checkpoint's full-prefix training loss.

\begin{figure}[htbp]
\centering
\includegraphics[width=0.53\textwidth]{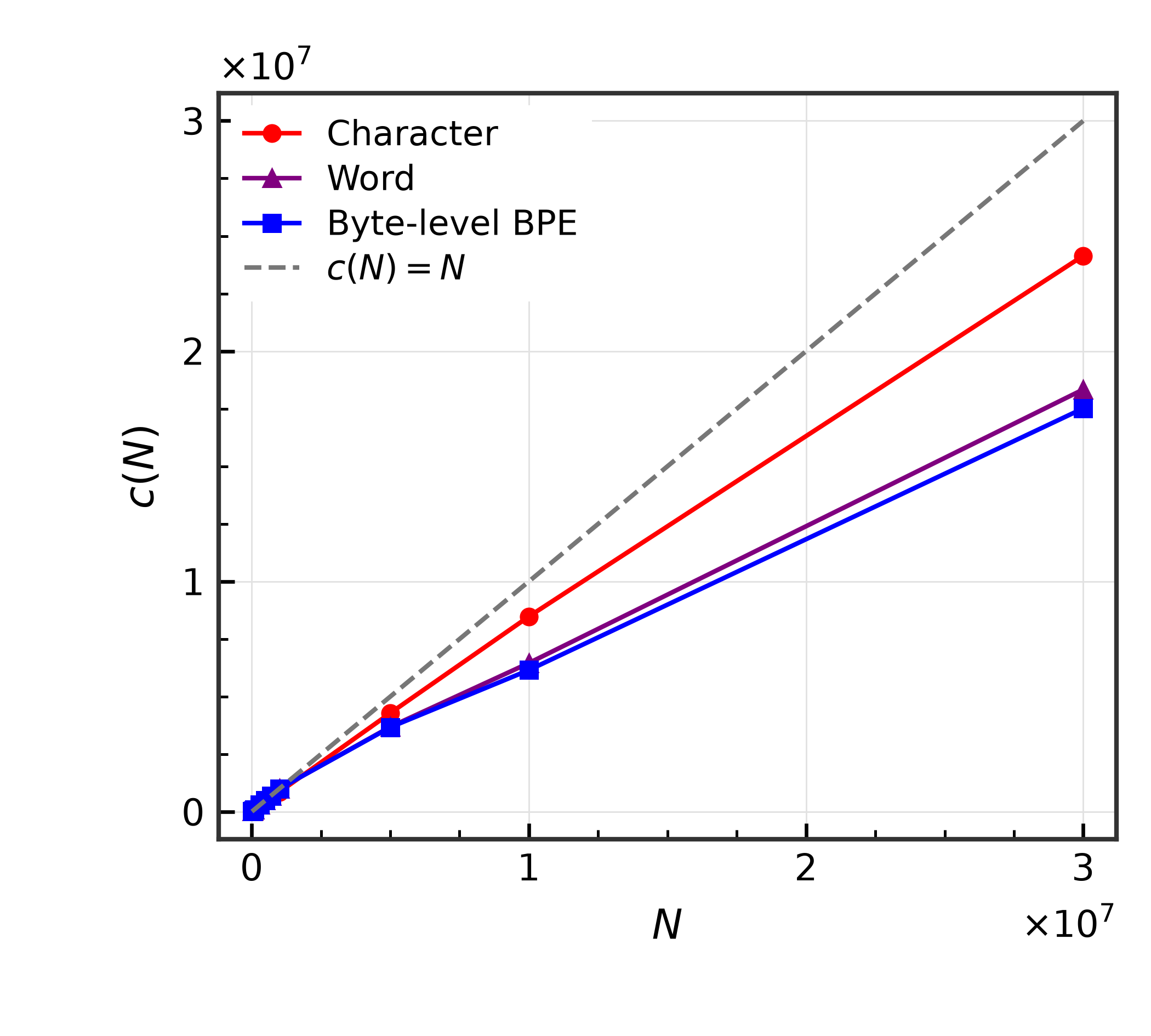}
\caption{\textbf{Normalized information gain across tokenizers.} The 33 measurements are plotted on linear axes. $N$ counts retained native tokens for each tokenizer. The dashed line gives the zero-loss reference $c(N)=N$. Byte-level BPE is trained on the fixed OpenWebText training split.}
\label{fig:app:tokenization}
\end{figure}

\paragraph{Results.}
We plot $c(N)=N(1-L(N)/\ln V)$, which has unit slope under perfect training fit for every tokenizer (Figure~\ref{fig:app:tokenization}). All three curves initially follow that reference and then bend to a slower regime. Free-intercept fits over $N\geq5$ million give normalized late slopes of approximately $0.783$, $0.568$, and $0.594$ for character, BPE, and word tokenization, respectively. These differences show how the same source corpus appears under different observers. A native token covers approximately $1.01$, $4.50$, and $4.81$ source bytes, respectively; the 1,024-token context therefore spans different amounts of text. The word representation also maps about $3.6\%$ of training pieces to the unknown token. For cross-corpus comparisons, Section~\ref{sec:ruler:fixed} fixes the BPE training procedure and vocabulary size but learns a vocabulary for each corpus. Section~\ref{sec:ruler:mixture} uses a single GPT-2 BPE vocabulary across real-corpus mixing ratios.

\clearpage
\section{Structance across Visual Domains}
\label{app:visual-domains}

DomainNet provides six visual domains with a common 345-class output space: Clipart, Infograph, Painting, Quickdraw, Real, and Sketch. This shared vocabulary lets us compare how a fixed image model extracts label-predictive structure across visual styles.

\paragraph{Data and model.}
We use the official cleaned training lists, screen exact and near duplicates, and reserve 10\% for validation. Training prefixes preserve each domain's original class proportions. Images are resized with aspect ratio preserved and centered on a white $384\times384$ canvas, normalized to $[-1,1]$, and used without augmentation. The fixed CNN-S has 20,933 parameters: four blocks with channels $[8,12,16,20]$, two $3\times3$ convolutions per block, BatchNorm, ReLU, global average pooling, and a 345-class head. Each block downsamples in its first convolution.

\paragraph{Training and estimation.}
We use ten sizes from 1,024 to 21,760 images and seeds 42, 43, and 44, giving 180 runs. Data subsets are fixed across seeds; initialization and training order vary. Adam uses learning rate $0.001$, a 100-update warmup, batch size 128, and zero weight decay. We stop after two consecutive checks in which the signed decrease between adjacent 1,000-update mean training losses is below $0.01$ nats, with a cap of 70,000 updates. Before measuring full-training loss, we recalibrate BatchNorm statistics on each run's training subset with weights frozen. Each seed's $c(N)$--$N$ curve is fit with a continuous, free-intercept two-line model, searching observed sizes as candidate knots and requiring at least three points on each side, including the knot. We report the fitted late slope's mean and sample standard deviation across seeds.

\paragraph{Results and interpretation.} Quickdraw has the largest estimate, $S=0.421\pm0.031$, followed by Real ($0.293\pm0.017$), Clipart ($0.269\pm0.058$), Sketch ($0.225\pm0.006$), Painting ($0.190\pm0.028$), and Infograph ($0.110\pm0.010$). One possible explanation is that Quickdraw reduces objects to a few distinctive contours. A small CNN can reuse local patterns such as corners and curves across drawings with little background clutter. In Infograph, text, decorative elements, and other objects may dilute class-specific cues when the network averages features across the image. The lower score for Sketch than for Real also suggests that visual simplicity alone cannot explain the ranking. These comparisons do not isolate the effect of visual style. Each domain retains its own class proportions, so the uniform baseline also credits predictability from class frequencies.

\begin{figure}[htbp]
\centering
\includegraphics[width=\textwidth]{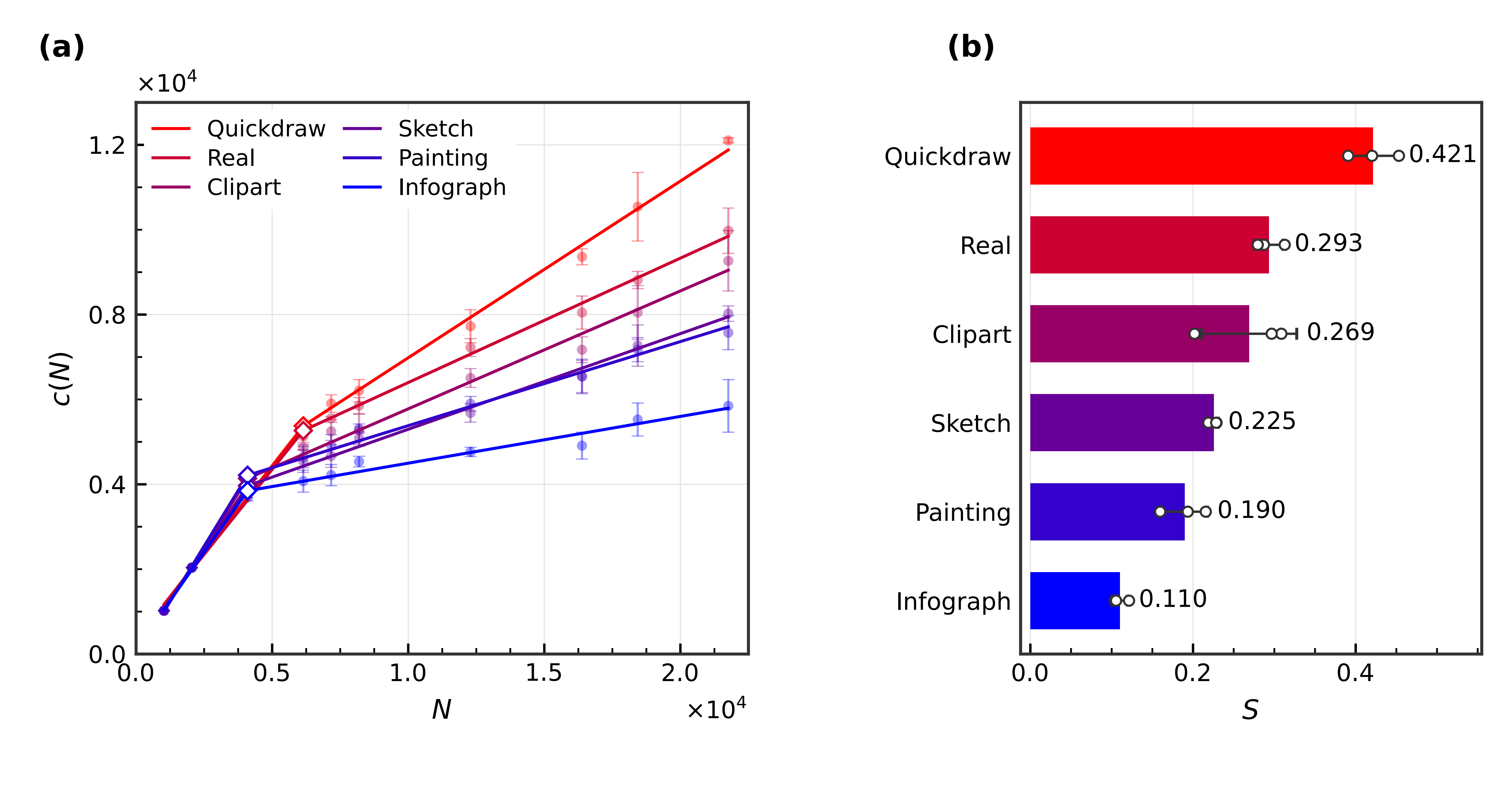}
\caption{\textbf{DomainNet information gain and Structance.} (a) Points and error bars show mean normalized gain and sample standard deviation across seeds 42, 43, and 44. Lines are continuous two-segment fits to the mean curves, with open diamonds marking the fitted breakpoints. (b) Bars average the three separately fitted Structance values $S$. Horizontal error bars show sample standard deviations, and open circles show individual seeds.}
\label{fig:app:domains}
\end{figure}

\clearpage
\section{Multiple Objects and Single-Label Supervision}
\label{app:multiobject}

An ImageNet image can contain evidence for several object classes while its training target specifies only one. Structance measures predictability of that target under an observer, so interpreting an estimate below one requires considering both model mismatch and the labeling process. To examine the visual evidence directly, we perform a cross-occlusion analysis using two annotated objects per image.\footnote{Experiment report and image gallery: \url{https://quqingy.github.io/experiments/imagenet-multiobject-occlusion/}.}

\paragraph{Protocol.}
We select 30 validation and 20 training images containing two annotatable ImageNet categories, browsing candidates in randomized order without inspecting model outputs. We evaluate public torchvision ResNet-18 (IMAGENET1K\_V1) and ResNet-50 (IMAGENET1K\_V2) checkpoints. Inputs preserve the whole image: the long side is resized to 224 pixels and the short side is padded with the ImageNet mean color. For each image, reviewed polygons identify objects A and B. We replace one region at a time with either the mean color or blurred image pixels (Gaussian kernel $63\times63$, $\sigma=14$), and also evaluate each object's crop.

Let $z_A(x)$ be the pre-softmax score for class A, and let $x_{\setminus A}$ and $x_{\setminus B}$ denote the two occluded inputs under one fill method. The bilateral criterion requires
\begin{align}
z_A(x)-z_A(x_{\setminus A})&>\max\{0,\,z_A(x)-z_A(x_{\setminus B})\},\\
z_B(x)-z_B(x_{\setminus B})&>\max\{0,\,z_B(x)-z_B(x_{\setminus A})\}.
\end{align}
Each object's removal must reduce its own class score, and do so more than removing the other object. We evaluate this criterion separately for mean and blur fills and report their intersection.

\begin{figure}[htbp]
\centering
\includegraphics[width=\textwidth]{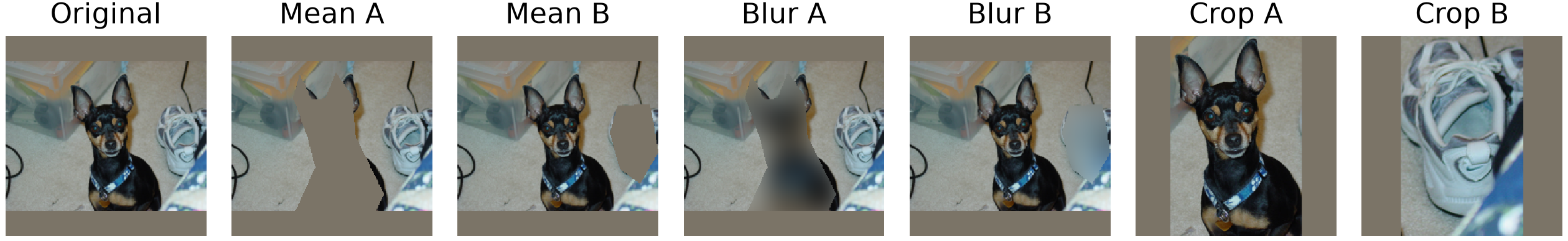}
\caption{\textbf{Example inputs for the ImageNet occlusion experiment.} Image \texttt{val\_0092} contains a miniature pinscher (A) and a running shoe (B). Mean and blur replace the masked pixels of the indicated object. The two crops show each object individually. Figure~\ref{fig:app:multiobject}(a,b) reports the corresponding class scores.}
\label{fig:app:multiobject-example}
\end{figure}

\begin{figure}[htbp]
\centering
\includegraphics[width=0.92\textwidth]{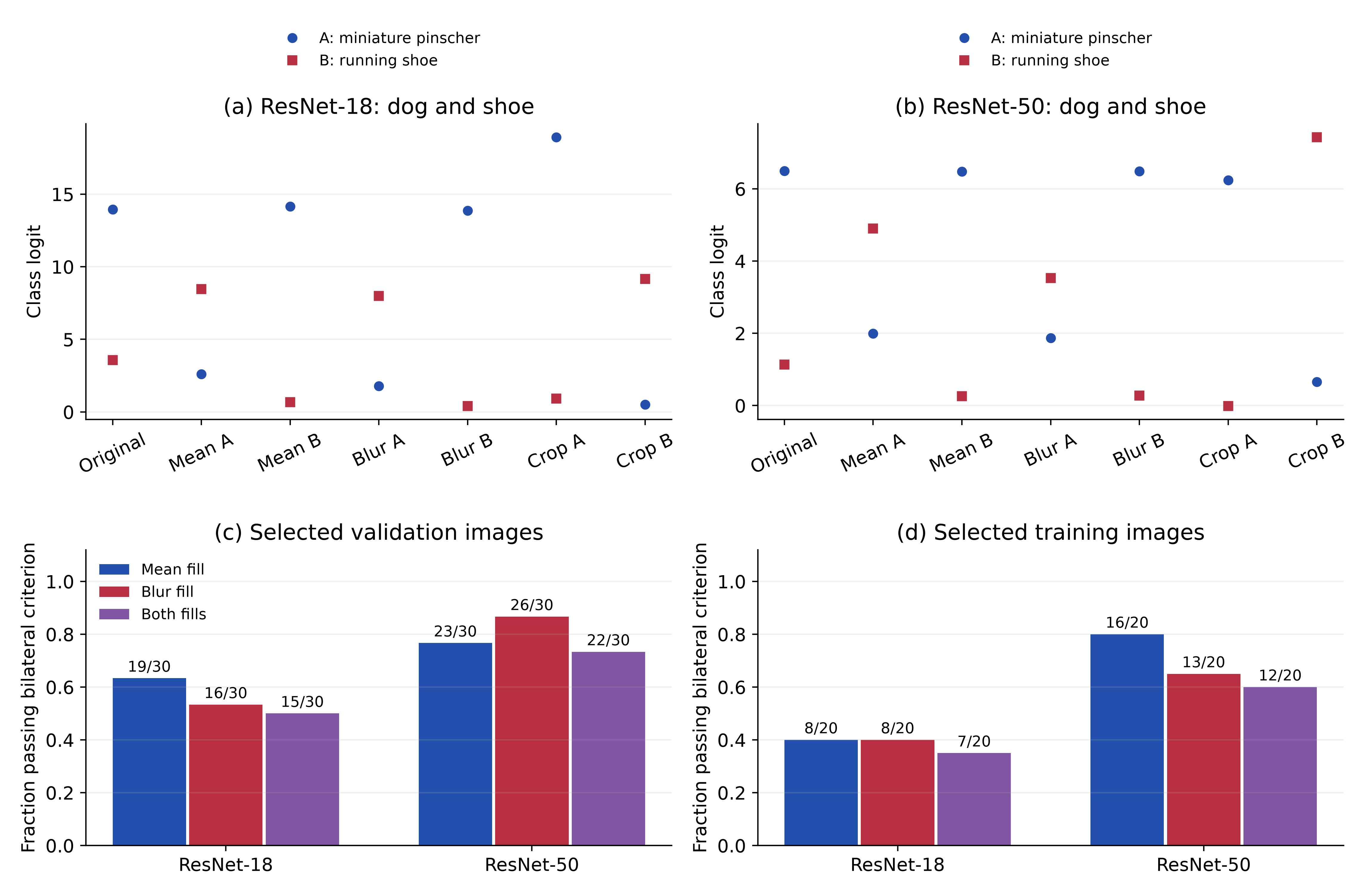}
\caption{\textbf{Two class-specific signals in one ImageNet image.} (a,b) Separate points show class logits for a miniature pinscher (A) and running shoe (B) in image \texttt{val\_0092}, under the original, occluded, and cropped conditions. (c,d) Bilateral-criterion pass fractions in the selected validation and training sets. ``Both fills'' is the intersection of the mean- and blur-fill results.}
\label{fig:app:multiobject}
\end{figure}

\paragraph{Results and interpretation.}
Both fill methods pass for 15/30 validation images with ResNet-18 and 22/30 with ResNet-50; the corresponding training-image counts are 7/20 and 12/20. For the inputs in Figure~\ref{fig:app:multiobject-example}, both models respond selectively to both objects (Figure~\ref{fig:app:multiobject}(a,b)). These selected-image results demonstrate multiple class-specific signals within images carrying a single target label.

The entropy interpretation depends on how that target is chosen. If an annotation process chooses among several visible classes with nonzero conditional probabilities, then $H(Y\mid X)>0$ and the intrinsic normalized gain $1-H(Y\mid X)/\log_2V$ is below one. The occlusion experiment establishes the presence of multiple predictive signals; quantifying the annotation entropy would require repeated or multi-label annotations. Together with the model-size dependence in Appendix~\ref{app:parameters}, this analysis separates two contributors to incomplete target predictability: structure the model has yet to capture, and uncertainty in which visible object receives the label.

\end{document}